%% file: iclr2025_conference.tex
\documentclass{article}
\usepackage{iclr2025_conference,times}

\input{math_commands.tex}

\usepackage{hyperref}
\usepackage{catchfile}
\usepackage{pgffor}
\usepackage{lipsum}
\usepackage{url}
\usepackage{bbm}
\usepackage{graphicx}
\usepackage{amsmath,amssymb}
\usepackage{standalone}
\usepackage{tikz}
\usepackage{subcaption}
\usepackage[T1]{fontenc}
\usetikzlibrary{decorations.pathreplacing,calc,arrows.meta}
\definecolor{gAcol}{HTML}{7F77DD}
\definecolor{gBcol}{HTML}{1D9E75}
\definecolor{gScol}{HTML}{7F77DD}
\definecolor{gFcol}{HTML}{1D9E75}

\newcommand{\pith}{\pi_{\theta}}

\newcommand{\RR}{\mathbb{R}}

\newcommand{\Ex}{\mathbb{E}}
\newcommand{\takeaway}[1]{\par\vspace{1pt}\noindent\fbox{\parbox{\dimexpr\linewidth-2\fboxsep-2\fboxrule\relax}{\small\textbf{Takeaways.} #1}}\par}

\usetikzlibrary{decorations.pathreplacing,calc,arrows.meta}
\definecolor{gAcol}{HTML}{7F77DD}
\definecolor{gBcol}{HTML}{1D9E75}
\definecolor{gScol}{HTML}{7F77DD}
\definecolor{gFcol}{HTML}{1D9E75}

\usepackage{xcolor}
\usepackage{booktabs}
\usepackage{colortbl}

\newcommand{\apptocsec}[2]{\par\noindent\hyperref[#1]{\makebox[\linewidth][l]{\textbf{\ref*{#1}\hspace{0.9em}#2}\dotfill\textbf{\pageref*{#1}}}}\par\vspace{2pt}}
\newcommand{\apptocsub}[2]{\par\noindent\hyperref[#1]{\makebox[\linewidth][l]{\hspace{1.7em}\ref*{#1}\hspace{0.7em}#2\dotfill\pageref*{#1}}}\par}
\extrafloats{100}
\usepackage{placeins}
\usepackage{wrapfig}\usepackage{enumitem}\setlist[itemize]{itemsep=1pt,parsep=0pt,topsep=3pt}


\title{Measuring Gradient Geometry in Language-Model RLVR with Sketched Gradients}

\author{Sean O'Brien\thanks{Work done at Scale AI.} \\
UC San Diego \\
\texttt{seobrien@ucsd.edu} \\
\And
Miguel Romero-Calvo, Soham Dan, Ying Liu \& Daniel Zhang \\
Scale AI
}

\iclrfinalcopy
\begin{document}

\maketitle

\begin{abstract}
Reinforcement learning with verifiable rewards (RLVR) has emerged as a dominant paradigm in training large language models to solve a wide range of tasks. Many methods make claims about the noise of policy-gradient estimators, and about the relative geometry between policy gradients on different prompts: for example, baselines as control variates, and pass@$k$ objectives to shift gradient weight from easier to harder problems. However, to our knowledge, no prior work has directly measured these quantities in language-model RLVR, at scale and across training. We compress per-sequence gradients of online rollouts with CountSketch, a linear operation which allows offline analysis to measure the effect of RLVR objectives, rollout allocations and baselines on policy-gradient estimation. After validating that sketches preserve gradient geometry better than common proxies, we use them to study within-prompt noise and cross-prompt structure. Per-prompt policy-gradient estimates are noisy: at 16 rollouts per prompt, the median cosine similarity between an estimate and a held-out, high-budget estimate for the same prompt is between 0.02 and 0.20, depending on model and checkpoint. We find that, at the beginning of training, prompts share a common policy-gradient direction; at the reward plateau, per-prompt gradients are easier to estimate, but full-batch gradients become more difficult to estimate as the early shared cross-prompt direction disappears. Further, we show that group-relative baselines typically produce more reliable policy-gradient estimates than fixed baselines, that allocating rollouts by estimated pass rate improves reliability over uniform allocation, and that pass@$k$ gradients that shift weight toward harder prompts are harder to estimate as $k$ grows. We propose this sketched gradient analysis as a tool to measure the effect of various algorithmic choices in RLVR.
\end{abstract}

\section{Introduction}

Reinforcement learning with verifiable rewards (RLVR) optimizes a language model to solve tasks whose answers can be checked programmatically~\citep{lambert2025tulu,guo2025deepseekr1}.
Typically, RLVR pipelines are built on some variant of the REINFORCE policy-gradient estimator~\citep{williams1992simple}.
Different RLVR algorithms vary in their choice of advantage baseline~\citep{ahmadian2024back}, prompt selection~\citep{yu2025dapo}, optimization objective~\citep{walder2025pass}, trust-region clipping~\citep{schulman2017proximal}, and token-level credit assignment~\citep{liu2025understanding}.
Many of these design decisions are motivated by claims about gradient noise and geometry.
Baselines are often framed in terms of variance reduction~\citep{greensmith2004variance}, although that framing has been challenged~\citep{chung2021beyond}.
Allocating more rollouts to noisier prompts may reduce the noise of the overall estimate compared to uniform allocation~\citep{nguyen2026adaptive,zeng2025cures,bamba2025xrpo}.

These justifications concern the noise and cross-rollout geometry of the full-model gradient.
However, storing such gradients is cost-prohibitive: the naive gradient is the size of the model, and thus existing methods that reason about gradient geometry in such systems typically use proxies like final-layer gradients~\citep{barakat2026why,guo2026gupo}, LoRA gradients~\citep{chen2026unlearnability}, or gradients aggregated across tasks~\citep{wu2025imbalanced,cai2026advancing}.
Studies of whole-gradient geometry in reinforcement learning for smaller models do exist: notably, from Ilyas et al.~\citeyearpar{ilyas2020closer} in the continuous control domain.
However, no such direct study exists in the language-model RLVR domain.

We propose to close this gap. Within the backward pass, each per-sequence gradient is compressed with CountSketch~\citep{charikar2002finding} and stored with its exact norm.
The sketch is linear and the stored gradient is unweighted, allowing the offline analysis of policy-gradient estimators under different baselines, objectives and rollout allocations.
We tie our study of within-prompt gradient noise to the gradient noise scale of~\citet{mccandlish2018empirical}; additionally, we measure cross-task gradient alignment.
A batch estimate has estimator noise within each prompt, and a certain structure between the policy gradients of each prompt.
Combined, these two factors determine how a fixed budget should be split between prompts and rollouts~\citep{zhou2026demystifying,tang2026generalisation} and provide a gradient noise scale; we measure the effects of such allocations and the noise scale directly on four models across three stages of training.

Our specific contributions are:

\begin{itemize}
    \item \textbf{Direct measurement of within-prompt noise and cross-prompt structure in RLVR gradients.} In four models, from 0.6B to 8B parameters, the median per-prompt noise scale is lower at the plateau stage of training than at the beginning, and for three of the four the 95\% intervals do not overlap (\autoref{tab:app-noise-summary}; for Qwen3-0.6B on the prompt bootstrap alone, since its combined interval at the base model is unbounded). However, per-prompt policy gradients lose their alignment, making the batch policy gradient harder to estimate later in training.
    \item \textbf{Evaluation of algorithmic choices in terms of direct gradient estimation.} We directly measure how well a low-budget policy gradient estimate can reconstruct its high-budget counterpart; the group-mean is more reliable than every fixed baseline at trained checkpoints, while pass@k estimators are less stable. GRPO's successful and unsuccessful trajectories form policy gradients for the pass@2 and all@2 objectives; we validate this empirically.
    \item \textbf{Validation of sketches as a tool to measure language-model gradient geometry.} On exact gradients across model scales and training checkpoints, sketched whole-model gradients reconstruct relative gradient cosines better than other proxies, while using 500 to 14,000 times less storage. We measure this reconstruction error to validate sketching as a tool for measuring gradient geometry.
    \item \textbf{Trajectory tracing as a diagnostic tool.} During RLVR runs, we sketch every optimizer state and reconstruct checkpoint displacement from the sketches to within 1\% of the measured value at intermediate checkpoints. GRPO trajectories only exceed the displacement of a noise null by 2--8\% over 1,600 optimizer steps, and part of this excess comes from the learning-rate warmup. We propose tracing, with this null, as a standard training metric.
\end{itemize}

\begin{figure}[t]
    \centering
    \includegraphics[width=\textwidth]{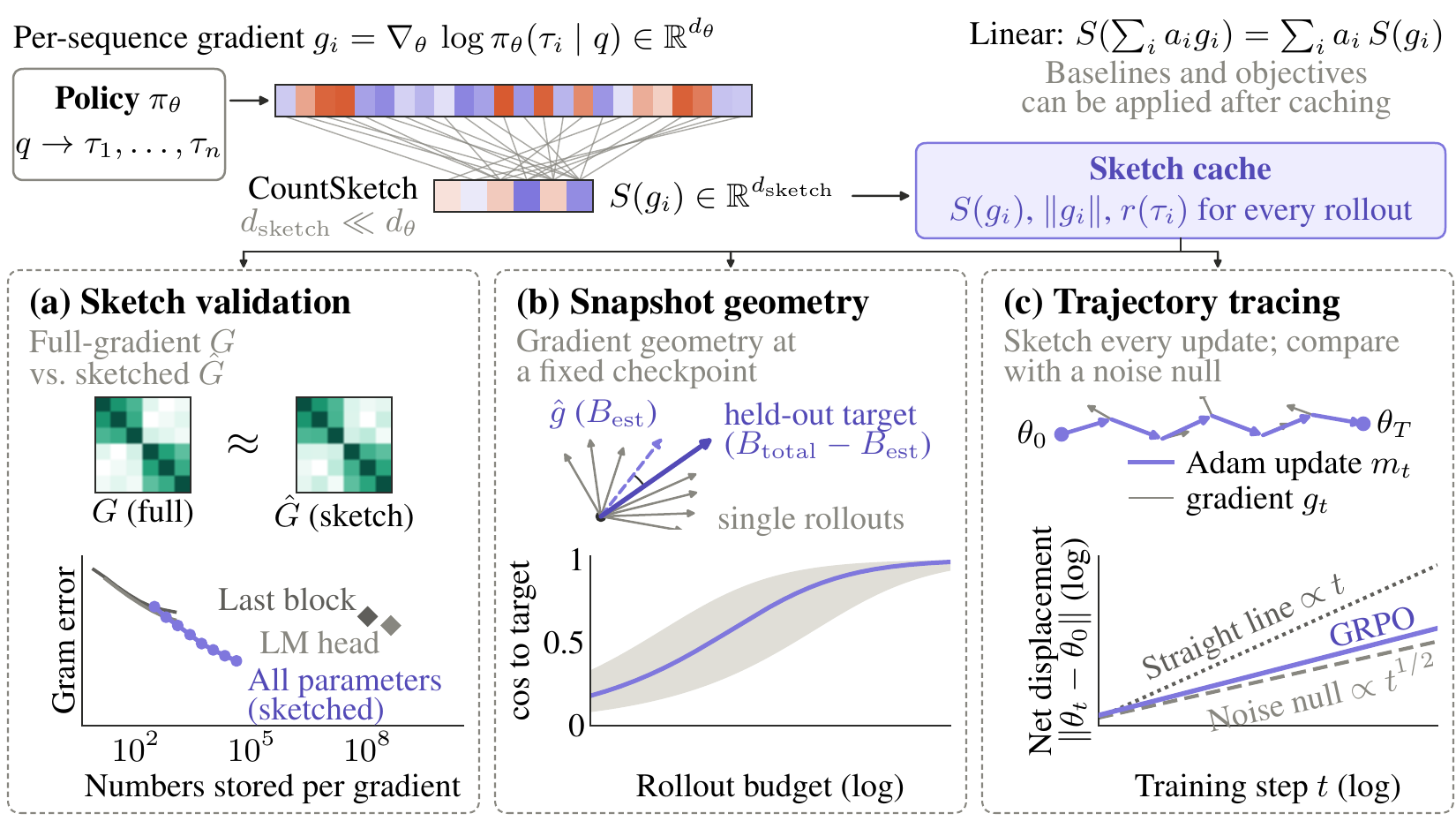}
    \caption{Three-stage pipeline for measuring gradient geometry via gradient sketching.}
    \label{fig:main-pipeline-explanation}
\end{figure}

\section{Setup}
\label{sec:setup}

\textbf{Policy Gradients.}
A differentiable policy $\pi_\theta$ maps a prompt $q$ to a distribution over rollout trajectories $\tau$.
Given a prompt and a rollout, a verifier assigns a reward $r(\tau, q) \in \RR$.
We consider the binary-reward setup in which $r(\tau, q) \in \{0, 1\}$; the expected update is invariant to reward shifts for online optimization, and reward scales are absorbed into the learning rate.
Let $V^{\theta}(q) = \Ex_{\tau \sim \pi_\theta(\tau | q) }\left[r(\tau, q) \right]$ be the pass rate of $\pi_\theta$ on prompt $q$.
For each sampled rollout $\tau$, we can compute a score gradient $g_\theta(\tau) = \nabla_\theta \log \pi(\tau | q) \in \RR^{d_\theta}$.
For some baseline function $b$ that is conditionally independent of $\tau$ given $q$, along with the per-prompt reward, we define the \textit{advantage} of rollout $\tau$ as $A(\tau, q) = r(\tau, q) - b$.
Then, given $k$ rollouts on a prompt $\tau_1, \cdots, \tau_k$, we can define the policy-gradient estimate as the mean of scores, each weighted by its advantage.
For online samples, $\Ex_{\tau \sim \pi_\theta(\tau | q)} \left[ g(\tau)\right] = 0$, and therefore the expected value of this estimate does not depend on the choice of $b$~\citep{williams1992simple,greensmith2004variance}.
At the sequence level, $b$ is often set by a Monte-Carlo estimate from multiple independent rollouts on the same prompt~\citep{kool2019buy,ahmadian2024back,shao2024deepseekmath}.
For our purposes, we will consider the GRPO estimator~\citep{shao2024deepseekmath}, without per-sequence normalization as per Dr. GRPO~\citep{liu2025understanding}.

$$\hat{g}_q = \frac{1}{k} \sum_{i=1}^{k} A(\tau_i, q) g_\theta (\tau_i); \hspace{10pt}\hat{V} = \frac{1}{k} \sum_{i=1}^k r(\tau_i, q);\hspace{10pt} g_\theta(q) = \Ex_{\tau \sim \pi_\theta(\tau | q)} \left[\hat{g}_q \right]$$

\textbf{Targets and Reliability.} 
The target policy gradient of a batch of prompts is simply the linear combination of individual-prompt policy gradients.
Per-prompt baselines change the variance of each prompt's policy-gradient estimate, but not its expected direction nor magnitude (beyond trivial factor of $(k-1)/k$ for group-mean baselines).
However, one may shift the weights between per-problem policy gradients by changing the objective.
For example, pass@k optimization~\citep{walder2025pass,chen2025pass} has gradient $k(1-V(q))^{k-1}\nabla V(q)$ where $V(q)$ is the pass rate of a given problem.
We compare gradient targets via cosine similarity, so as to remove confounds associated with gradient targets of different scales.
We follow \citet{ilyas2020closer} in defining the reliability of an estimator $\hat{g}^{(k)}$ from $k$ rollouts as $\Ex[\cos(\hat{g}(k), \hat{g}_{ref})]$ where $\hat{g}_{ref}$ is an estimate from other rollouts of the same prompts. For a single prompt, $\hat{g}_{ref}$ uses the prompt's remaining rollouts; for a target summed over prompts, we compare the estimates on two disjoint halves of every prompt's rollouts (split-half reliability). \autoref{sec:app_conventions} lists the convention of each figure and table.

\textbf{Noise Model.}
For a given prompt $q$, let $\overline{g}_q = \Ex[\hat{g}_q]$ and let $\sigma_q^2$ be the trace of the covariance of one rollout's gradient, contributing to $\hat{g}_q$.
Then the \textbf{noise scale} of the prompt is defined as $B_q = \sigma_q^2 / \| \overline{g}_q \|^2$ \citep{mccandlish2018empirical},
the number of rollouts required for the signal and noise of the estimate to carry equal norm. If the noise is isotropic, two independent estimates of $n$ rollouts each have expected cosine $(1 + B_q/n)^{-1}$, which is $\frac12$ at $n = B_q$; against the exact gradient the expected cosine is $\frac12$ at $n = B_q/3$ (\autoref{sec:app_rel_model}).

\textbf{CountSketch.} CountSketch~\citep{charikar2002finding} is a linear map $S: \RR^{d_\theta} \to \RR^{d_{sketch}}$ consisting of two steps. First, each dimension of the original vector space is mapped to a random bucket via a hash $h: [d_{\theta}] \to [d_{sketch}]$; additionally, each dimension is mapped to a random sign via $s: [d_{\theta}] \to \{\pm 1\}$.
Then, for an input vector $v$, CountSketch is defined by $S(v)_i  = \sum_{j:h(j) = i} s(j) v_j$.

CountSketch is an unbiased estimator of inner products, with variance decreasing as $1/d_{sketch}$~\citep{charikar2002finding,weinberger2009feature}.
Furthermore, it is consistent and asymptotically unbiased as an estimator of cosine similarities, with $O(1/d_{sketch})$ bias; to first order, the variance of its cosine similarity also falls as $1/d_{sketch}$.

See~\autoref{sec:app_countsketch_proofs} for proofs.
We cache exact gradient norms alongside sketched gradients for each component in the model.
Because $S$ is linear, any linear recombination of sketched gradients may be applied post-sketch; this allows us to study various algorithmic choices on the sketched dataset.

\textbf{Models, Checkpoints and Tasks.}
We train the base-model checkpoints of Qwen3-0.6B, 1.7B and 4B~\citep{yang2025qwen3}, as well as Llama-3.1-8B-Instruct~\citep{grattafiori2024llama}, on DeepMath-103K~\citep{he2025deepmath} with GRPO using the SkyRL framework~\citep{griggs2025skyrlv01}.
For each model, we analyze three checkpoints: the base model, step 20 (during the initial rise in reward) and at the reward plateau (200 for the Qwen models, 90 for the Llama model).
For snapshot studies in~\autoref{sec:gradient_geometry_snapshots}, we collect rollouts from these checkpoints on prompts from DeepMath-103K, the dataset these checkpoints were trained on.
For trajectory tracing studies in~\autoref{sec:trajectory_tracing}, we train directly on DAPO-Math-17k.
Experimental details and hyperparameters are in~\autoref{sec:app_experimental_details}.

\section{Validating Sketches for Gradient Measurement}
\label{sec:validating_sketches}

First, we validate that sketching preserves full-gradient geometry better than standard alternatives, and that its fidelity is sufficient to draw the conclusions made in subsequent sections.
Sketches are scored in two ways: by their \textbf{Gram error}, the RMSE of off-diagonal cosines relative to the cosines of the exact gradients, and by their \textbf{path error}, the relative error in the predicted displacement of a checkpoint from the base model using sketched cosines and cached norms.
We report the relative Gram error, normalized by the square root of the sum of squared target cosines, so that a null predictor predicting all zeros achieves a relative error of $1$.
Formulas for these errors are given in~\autoref{sec:app_metrics}.

\begin{table}[t]
    \centering
    \small
    \caption{Relative Gram error of the whole-model sketch and of the exact proxies at every exact-gradient checkpoint with collected data except Qwen3-4B base (\autoref{tab:gram-error}) (best per row in bold). All widths: \autoref{tab:gram-error}.}
    \label{fig:sketch-fidelity-curves}
    \input{\tabdir/tab_sketch_main.tex}
\end{table}

\textbf{Setup.} We cache exact, full-model, sequence-level gradients for several model-checkpoint combinations: Qwen3-0.6B at steps 0, 20 and 200, Qwen3-4B at steps 0 and 200, Qwen3-1.7B at step 200, and Llama-3.1-8B-Instruct at step 90 (Qwen3-4B base is reported in \autoref{tab:gram-error}).
Separately, we compute path reconstruction over the sketched updates of GRPO runs for Qwen3-0.6B, 1.7B and 4B.

We compare three families of compressed gradients, each sketched at a range of widths and also stored exactly: (1) all parameters; (2) the language-model head only, a cheap last-layer proxy (eNTK analyses of fine-tuning~\citep{malladi2023kernel,mohamadi2023fast} use all parameters); and (3) the last transformer block only.

\textbf{Results.} 
 For all models and checkpoints measured, the whole-model sketches provide better estimates of gradient cosine similarity than the LM head and final-block proxies, and outperform the best single block on all but one tested checkpoint.
 On plateau checkpoints the LM head and final transformer block underperform the null baseline even when stored exactly (\autoref{fig:sketch-fidelity-curves}).
With 500 to 14,000 times less storage than the other proxies, the whole-model sketch has the lowest Gram error (\autoref{tab:gram-error}), an error per entry of 0.012--0.030, and a path error of 0.43--0.97\%, compared to the LM-head path error of 3.0--27.5\% (\autoref{tab:app-path}).
Cosine-similarity sketch error shrinks as $1/\sqrt{d_{sketch}}$; going from the flat sketch (4{,}096 numbers) to the per-group sketch (113{,}664) shrinks the spread of the plateau cross-prompt cosines at Qwen3-4B only from 0.033 to 0.031 (\autoref{sec:app_cross}).

\section{Gradient Geometry from Snapshots}
\label{sec:gradient_geometry_snapshots}

For each model and checkpoint, we collect a pool of rollouts and sketch each per-sequence gradient.
In our largest collection run (the breadth collection), we select 256 prompts from DeepMath-103K and collect 2{,}048 (Qwen3-4B), 1{,}024 (Qwen3-0.6B and 1.7B) or 512 (Llama-3.1-8B-Instruct) rollouts for each prompt from each checkpoint. The depth collection has 16 prompts with 2{,}048 rollouts each.
For checkpoints beyond the base model, we additionally collect the Adam-preconditioned gradient using the checkpoint's optimizer state~\citep{kingma2015adam}; results on Adam-preconditioned gradients follow the same trends (\autoref{sec:app_adam}).
Prompt and rollout counts are detailed in~\autoref{sec:app_experimental_details}.

\begin{figure}[t]
    \centering
    \includegraphics[width=\textwidth]{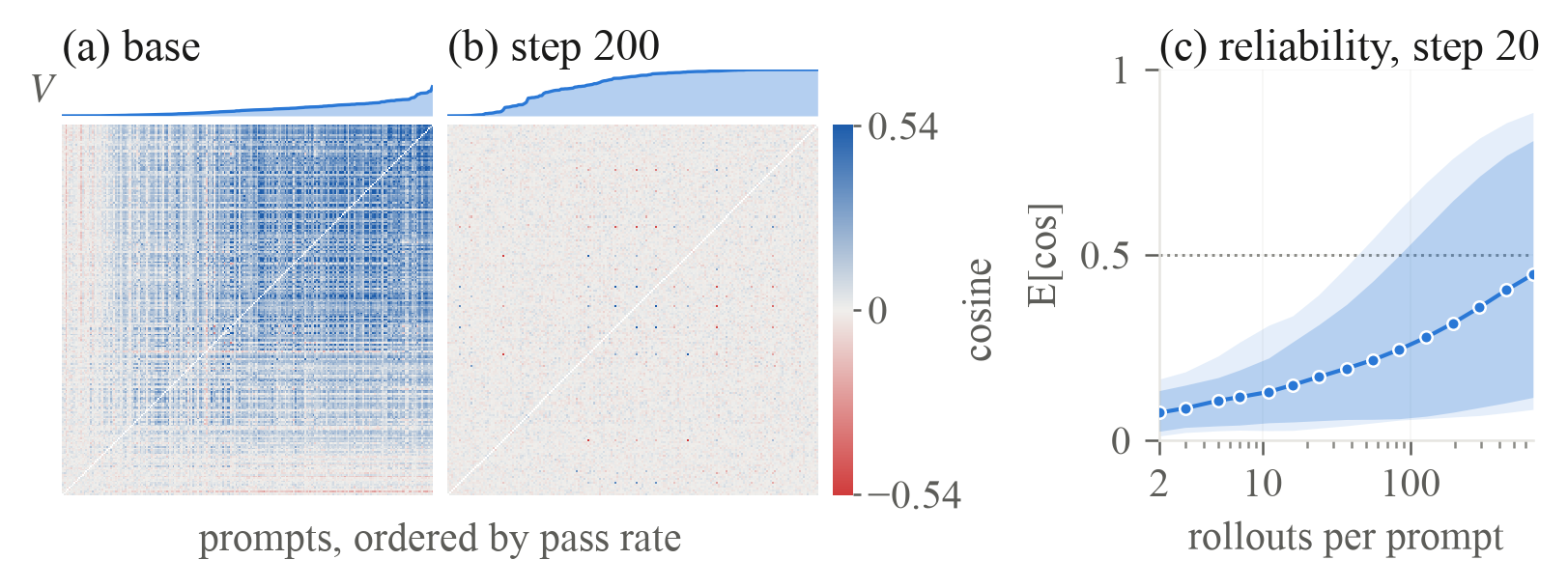}
    \caption{Gram matrix of high-budget policy-gradient directions across prompts for Qwen3-4B-Base at (a) the beginning of training and (b) step 200. The broad agreement across prompts at step 0 is absent at the plateau phase of training. (c) Per-prompt reliability (cosine between the estimate from $n$ rollouts and the estimate from the prompt's remaining rollouts) on the 16 depth prompts, as a function of rollouts; median, 25-75th and 10-90th percentiles shown across prompts. Other models: \autoref{fig:app-gram-grid}, \autoref{fig:app-rel-curves-grid} and \autoref{tab:reliability-budget}.}
    \label{fig:cross-task-structure}
\end{figure}

\subsection{Within-Prompt Noise}
\label{sec:within_prompt_noise}

We begin with a straightforward question: how many rollouts are needed to estimate the policy gradient of a given prompt?
More formally, we estimate the gradient noise scale from \citet{mccandlish2018empirical} using our high-budget, offline set of rollouts, for each prompt.

\textbf{Setup.} For each prompt and budget $n$, reliability is defined as the expected cosine similarity between an $n$-rollout policy-gradient estimate and a policy-gradient estimate constructed with the prompt's remaining rollouts, over draws in which both sets contain a success and a failure.
Unless otherwise mentioned, we use the group-mean estimate to form the target given that it is nearly unbiased and is more reliable than every fixed baseline at every trained checkpoint (\autoref{tab:baselines-models}).

\textbf{Results.} We find that per-prompt noise falls over the early steps of training, then remains steady across the rest of training.
This phenomenon largely tracks improved pass rates -- a weaker model may require many rollouts to collect enough successes for a stable prediction -- but a portion of the decrease in noise remains after controlling for pass rate: from the base model to the final checkpoint, the median of $B_q V(1-V)$ drops to 0.37--0.53 of its base value for Qwen3-1.7B, Qwen3-4B and Llama-3.1-8B-Instruct, with 95\% intervals below 1, but not clearly for Qwen3-0.6B (0.75 [0.48, 1.06]).
 The constant $\kappa$ in $B_q \approx \kappa/(V(1-V))$ is listed in \autoref{tab:app-noise-summary}.
We plot the estimated gradient noise scale as a function of pass rate in \autoref{fig:app-noise-vs-pass}.

Notably, the rollout budgets typically used during LLM RLVR training~\citep{shao2024deepseekmath,yu2025dapo} are not high enough to produce a consistent policy-gradient estimate.
The median noise scale $B_q$ (the budget at which two independent estimates of equal size have expected cosine 0.5) is
1,600--4,400 rollouts for the base Qwen3-1.7B, Qwen3-4B and Llama-3.1-8B-Instruct, above 25,000 for the base Qwen3-0.6B, and 800--3,400 at the final checkpoints (\autoref{tab:app-noise-summary}; prompts whose signal is not resolved count as $B_q = \infty$). These budgets come from the measured $B_q$ and the noise model, not from observed crossings. Against the prompt's remaining rollouts, a measured curve can cross 0.5 only if $B_q$ is below half the pool. This happens for 46 of 142 depth curves, and there the measured crossing is within 5\% of the predicted one at the median (\autoref{sec:app_conventions}).

\begin{figure}[t]
    \centering

    \begin{minipage}[c]{0.45\textwidth}
    \centering\includegraphics[width=\linewidth]{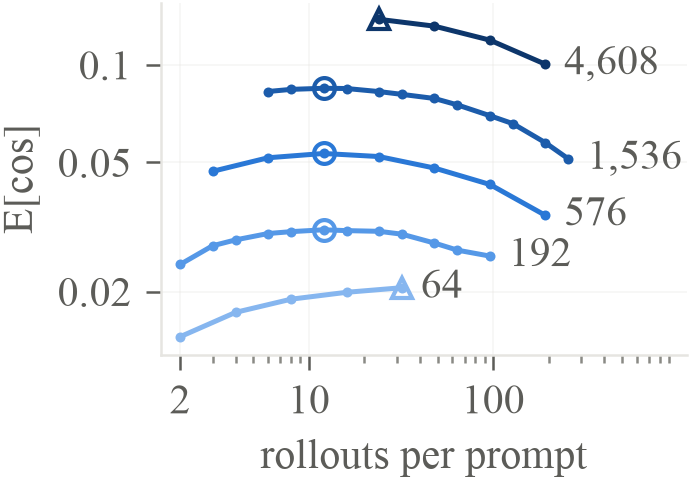}
    \end{minipage}\hfill
    \begin{minipage}[c]{0.45\textwidth}
    \centering\includegraphics[width=\linewidth]{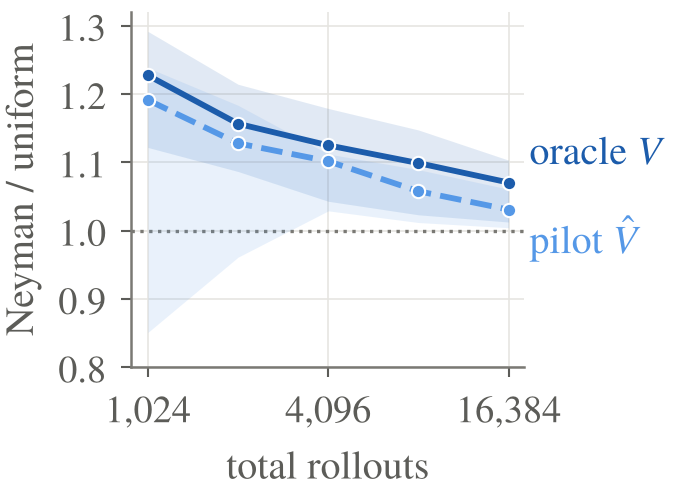}
    \end{minipage}

    \caption{(a) Allocation curve for various total rollout budgets, for Qwen3-4B at step 200. Triangles mark truncated optima, limited by our ceiling of 256 prompts; circles mark interior optima. (b) Cosine with a high-budget disjoint GRPO target under Neyman allocation, divided by the cosine under uniform allocation at the same total budget, on 256 prompts with the first 512 rollouts of each. Lines show the median over the four models and shading the range; values above 1 favor Neyman allocation. Each model with its full pool: \autoref{fig:app-pilot}. Neyman allocation, both with oracle and half-budget estimated $V$, outperforms uniform allocation on all but two measured settings (Qwen3-0.6B base with estimated $V$ at 1{,}024 and 2{,}048 rollouts: 0.85 and 0.96).}
    \label{fig:optimal-rollout-allocation}
\end{figure}

\takeaway{On a typical prompt, thousands of rollouts are required to converge on a policy gradient direction (two estimates of $B_q$ rollouts each reach cosine 0.5; against the exact gradient, $B_q/3$ suffice). This requirement tracks the per-prompt gradient noise scale and the reward variance $V(1-V)$, and decreases after training.}

\subsection{Cross-Prompt Structure}

\textbf{Setup.} Beyond noise within a single prompt, we measure the degree to which policy gradients across prompts compose or interfere with one another.
To do this, we estimate each prompt's gradient from all of its rollouts and compute the normalized Gram matrix between all prompts' estimated policy gradients.

\textbf{Multi-prompt gradient noise model.} The per-prompt noise scales and the cross-prompt Gram combine into a prediction of batch-level gradient noise: with $n_q$ rollouts on prompt $q$ and a group-mean baseline, $\cos(\hat g, g) \approx \big(1 + \sum_q \sigma_q^2 (n_q-1)^{-1} / \|\sum_q \bar g_q\|^2\big)^{-1/2}$ (\autoref{sec:app_two_level}).

\textbf{Results.} As expected, early in training policy gradients tend to point in the same direction as the policy learns rapidly.
Later in training, this broad shared structure vanishes and prompts can agree with or oppose one another; largely, updates between prompts are orthogonal, limiting the cross-prompt transfer of policy-gradient estimates for the sake of producing a denoised estimate.
\autoref{fig:cross-task-structure} illustrates this phenomenon in Qwen3-4B.
At step $0$, 85\% of policy-gradient pairs have positive cosine similarity, with a mean off-diagonal cosine value of $0.14$. By step 200, only 51\% of pairs are positive and the mean off-diagonal cosine is $+0.0008$.
Similar trends hold for other models. Across final checkpoints, the mean cosine similarity lies between $-0.0001$ and $+0.0008$, and the positive proportion between $50\%$ and $51\%$ (\autoref{tab:coherence}).

For the base model, a naive gradient-noise model that treats each prompt's gradient as orthogonal overpredicts the estimation noise, estimating a mean noise scale $\bar B$ (weighted by gradient norm) of 1,000--6,200 rollouts per prompt, while the noise scale of the batch gradient, which includes the signal shared across prompts, is 28--166 (\autoref{tab:app-noise-summary}). With the measured Gram matrix, this model predicts the Monte-Carlo agreement to within 5\% at every checkpoint, while treating prompts as orthogonal misses by 86--94\% at the base models (\autoref{fig:noise-model}, \autoref{tab:app-noise-summary}).
For trained models, however, cross-prompt policy gradients become roughly orthogonal and gradient noise becomes easier to estimate without knowing cross-prompt geometry; even a simple model on the reward variance $\kappa /(V(1-V))$ predicts the Monte-Carlo cosine similarity to the target within 3--15\% (\autoref{tab:app-noise-summary}).

\takeaway{Cross-prompt agreement disappears after training; estimating the batch gradient later in training requires covering a larger set of prompts, which we revisit in~\autoref{sec:optimal_rollout_allocation}.}

\subsection{Optimal Rollout Allocation}
\label{sec:optimal_rollout_allocation}

\textbf{Setup.} Given a budget of $T$ total rollouts, one may select a number of prompts $P$ and a number of rollouts per prompt $R$ such that $T = PR$.
For a fixed $T$, we can score each choice of $R$ by how well an $R$-rollout estimate approximates a much higher-budget target estimate constructed from the set of held-out rollouts across all prompts.

\textbf{Results.} This produces curves that can determine an optimal allocation, as in~\autoref{fig:optimal-rollout-allocation}; similar allocation curves are shown in~\autoref{fig:app-alloc-breadth}. The optimal number of rollouts is of the order the noise scale predicts, though the prediction is 1.4--3.1 times too large: 18--31 rollouts per prompt at trained checkpoints and 35--86 at the base models, against measured optima of 12--16 and 16--28. The predicted group size still reaches 96--100\% of the best agreement (\autoref{tab:app-alloc}).

We also study the effectiveness of non-uniform allocation. In particular, allocating rollouts proportional to the oracle $\sqrt{V(1-V)}$ of each problem \citep{neyman1934two,nguyen2026adaptive,zeng2025cures} improves estimation at lower budgets.
In the non-oracle case, we allocate half of our rollout budget uniformly across prompts to estimate $\hat{V}$ per problem, and the second half proportional to $\sqrt{\hat{V}(1-\hat{V})}$ with estimates provided from the pilot rollouts; this resembles the pipeline from~\citet{kim2026spend} and XRPO~\citep{bamba2025xrpo}.
We again see faster convergence among lower budgets than uniform sampling, suggesting the merits of low-budget pass-rate estimation for rollout budget allocation.

\takeaway{We can determine the optimal per-prompt rollout budget via Monte-Carlo simulation on our sketches. Using an initial set of rollouts to estimate pass rates and then allocating dynamically outperforms uniform allocation, especially for smaller rollout budgets.}

\subsection{Baselines and Objectives}
\label{sec:baselines_and_objectives}

\begin{figure}[t]
    \centering
    \includegraphics[width=\textwidth]{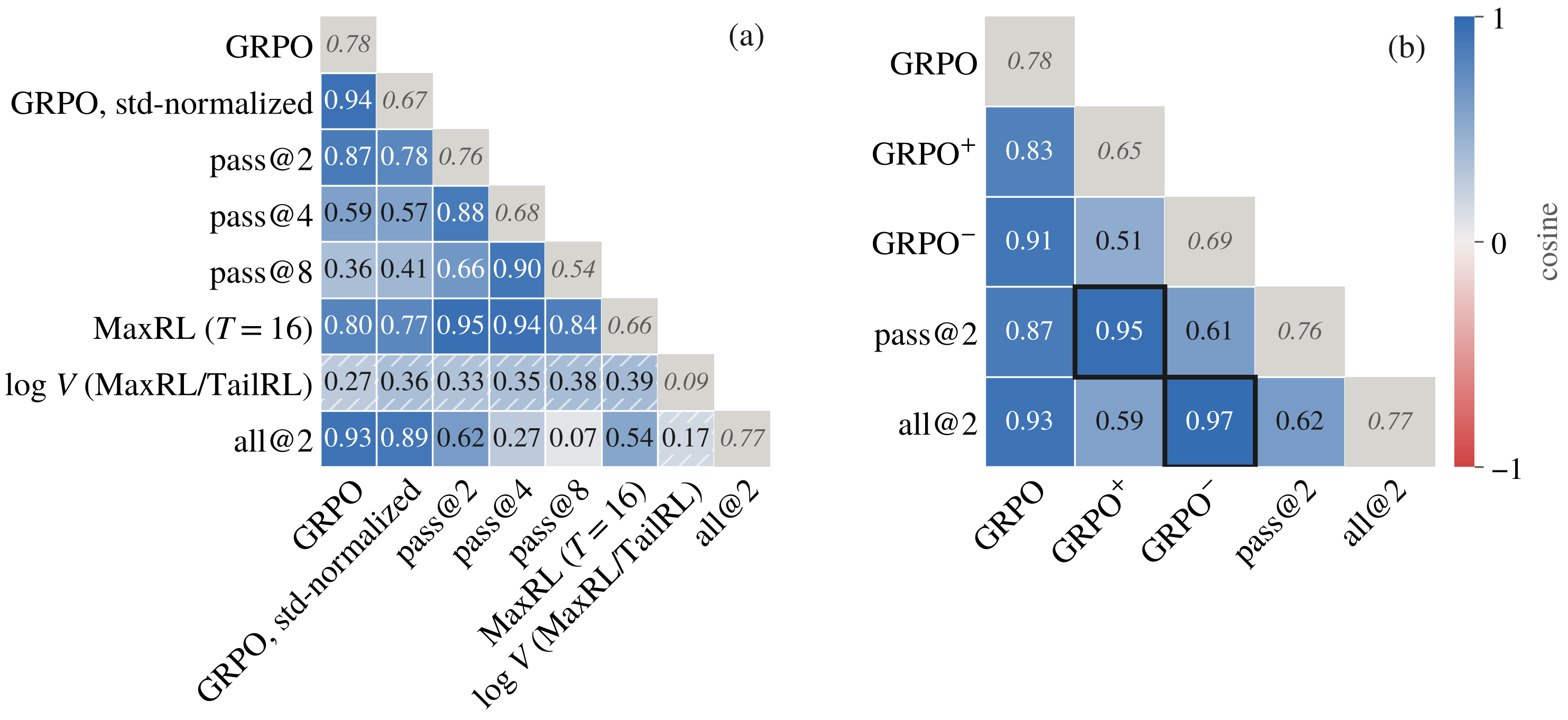}
    \caption{Cosine similarity between estimated objective and target objective. Qwen3-4B, step 200. Left: pairs of objectives. Right: GRPO, its successful-rollout (GRPO$^{+}$) and failed-rollout (GRPO$^{-}$) gradients, pass@2 and all@2. Every model, base and final checkpoints: \autoref{fig:app-objective-grid}, \autoref{fig:app-target-family-grid}. Diagonal: split-half reliability of each objective. Hatched: an objective with reliability below 0.2, whose cosines are mostly noise. Noise-corrected values: \autoref{tab:target-crosshalf}.}
    \label{fig:objective_gram}
\end{figure}

\textbf{Setup: baselines.} In expectation, changing the baseline does not affect the policy gradient, although in practice it may lead to different optimization trajectories and convergence over the course of training~\citep{chung2021beyond}.
For various choices of baseline, we measure within-prompt gradient noise as in~\autoref{sec:within_prompt_noise}.
In addition to GRPO, we evaluate fixed-$V$ baselines for various $V$, as well as the theoretically minimum-variance baseline which is composed of the mean reward weighted by squared per-trajectory norms~\citep{greensmith2004variance}.

\textbf{Results: baselines.} With 16 rollouts per prompt on the 256 breadth prompts, the group mean is more reliable than every fixed baseline and the pooled pass rate at every trained checkpoint, and within 0.007 of the minimum-variance baseline (\autoref{tab:baselines-models}(b)). At the base Qwen3-0.6B and 1.7B, the fixed baseline $V = 0$ is as reliable or more. On the 16 depth prompts at 512 rollouts, no fixed baseline beats the group mean by more than 0.002, though with only 7--13 prompts per checkpoint most of these differences are within noise (\autoref{tab:baselines-n05}). Further measures: \autoref{tab:baselines}.

\textbf{Setup: objectives.} Beyond baseline convergence, we measure the degree to which different optimization objectives align with one another.
We measure several different optimization objectives: pass@1 (standard REINFORCE); pass@k \citep{walder2025pass,chen2025pass,tang2025optimizing}; MaxRL \citep{tajwar2026maxrl}; and TailRL \citep{ramasubramanian2026tailrl}.
Details of each are in~\autoref{sec:app_other_objectives}.

Additionally, we show that the following proposition holds both theoretically and empirically:

\textbf{Proposition 1.} \textit{With binary rewards and GRPO-style group-mean baselines, the gradient over successful trajectories is, up to a scaling factor, an unbiased estimate of the gradient of the} pass@2\textit{ objective. The gradient over unsuccessful trajectories is, up to the same factor, an unbiased estimate of the gradient of the} all@2\textit{ objective, the probability that two independently drawn trajectories are both correct.}

\textbf{Proof.} See~\autoref{sec:app_positive_negative_proof}.

\textbf{Results: objectives.}
Cross-objective alignment is shown in~\autoref{fig:objective_gram}; \autoref{tab:target-crosshalf} corrects these cosines for estimation noise in both targets.
As expected, the pass@$k$ objectives deviate from the standard pass@1 objective as $k$ increases; pass@2 aligns with the positive gradients of GRPO and all@2 with the negative gradients, as predicted by the above identity.
The pass@2 / all@2 identity holds strongly for all models tested, with the exception of Qwen3-0.6B at the beginning of training, for which the set of negative trajectories has a much noisier gradient than the set of positive trajectories (split-half reliability 0.20 against 0.76, \autoref{tab:app-target-splithalf}; noise-corrected cosine still only 0.44, \autoref{tab:target-crosshalf}).

\takeaway{Objectives that weigh differently among prompts diverge over the course of training. GRPO positives track pass@2 and negatives track all@2, confirming the theory.}

\section{Sketching Training Trajectories}
\label{sec:trajectory_tracing}

Here we propose and validate a mechanism for tracking gradient geometry within a given training run, which we term \textit{trajectory tracing}.
Sketching is cheap and easily parallelizable, and can therefore run inside training.
At each optimizer step we sketch the minibatch gradient, Adam-preconditioned gradient, momentum and Adam update, costing 64 KB per step for the flat sketches, or roughly 100 MB over a 1,600-step training run (about 1.9 MB per step at Qwen3-1.7B with the per-group sketches).
By replaying the sketched updates, with their cached norms, we estimate checkpoint displacement to within 1\%.
Collecting such statistics at every step allows us to track relative displacement over the whole training trajectory, rather than being limited to a fixed set of checkpoints.

\textbf{Setup.} We trace online GRPO on Qwen3-0.6B, 1.7B and 4B trained on DAPO-Math-17k over 1,600 optimizer steps. Each rollout batch is split into 16 optimizer steps of 32 prompts, so each rollout is used in one step, and gradient clipping is never active. The recorded updates do not include decoupled weight decay, so $R$ and the null describe the Adam update alone (\autoref{sec:app_runs}).
If the updates were filtered via momentum and did not share a noise direction, for timesteps $t$ the net displacement would grow as $t^{1/2}$.
Further, the ratio $R$ of net displacement to the root sum of squared step norms, $\sqrt{\sum_t\| m_t \|^2}$, would be $\sqrt{(1+\beta_1)/(1-\beta_1)} \approx 4.36$ for $\beta_1=0.9$ (\autoref{sec:app_momentum_null}).

\textbf{Results.} All three runs exceed the null only slightly: $R$ is 4.44, 4.68 and 4.52, 2--8\% above the null and above its 95\% range (\autoref{tab:tracing-main}), and $\|\Delta_t\|$ grows as $t^{0.53}$ to $t^{0.62}$, after the learning-rate warmup.
A second null, which gives each run's recorded gradients random signs, is also centered at 4.35 (\autoref{sec:app_tracing}). Part of the excess comes from the learning-rate warmup: after step 160, $R$ is within this null's range for Qwen3-0.6B and Qwen3-4B, and above it for Qwen3-1.7B (\autoref{tab:tracing-null}). An $R$ near the null is consistent with updates that are mostly noise, but also with a signal that changes direction. If the directed part of the updates keeps a constant direction, it is small next to the noise over this horizon (0.5--1\% of each step's norm), as the noise scales of \autoref{sec:gradient_geometry_snapshots} predict for 32 prompts per step; since it grows as $t^2$ in $\|\Delta_t\|^2$ and the noise as $t$, it should dominate over longer horizons, as in reports of near-linear weight dynamics over full runs~\citep{wang2026linear}.
While progress towards the final direction rises monotonically and nearly linearly, a momentum-filtered random walk does as well (\autoref{sec:app_momentum_null}). Comparing training paradigms by tracing, with matched data, step sizes and optimizer state, is left to future work.

\begin{table}[t]
    \centering
    \small
    \caption{Ratio of net displacement to the root sum of squared step norms, and the fitted growth exponent $\alpha$ of net displacement as a function of optimization step. Null: 200 simulated runs of independent Gaussian noise through momentum ($\beta_1 = 0.9$) with the same number of steps.}
    \label{tab:tracing-main}
    \input{\tabdir/tab_tracing_main.tex}
\end{table}

\section{Related Work}

\textbf{Gradient noise and batch size.}
\citet{ilyas2020closer} find that policy-gradient and value estimates in critic-based continuous control correlate poorly with the true gradient at standard sample sizes, more so later in training; we make the corresponding measurement for full-model gradients in RLVR.
The gradient noise scale relates gradient statistics to batch sizes~\citep{mccandlish2018empirical,zhang2025how,merrill2025critical}; gradient diversity~\citep{yin2018gradient}, stiffness~\citep{fort2019stiffness} and coherent gradients~\citep{chatterjee2020coherent} describe agreement between examples.
\citet{cheng2026isocompute} find that the compute-optimal number of rollouts per prompt grows with the budget and then saturates, and that the number of prompts per batch mainly affects stability; see also \citet{khatri2025art}.

\textbf{Estimators, baselines and objectives.}
Baselines are analyzed as control variates~\citep{greensmith2004variance}, though they also affect learned behavior~\citep{chung2021beyond}.
Leave-one-out and group-mean baselines~\citep{kool2019buy,ahmadian2024back,shao2024deepseekmath} are standard in RLVR~\citep{guo2025deepseekr1,lambert2025tulu}; DAPO~\citep{yu2025dapo} and Dr.~GRPO~\citep{liu2025understanding} change GRPO's sampling and normalization, and FADE~\citep{decugis2026fade} analyzes the effects of positive and negative gradients in GRPO on policy diversity. 
\citet{zhou2026demystifying} analyze the GRPO gradient as a U-statistic, decompose its error into prompt-sampling, within-prompt and baseline terms and derive a budget-independent group size, and \citet{tang2026generalisation} derive rules for allocating rollouts between prompts, with a two-stage sampling split~\citep{cochran1977sampling}; we measure the quantities that these models depend on.
Pass@$k$ and best-of-$N$ objectives~\citep{tang2025optimizing,walder2025pass,chen2025pass,chow2025inference} assign higher implicit weight to harder problems to avoid trading pass@$k$ for pass@$1$~\citep{yue2025does}; MaxRL~\citep{tajwar2026maxrl} and TailRL~\citep{ramasubramanian2026tailrl} target the log pass rate and the reward's upper tail; one work finds success training only on failures to preserve pass@$k$~\citep{zhu2025surprising}. \citet{thrampoulidis2026advantage} connect advantage shaping to pass@$k$ policy gradients.
We measure the agreement between these objectives.

\textbf{Rollout allocation.}
Our variance-optimal sampling derives from~\citet{neyman1934two}, and matches similar Neyman-sampling-based approaches such as
VIP~\citep{nguyen2026adaptive} and CurES~\citep{zeng2025cures}. GVM~\citep{yao2025optimizing} allocates samples to minimize gradient variance in rejection sampling, XRPO~\citep{bamba2025xrpo} spends half of its rollout budget to estimate problem difficulty, and Knapsack RL~\citep{li2026knapsack} and pilot-based filtering~\citep{kim2026spend} allocate by expected learning signal; others select prompts by predicted difficulty~\citep{zheng2025act,zhang2025speed}, and Reinforce-Ada~\citep{xiong2025reinforce} samples adaptively, noting that small pilots miss hard prompts.

\textbf{Gradient geometry in LLM training.}
Prior measurements in LLM RL use LoRA gradients~\citep{chen2026unlearnability}, final-layer gradients~\citep{barakat2026why,guo2026gupo}, linking pass@$k$ and pass@1 via interference, or task-aggregated gradients~\citep{wu2025imbalanced,cai2026advancing}.
In weight space, RLVR updates are sparse~\citep{mukherjee2025reinforcement}, avoid principal directions~\citep{zhu2025path} and evolve nearly linearly~\citep{wang2026linear}; on-policy RL stays closer to the base model than SFT~\citep{shenfeld2026rl,chu2025sft}; training moves in a small subspace~\citep{gurari2018gradient,li2018measuring}.

\textbf{Sketching and projecting gradients.}
CountSketch and other random sketching projections preserve inner products in lower-dimensional vector spaces~\citep{charikar2002finding,johnson1984extensions,achlioptas2003database,weinberger2009feature,woodruff2014sketching}.
Sketched gradients can also be used for data attribution during training~\citep{pruthi2020estimating,park2023trak,xia2024less,choe2025what,schioppa2024efficient}.
The empirical neural tangent kernel (eNTK)~\citep{jacot2018neural,mohamadi2023fast} measures inner products between gradients, and is often approximated with language-model-head gradients~\citep{malladi2023kernel}.

\section{Discussion}

We use sketched gradients to measure geometry in large-scale RLVR pipelines.
Given the relatively cheap cost, we propose that sketched gradients should be part of the standard set of metrics collected over the course of a run, alongside standard gradient norm statistics.
Greater understanding of the optimization dynamics of large models may yield greater insight into their learned behaviors, allowing for more informed training and post-training of models than would be possible by the existing suites of metrics used during training.

\section*{Reproducibility Statement}

Code for training, gradient sketching, probing and analysis is available at \url{https://github.com/Sean-OB/gradient-sketching}. The repository contains the data behind each figure and table, a reduced dataset on which the main analyses run end to end, and, for every training run and probed checkpoint, its settings and a patch against the public SkyRL framework. The full-scale gradient caches are not included because of their size. Experimental settings are detailed in~\autoref{sec:app_experimental_details}.

\section*{AI Use Statement}

We used large language models (LLM-based coding and writing agents) as follows. \emph{Implementing methods and running experiments:} LLMs implemented the data-collection pipeline (gradient sketching inside the training framework), the analysis code and the generation of figures and tables, under the authors' direction, and launched and monitored experiments; the authors specified the methods and checked the outputs. \emph{Writing:} the authors wrote the main text; LLMs suggested edits, including citations, figure captions and corrections, which the authors reviewed and accepted or rewrote. Much of the appendix prose was drafted with LLM assistance and edited by the authors. The illustrative pipeline figure (Figure~\ref{fig:main-pipeline-explanation}) was generated with LLM assistance under the authors' guidance. The authors take full responsibility for the content.

\bibliography{iclr2025_conference}
\bibliographystyle{iclr2025_conference}

\newpage
\appendix

\section*{Appendix}

\begingroup\hypersetup{hidelinks}\small
\apptocsec{sec:app_theory}{Theory}
\apptocsub{sec:app_countsketch_proofs}{Variance of Sketched Inner Products and Cosines}
\apptocsub{sec:app_baselines}{Baselines and Per-Rollout Noise}
\apptocsub{sec:app_positive_negative_proof}{Proposition 1: GRPO Positive and Negative Gradients}
\apptocsub{sec:app_rel_model}{Per-Prompt Reliability}
\apptocsub{sec:app_two_level}{Batch Noise and Optimal Allocation}
\apptocsub{sec:app_weighted}{Weighted Targets}
\apptocsub{sec:app_momentum_null}{Momentum-Filtered Noise}
\apptocsec{sec:app_experimental_details}{Experimental Details}
\apptocsub{sec:app_settings}{Models, Data and Training}
\apptocsub{sec:app_pools}{Snapshot Pools}
\apptocsub{sec:app_conventions}{Reliability Conventions}
\apptocsub{sec:app_runs}{Trajectory Runs}
\apptocsec{sec:app_countsketch}{Sketch Validation}
\apptocsub{sec:app_sketch_layout}{Sketch Layout}
\apptocsub{sec:app_metrics}{Fidelity Metrics}
\apptocsub{sec:app_per_component_proxies}{Validation Results}
\apptocsub{sec:app_adam}{Adam-Preconditioned Gradients}
\apptocsec{sec:app_within}{Within-Prompt Noise}
\apptocsub{sec:app_noise_pass}{Noise Scale and Pass Rate}
\apptocsec{sec:app_cross}{Cross-Prompt Structure}
\apptocsec{sec:app_alloc}{Rollout Allocation}
\apptocsec{sec:app_targets}{Baselines and Objectives}
\apptocsub{sec:app_baselines_results}{Baselines}
\apptocsub{sec:app_other_objectives}{Objectives}
\apptocsub{sec:app_succfail}{Successful and Failed Rollouts}
\apptocsec{sec:app_tracing}{Trajectory Tracing}
\apptocsec{sec:app_staleness}{One Step of Staleness and Clipping Rules}
\apptocsec{sec:app_limitations}{Limitations}
\endgroup

\clearpage
\section{Theory}
\label{sec:app_theory}
\subsection{Variance of Sketched Inner Products and Cosines}
\label{sec:app_countsketch_proofs}
Let $h:[d_\theta]\to[d_{sketch}]$ be drawn from a pairwise-independent family and $s:[d_\theta]\to\{\pm1\}$ from a four-wise independent family, and write $\delta_{ij} = \mathbf{1}[h(i) = h(j)]$, so that $\Ex\,\delta_{ij} = 1/d_{sketch}$ for $i \ne j$.

\textbf{Inner products.} Expanding the sketch,
\begin{equation}
\langle S(a), S(b)\rangle = \sum_{k=1}^{D}\ \sum_{i,j:\,h(i)=h(j)=k} s(i)s(j)\,a_i b_j = \langle a, b\rangle + \sum_{i\ne j} s(i)s(j)\,\delta_{ij}\,a_i b_j .
\label{eq:app-cs-expand}
\end{equation}
Since $\Ex[s(i)s(j)] = 0$ for $i \ne j$, the sketched inner product is unbiased. For $i\ne j$ and $k \ne l$, $\Ex[s(i)s(j)s(k)s(l)]$ is 1 if $\{k,l\} = \{i,j\}$ and 0 otherwise, so
\begin{equation}
\mathrm{Var}\,\langle S(a), S(b)\rangle = \frac{1}{D}\sum_{i\ne j}\big(a_i^2 b_j^2 + a_i b_i a_j b_j\big) = \frac{1}{D}\Big(\|a\|^2\|b\|^2 + \langle a, b\rangle^2 - 2\sum_i a_i^2 b_i^2\Big).
\label{eq:app-cs-var-ip}
\end{equation}

\textbf{Cosines.} Take unit vectors $a, b$ with $c = \langle a, b\rangle$ (the $c_{ij}$ of \autoref{sec:app_metrics}, for one pair), and write each sketched quantity as its exact value plus a fluctuation:
\[
\langle S(a), S(b)\rangle = c + \varepsilon_{ab},\qquad \|S(a)\|^2 = 1 + \varepsilon_{aa},\qquad \|S(b)\|^2 = 1 + \varepsilon_{bb}.
\]
To first order in the fluctuations,
\[
\cos\big(S(a), S(b)\big) = \frac{c + \varepsilon_{ab}}{\sqrt{(1+\varepsilon_{aa})(1+\varepsilon_{bb})}} \approx c + \varepsilon_{ab} - \frac{c}{2}\big(\varepsilon_{aa} + \varepsilon_{bb}\big) = c + \sum_{i\ne j} s(i)s(j)\,\delta_{ij}\,M_{ij},
\]
with $M = ab^\top - \frac{c}{2}(aa^\top + bb^\top)$. The variance of the last sum is $\frac{2}{D}\sum_{i\ne j}(M^{s}_{ij})^2$, where $M^{s} = \frac12(M + M^\top)$. A direct computation gives $\|M^{s}\|_F^2 = \frac12(1-c^2)^2$ and $M^{s}_{ii} = a_ib_i - \frac{c}{2}(a_i^2 + b_i^2)$, so
\begin{equation}
\mathrm{Var}\,\cos\big(S(a), S(b)\big) \approx \frac{1}{D}\Big[(1-c^2)^2 - 2\sum_i\Big(a_ib_i - \frac{c}{2}(a_i^2 + b_i^2)\Big)^2\Big] \le \frac{(1-c^2)^2}{D} \le \frac{1}{D},
\label{eq:app-cs-var-cos}
\end{equation}
and the bias of the sketched cosine is of order $1/d_{sketch}$. When each vector's energy is spread over many coordinates the diagonal correction is negligible, and summing \eqref{eq:app-cs-var-cos} over pairs predicts the Gram error of a sketch from the exact cosines alone.

\subsection{Baselines and Per-Rollout Noise}
\label{sec:app_baselines}
\textbf{Score identity.} For $\tau \sim \pith(\cdot\mid q)$,
\[
\Ex[g_\theta(\tau)] = \sum_\tau \pith(\tau\mid q)\,\nabla_\theta \log\pith(\tau\mid q) = \nabla_\theta \sum_\tau \pith(\tau\mid q) = 0 .
\]
Hence for any baseline $b$ that is conditionally independent of $\tau_i$ given $q$,
\[
\Ex\big[(r_i - b)\,g_\theta(\tau_i)\big] = \Ex\big[r\,g_\theta(\tau)\big] = \nabla_\theta V(q).
\]

\textbf{Group mean.} With $\hat V = \frac1n\sum_j r_j$ and the leave-one-out mean $\hat V_{-i} = \frac{1}{n-1}\sum_{j\ne i} r_j$,
\[
r_i - \hat V = \frac{n-1}{n}\big(r_i - \hat V_{-i}\big),
\]
so the group-mean advantage is $\frac{n-1}{n}$ times the RLOO advantage~\citep{kool2019buy,ahmadian2024back}, and $\Ex[\hat g_q] = \frac{n-1}{n}\nabla_\theta V(q)$.

\textbf{Control variate.} Writing the estimate as $\frac1n\sum_j r_j\,g_\theta(\tau_j) - b\,\bar g$, with $\bar g$ the group's mean score ($\Ex\,\bar g = 0$), the baseline is the coefficient of a control variate. The scalar that minimizes the trace of the covariance is
\[
b^\ast = \frac{\sum_i \|g_\theta(\tau_i)\|^2\, r_i}{\sum_i \|g_\theta(\tau_i)\|^2}
\]
\citep{greensmith2004variance}, the min-variance baseline of \autoref{tab:baselines}; under $T^{+} = T^{-}$ (\autoref{tab:app-score-norms}) its expectation is $V$.

\subsection{Proposition 1: GRPO Positive and Negative Gradients}
\label{sec:app_positive_negative_proof}

\textbf{Proposition 1.} \textit{With binary rewards and GRPO-style group-mean baselines, the gradient over successful trajectories is, up to a scaling factor, an unbiased estimate of the gradient of the} pass@2\textit{ objective. The gradient over unsuccessful trajectories is, up to the same factor, an unbiased estimate of the gradient of the} all@2\textit{ objective, the probability that two independently drawn trajectories are both correct.}

\textbf{Proof.} First, define the pass@2 and all@2 objectives.

\begin{align*}
    J_{pass@2}(\pi) &= \Ex_{q \sim p(q)}
    \left[
    1 - (1- V^{\pi}(q))^2
    \right] \\
    J_{all@2}(\pi) &= \Ex_{q \sim p(q)}
    \left[
    V^{\pi}(q)^2
    \right] \\
\end{align*}

As $p(q)$ does not depend on $\pi$, differentiating each objective yields:

\begin{align*}
\nabla_{\theta} J_{pass@2}(\pi_\theta) &= 2\Ex_{q \sim p(q)}
    \left[
    \left(1-V^{\pi_{\theta}}(q)\right) \nabla_{\theta} V^{\pi_{\theta}}(q)
    \right] \\
\nabla_{\theta} J_{all@2}(\pi_\theta) &= 2\Ex_{q \sim p(q)}
    \left[
    V^{\pi_{\theta}}(q) \nabla_{\theta} V^{\pi_{\theta}}(q)
    \right] \\
\end{align*}

Note that $\nabla_{\theta} V^{\pi_\theta}(q)$ is simply the policy gradient on prompt $q$ under policy $\pi_{\theta}$.
This gradient is invariant to the choice of baseline, and thus can be estimated either from purely positive samples or purely negative samples (by setting the baseline $V = 0$ or $V = 1$, respectively).

Let $g_+(q)$ be the mean gradient over all positive samples, and $g_-(q)$ be the mean gradient over all negative samples, with the expectation taken with respect to $\pi_\theta$.

\begin{align*}
    g_+(q) &= \Ex_{\substack{\tau_+ \sim \pi_{\theta}(\tau_+|q) \\ r(\tau_+) = 1}} \left[
    \nabla_{\theta} \log \pi_{\theta}(\tau_+|q)
    \right] \\
    g_-(q) &= \Ex_{\substack{\tau_- \sim \pi_{\theta}(\tau_-|q) \\ r(\tau_-) = 0}} \left[
    \nabla_{\theta} \log \pi_{\theta}(\tau_-|q)
    \right] \\
    \nabla_{\theta} V^{\pi_\theta}(q) &= V^{\pi_\theta}(q) g_+(q) = -(1-  V^{\pi_\theta}(q))g_-(q)
\end{align*}

Substituting into the pass@2 and all@2 estimators and omitting the shared factor of $2$, we obtain:

\begin{align*}
\nabla_{\theta} J_{pass@2}(\pi_\theta) &= \Ex_{q \sim p(q)}
    \left[
    \left(V^{\pi_{\theta}} \left(1-V^{\pi_{\theta}}\right)(q)\right) g_+(q)
    \right] \\
\nabla_{\theta} J_{all@2}(\pi_\theta) &= \Ex_{q \sim p(q)}
    \left[
    -\left(V^{\pi_{\theta}} \left(1-V^{\pi_{\theta}}\right)(q)\right) g_-(q)
    \right] \\
\end{align*}

Noting that the GRPO gradient is simply $\hat{V}\left(1-\hat{V} \right)(\hat{g}_+ - \hat{g}_-)$, and that, with $k_+ \sim \mathrm{Bin}(k, V)$ successes, $\Ex[\hat V(1-\hat V)\,\hat g_+] = \frac{k-1}{k}(1-V)\nabla V = \frac{k-1}{2k}\nabla\,\mathrm{pass@}2$ and $\Ex[-\hat V(1-\hat V)\,\hat g_-] = \frac{k-1}{k}V\nabla V = \frac{k-1}{2k}\nabla\,\mathrm{all@}2$ exactly, we see that the successful-trajectory gradients estimate the pass@2 gradient, while the unsuccessful-trajectory gradients estimate the all@2 gradient.

\subsection{Per-Prompt Reliability}
\label{sec:app_rel_model}
Write the estimates from $n$ and $m$ disjoint rollouts of prompt $q$ as
\[
\hat g^{(n)}_q = \bar g_q + e_n,\qquad \hat g^{(m)}_q = \bar g_q + e_m,\qquad \Ex\|e_n\|^2 = \frac{B_q\,\|\bar g_q\|^2}{n},
\]
with independent errors that have no preferred alignment with $\bar g_q$ or with each other. In high dimension,
\[
\big\langle \hat g^{(n)}_q, \hat g^{(m)}_q\big\rangle \approx \|\bar g_q\|^2, \qquad \big\|\hat g^{(n)}_q\big\|^2 \approx \|\bar g_q\|^2\Big(1 + \frac{B_q}{n}\Big),
\]
which gives
\begin{equation}
R_q(n;m) \approx \big[(1 + B_q/n)(1+B_q/m)\big]^{-1/2}.
\label{eq:rel_model}
\end{equation}
Three cases matter:
\begin{itemize}
\item two estimates of equal size ($m = n$): $R_q = (1 + B_q/n)^{-1}$, which equals $\frac12$ at $n = B_q$;
\item a much larger reference ($m \to \infty$): $R_q = (1 + B_q/n)^{-1/2}$, which equals $\frac12$ at $n = B_q/3$;
\item the prompt's remaining rollouts ($m = 2048 - n$): the crossing solves $(1 + B_q/n)\big(1 + B_q/(2048 - n)\big) = 4$, which has a solution only if $B_q \le 1{,}024$, half the pool.
\end{itemize}

\subsection{Batch Noise and Optimal Allocation}
\label{sec:app_two_level}
\textbf{Batch error.} Prompt $q$ receives $n_q$ rollouts. Write $\hat g_q = \bar g_q + e_q$ with independent errors, $\Ex\, e_q = 0$ and, for the group-mean baseline rescaled by $n_q/(n_q-1)$ to remove its bias,
\[
\Ex\|e_q\|^2 \approx \frac{\sigma_q^2}{n_q - 1}.
\]
For $\hat g = \sum_q \hat g_q$ and $g = \sum_q \bar g_q$, independence gives
\[
\Ex\|\hat g - g\|^2 \approx \sum_q \frac{\sigma_q^2}{n_q - 1},
\]
and if the error has no preferred alignment with $g$, $\cos^2(\hat g, g) \approx \|g\|^2/\big(\|g\|^2 + \Ex\|\hat g - g\|^2\big)$, which gives
\begin{equation}
\cos(\hat g, g) \approx \bigg(1 + \frac{\sum_q \sigma_q^2/(n_q-1)}{\big\|\sum_q\bar g_q\big\|^2}\bigg)^{-1/2}.
\label{eq:batch_noise}
\end{equation} With equal allocation $n_q = n$, the numerator is $\sum_q \|\bar g_q\|^2 B_q/(n-1) = \bar B\sum_q\|\bar g_q\|^2/(n-1)$, so the relevant average noise scale is the norm-weighted mean $\bar B$.

\textbf{Random prompts.} Draw $P$ prompts i.i.d.\ with $n$ rollouts each, let $\hat g_{P,n} = \frac1P\sum_q \hat g_q$, and let $s^2 = \Ex_q\|\bar g_q\|^2$ and $g = \Ex_q\bar g_q$, so that $\|g\|^2 = \rho\, s^2$. Then
\[
\Ex\|\hat g_{P,n} - g\|^2 \approx \frac{s^2}{P}\Big((1-\rho) + \frac{\bar B}{n-1}\Big),
\]
which gives
\begin{equation}
\cos(\hat g, g) \approx \bigg(1 + \frac{(1-\rho) + \bar B/(n-1)}{\rho P}\bigg)^{-1/2};
\label{eq:two_level}
\end{equation} drawing $P$ of $N$ pool prompts without replacement multiplies the $(1-\rho)$ term by $(N-P)/(N-1)$. At a fixed budget $T = nP$ the error is proportional to
\[
\frac{1}{T}\Big[(1-\rho)\,n + \bar B\,\frac{n}{n-1}\Big],
\qquad\text{minimized at}\qquad (n^\ast - 1)^2 = \frac{\bar B}{1-\rho},
\]
independently of $T$: the optimal subsample size of two-stage sampling~\citep{cochran1977sampling}, and the form of the group-size result of \citet{zhou2026demystifying}.

\textbf{Neyman allocation.} Minimizing $\sum_q \sigma_q^2/m_q$ over $m_q = n_q - 1$ subject to $\sum_q m_q = M$ gives, from the Lagrangian,
\[
m_q = M\,\frac{\sigma_q}{\sum_{q'}\sigma_{q'}},\qquad \min\ \sum_q\frac{\sigma_q^2}{m_q} = \frac{\big(\sum_q\sigma_q\big)^2}{M}.
\]
Uniform allocation over $N$ prompts gives $N\sum_q\sigma_q^2/M$, a ratio of $N\sum_q\sigma_q^2/\big(\sum_q\sigma_q\big)^2 = 1 + \mathrm{CV}^2(\sigma_q)$. The Gram matrix enters only $\|g\|^2$, so the optimal allocation does not depend on it; under uniform prompt sampling only its trace and its total $\mathbf{1}^\top K\mathbf{1}$ enter \eqref{eq:two_level}, through the gradient diversity of \citet{yin2018gradient}. With a cap $n_q \le n_{\max}$ the optimum is $m_q = \min(n_{\max} - 1, \lambda\sigma_q)$, with $\lambda$ set by the budget.

\subsection{Weighted Targets}
\label{sec:app_weighted}
For a target $T = \sum_q w_q\hat g_q$ over a fixed prompt set, with orthogonal prompt directions and noise independent across prompts and halves, the split-half reliability is
\[
R_T \approx \frac{\sum_q u_q}{\sum_q u_q/R_q},\qquad u_q = w_q^2\|\bar g_q\|^2,
\]
the $u$-weighted harmonic mean of the per-prompt reliabilities. Objectives that put weight on prompts with pass rates near 0 or 1, such as pass@$k$ for large $k$ ($w_q = k(1-V)^{k-1}$) and the log pass rate ($w_q = 1/V$), therefore inherit the low reliability of those prompts. The formula assumes orthogonal prompt directions and is a lower bound when prompts share a direction: at the base models it fails (Qwen3-4B, GRPO: 0.38 predicted, 0.97 measured), and at trained checkpoints it is close (Qwen3-4B step 200: 0.74 against 0.77, the mean over 32 splits).

\subsection{Momentum-Filtered Noise}
\label{sec:app_momentum_null}
Let $g_t = G + \xi_t$ with $\xi_t$ i.i.d., $\Ex\,\xi_t = 0$, $\Ex\|\xi_t\|^2 = \sigma^2$, and $m_t = \beta m_{t-1} + (1-\beta)g_t$.

\textbf{Pure noise ($G = 0$).} In the stationary regime,
\[
\Ex\|m_t\|^2 = \sigma^2\,\frac{1-\beta}{1+\beta},\qquad \Ex\langle m_t, m_{t+k}\rangle = \beta^k\,\Ex\|m_t\|^2 .
\]
Each $\xi_s$ enters $\Delta_T = \sum_{t\le T} m_t$ with total weight $1 - \beta^{T-s+1}$, so for $T \gg 1/(1-\beta)$,
\[
\Ex\|\Delta_T\|^2 \approx T\sigma^2,\qquad \frac{\Ex\|\Delta_T\|^2}{\sum_t \Ex\|m_t\|^2} \approx \frac{1+\beta}{1-\beta}.
\]
The square root of this ratio is the straight-line ratio of \autoref{sec:trajectory_tracing}. Since $\Ex\langle m_t, \Delta_T\rangle \approx \sigma^2$, one update's cosine with the displacement is about $\sqrt{(1+\beta)/(1-\beta)}/\sqrt{T}$, against $1/\sqrt{T}$ for one raw gradient. This derivation assumes noise that is independent across steps, momentum at its stationary scale, and no warmup or clipping. Adam's second-moment estimate changes slowly compared with $1/(1-\beta_1)$ steps, so the same holds for the applied update in preconditioned coordinates: in the traced runs, the recorded update matches the bias-corrected moving average of the preconditioned gradient (median cosine 0.9999--1.0000 after the warmup), and the noise in the steps is close to isotropic (effective rank 858--1{,}295 over about 1{,}430 steps).

\FloatBarrier

\textbf{Projection onto the endpoint.} For $t \gg 1/(1-\beta)$, $\Ex\langle \Delta_t, \Delta_T\rangle \approx t\sigma^2$ and $\Ex\|\Delta_T\|^2 \approx T\sigma^2$, so the normalized projection $\langle \Delta_t, \Delta_T\rangle/\|\Delta_T\|^2 \approx t/T$. Each step's increment has mean about $\sigma^2$ and relative fluctuation about $\sqrt{T(1-\beta)/((1+\beta)\,d_{\mathrm{eff}})}$, where $d_{\mathrm{eff}}$ is the effective dimension of the noise. Under the null the trajectory therefore moves monotonically and nearly linearly along its own endpoint direction whenever $d_{\mathrm{eff}} \gg T(1-\beta)/(1+\beta)$ (about 84 for $T = 1{,}600$, $\beta = 0.9$), and the per-step cosine with the endpoint is about $1/\sqrt{T}$. Monotone progress is therefore not evidence of directed motion.
\clearpage
\section{Experimental Details}
\label{sec:app_experimental_details}

\subsection{Models, Data and Training}
\label{sec:app_settings}

\begin{table}[htbp]
\centering
\small
\caption{Experimental settings. The probed checkpoints (\S\ref{sec:validating_sketches} exact-gradient cells, \S\ref{sec:gradient_geometry_snapshots}) and the traced runs (\S\ref{sec:trajectory_tracing}, path validation) come from different training runs with different recipes.}
\label{tab:app-settings}
\begin{tabular}{@{}p{0.2\textwidth}p{0.75\textwidth}@{}}
\toprule
Item & Setting \\
\midrule
Models & Qwen3-0.6B-Base, Qwen3-1.7B-Base, Qwen3-4B-Base and Llama-3.1-8B-Instruct; for Llama, the ``base'' stage is the Instruct checkpoint before RL \\
\addlinespace
\multicolumn{2}{@{}l}{\emph{Probed checkpoints (\S\ref{sec:validating_sketches} cells, \S\ref{sec:gradient_geometry_snapshots})}} \\
Training & GRPO on DeepMath-103K (101{,}877 prompts after deduplication), 8 rollouts per prompt, clip 0.2/0.2, no length penalty, no dynamic-sampling filter; checkpoint $t$ is $16t$ optimizer steps of 256 sequences (step 200: 3{,}200 steps). \\
Checkpoints & base, step 20 (initial rise in reward) and the reward plateau (step 200; step 90 for Llama-3.1-8B-Instruct) \\
Probe prompts & DeepMath-103K rows (breadth 256, depth 16), from these checkpoints' training data \\
Probe sampling & temperature 1.0, at most 8{,}192 response tokens; breadth probes of 256 prompts $\times$ 512 rollouts per generation (8 strided shards of 32 prompts), depth probes of 16 prompts $\times$ 2{,}048 rollouts (4 shards of 4); the sketched stream is defined in \autoref{sec:app_pools} \\
\addlinespace
\multicolumn{2}{@{}l}{\emph{Traced runs (\S\ref{sec:trajectory_tracing}, path validation)}} \\
Data & DAPO-Math-17k (deduplicated, not English-filtered); math verifier \\
Algorithm & GRPO without standard-deviation normalization; dual-clip PPO ($\epsilon$ 0.2/0.28, $c = 10$) with token-mean loss; token-level truncated importance sampling at 2; no KL \\
Sampling & temperature 1.0, top-$p$ 1.0, at most 8{,}192 response and 2{,}048 prompt tokens \\
Batches & 512 prompts $\times$ 16 rollouts per rollout batch, taken as 16 optimizer steps of 32 prompts \\
Optimizer & AdamW, learning rate $10^{-6}$, 160 warmup steps, $\beta = (0.9, 0.999)$, weight decay 0.1, gradient clipping at 1.0 \\
Run options & Qwen3-0.6B and 1.7B: DAPO overlong penalty (buffer 4{,}096) with overlong filtering and the dynamic-sampling filter; Qwen3-4B: neither, 3 epochs \\
\addlinespace
Parallelism & FSDP with 8 ranks; rollouts from vLLM \\
Hardware & Nodes of 8 NVIDIA H100 GPUs; one node per training run \\
\bottomrule
\end{tabular}
\end{table}

\textbf{Step units.}
Checkpoints and validation paths are indexed by training step; exact checkpoint $t$ matches optimizer step $16t-1$ of the traces.
Trajectory statistics are indexed by optimizer step.

\subsection{Snapshot Pools}
\label{sec:app_pools}

\begin{figure}[htbp]
    \centering
    \includegraphics[width=\textwidth,height=0.8\textheight,keepaspectratio]{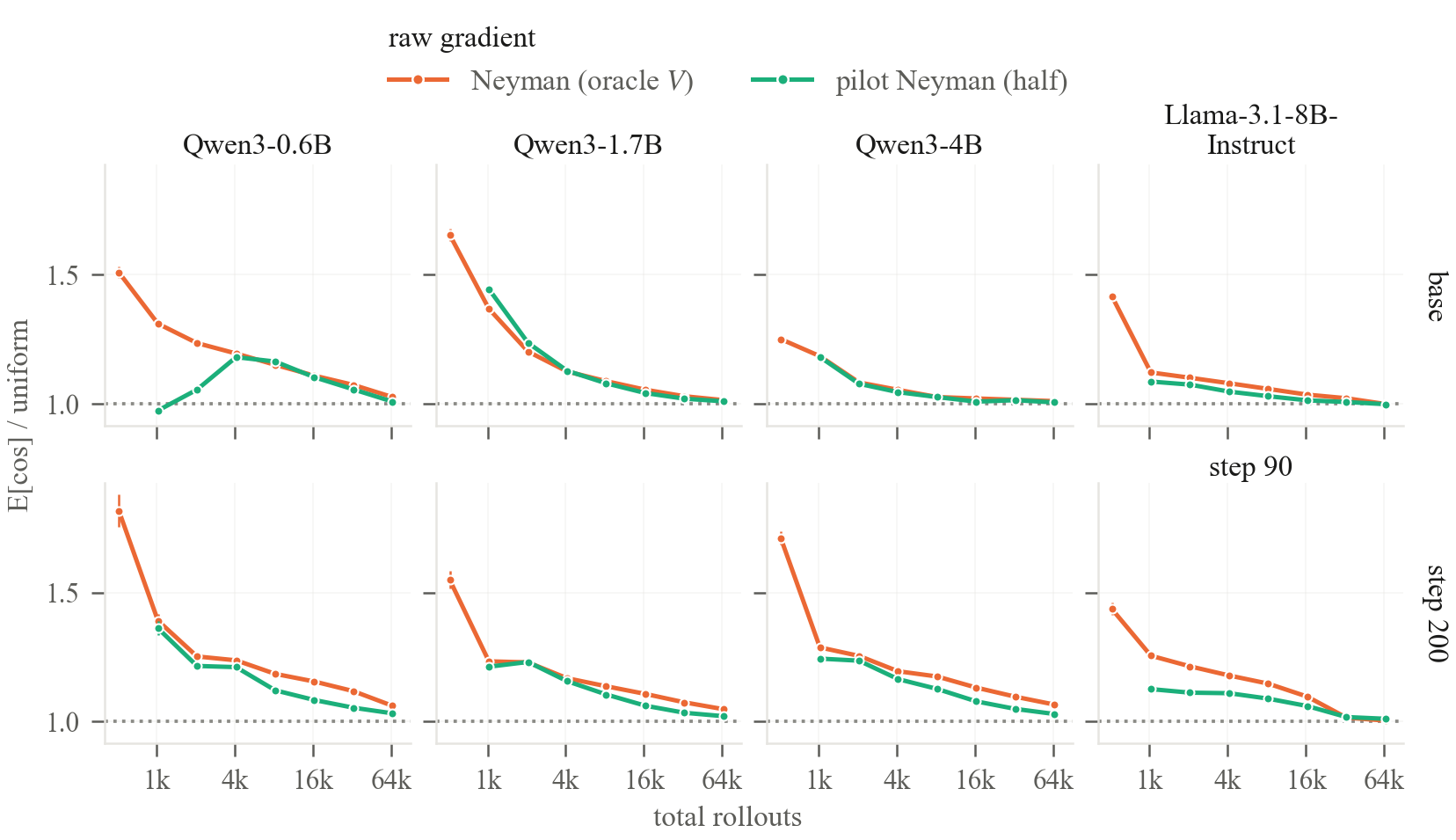}
    \caption{Gain in expected cosine over uniform allocation for Neyman allocation with oracle pass rates and for the two-stage pilot rule (half the budget uniform, the rest by the pilot $\hat V$), with each prompt's full pool (2{,}048 rollouts for Qwen3-4B, 1{,}024 for Qwen3-0.6B and 1.7B, 512 for Llama-3.1-8B-Instruct); \autoref{fig:optimal-rollout-allocation}(b) uses the first 512 rollouts of each prompt.}
    \label{fig:app-pilot}
\end{figure}

Unless otherwise mentioned, per-prompt reliability studies are computed over the 16 depth prompts with 2048 rollouts each; prompt allocation studies are computed over the 256 breadth prompts with the first 512 rollouts of each (\autoref{fig:app-pilot}: each prompt's full pool), and the other analyses of the breadth prompts use each prompt's full pool (\autoref{sec:gradient_geometry_snapshots}). Rollouts are collected from the same harness used during training, from DeepMath-103K problems, from the checkpoints' training distribution. Prompts with uniform reward receive no gradient under GRPO, and are therefore excluded from Gram-matrix analysis.
\textbf{Sketched stream.} For a rollout with response tokens $o_1, \dots, o_L$ we sketch $\nabla_\theta \sum_t w_t \log \pi_\theta(o_t \mid o_{<t})$, with $w_t = \pi_\theta(o_t \mid o_{<t})/\pi_{\mathrm{samp}}(o_t \mid o_{<t})$ held constant (log clamped at $\pm 20$, not truncated) and a plain sum over tokens, without length or loss normalization. It equals the score gradient of \autoref{sec:setup} when $w_t = 1$. Under the sampler, $\Ex[w_t \nabla \log \pi_\theta(o_t \mid o_{<t}) \mid o_{<t}] = 0$ for every token, so the expected estimate does not depend on the baseline. This needs the plain sum: dividing by the response length would make each token's weight depend on later tokens. When the sampler and the policy differ, the weights correct each token's own probability but not the distribution of the tokens before and after it, so the reward-weighted mean of the stream equals $\nabla_\theta V$ only when they agree. At a probed checkpoint the trainer and the sampler hold the same weights: over a response, the difference in log-probability averages 0.0006--0.002 nats per token and adds up to 0.31--0.70 nats (medians over responses). On fresh rollouts at Qwen3-4B step 21, per-prompt gradients from the weighted and unweighted streams have median cosine 0.997, and median $B_q$ is 630 against 622. The validation cells of \autoref{sec:validating_sketches} use the unweighted stream.

\subsection{Reliability Conventions}
\label{sec:app_conventions}

\begin{figure}[htbp]
    \centering
    \includegraphics[width=\textwidth,height=0.8\textheight,keepaspectratio]{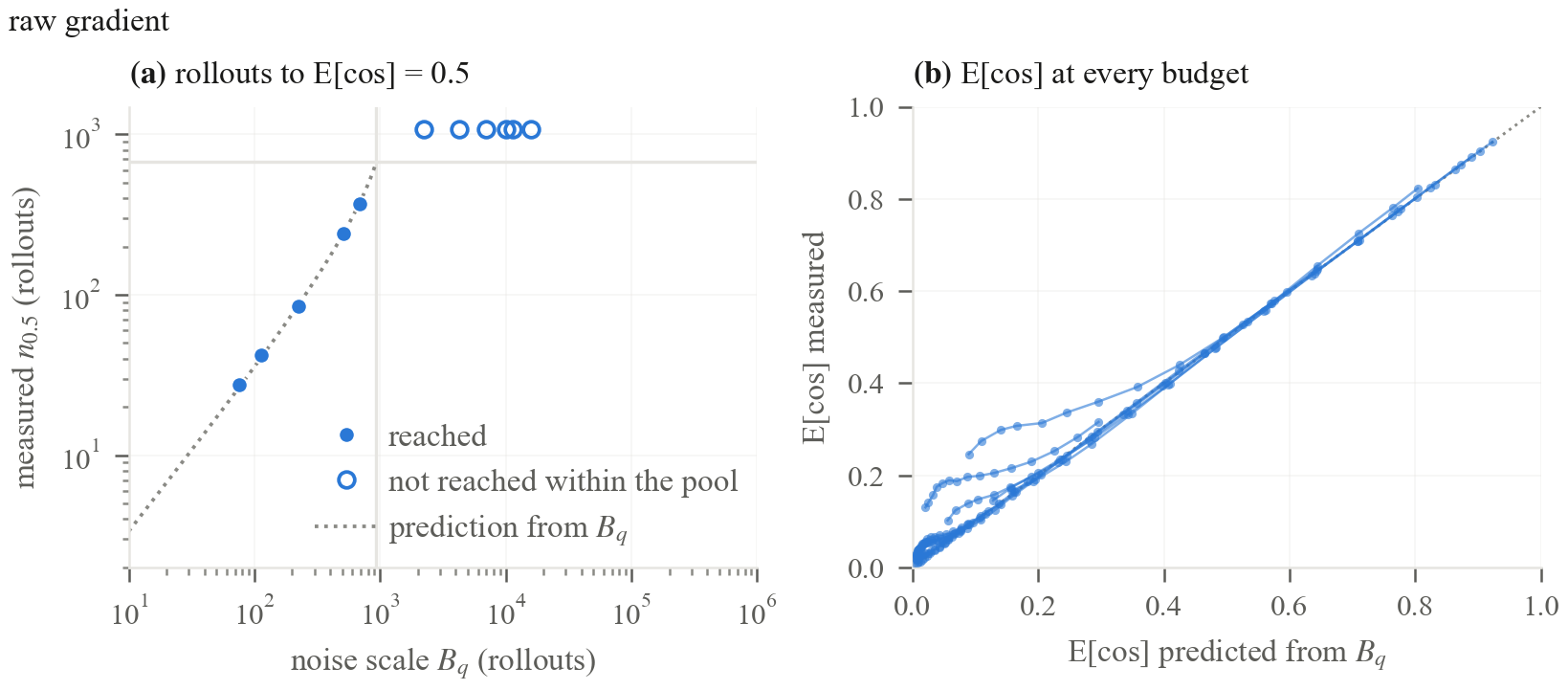}
    \caption{Per-prompt noise scale predicts per-prompt reliability, Qwen3-4B step 20. (a) Rollouts each prompt needs to reach cosine 0.5 with its remaining rollouts, against its noise scale $B_q$; hollow: not reached within the pool; dotted: the prediction of \eqref{eq:rel_model}. (b) Measured against predicted cosine at every budget, one line per prompt.}
    \label{fig:noise-scale}
\end{figure}

Per-prompt reliability is the expected cosine between the estimate from $n$ of a prompt's rollouts and the estimate from its remaining rollouts, averaged over random draws.
Under the \emph{conditional} convention both sets must contain both outcomes; under the \emph{unconditional} convention a zero estimate counts as cosine 0, so the unconditional value includes the chance that a small group carries no signal.
Aggregate targets use \emph{split-half} reliability: one random split of every prompt's rollouts into two halves, shared by all targets.
Where the median curve does not reach 0.5 within 512 rollouts, \autoref{tab:baselines-n05} also gives an extrapolation with a sigmoid in $\log n$ whose ceiling is fixed at 1, marked $^\dagger$. It estimates the budget a prompt would need with a larger pool. Against its remaining rollouts, a prompt whose noise scale exceeds half the pool cannot reach 0.5, so extrapolated values are not measurements; the last two blocks of \autoref{tab:baselines-n05} give measured values. Over the 142 depth curves, the median absolute difference between the measured curve and the one predicted from $B_q$ is 0.004--0.023 per checkpoint. Measured curves cross 0.5 for 46 of them, exactly the 46 the model predicts (one checkpoint: \autoref{fig:noise-scale}), and there the measured crossing is within 5\% of the predicted one at the median. With $B_q$ estimated from 512 rollouts per prompt, the model predicts each prompt's reliability measured on the other 1{,}536 (budgets 16--256) with a median absolute error of 0.01--0.04 at 10 of 12 checkpoints and of up to 0.06 at Qwen3-0.6B step 200 and Llama-3.1-8B-Instruct step 90.

{\centering\footnotesize
\begin{tabular}{@{}p{0.19\linewidth}p{0.27\linewidth}p{0.17\linewidth}p{0.24\linewidth}@{}}
\toprule
Convention & Reference & Cosine 0.5 at & Used in \\
\midrule
Remaining rollouts & the prompt's other $N - n$ rollouts & solution of \eqref{eq:rel_model}, only if $B_q \le N/2$ & Fig.~\ref{fig:cross-task-structure}(c), Figs.~\ref{fig:noise-scale}, \ref{fig:app-rel-curves-grid}, Tables~\ref{tab:reliability-budget}, \ref{tab:baselines}, \ref{tab:baselines-n05}, \ref{tab:baselines-models} \\
Equal size & an independent estimate from $n$ rollouts & $n = B_q$ & noise scales of \autoref{sec:within_prompt_noise}, \autoref{tab:app-noise-summary}; reliable prompts of \autoref{tab:prompt-splithalf} (two halves of each pool) \\
Exact gradient & the expected gradient & $n = B_q/3$ & \autoref{sec:app_rel_model} \\
Split-half & the target on the other half of every prompt's rollouts & -- & Tables~\ref{tab:app-target-splithalf}, \ref{tab:target-crosshalf}, Figs.~\ref{fig:objective_gram}, \ref{fig:app-objective-grid}, \ref{fig:app-target-family-grid}; as the reference of the batch agreement in Figs.~\ref{fig:optimal-rollout-allocation}, \ref{fig:noise-model}, \ref{fig:app-alloc-breadth}, \ref{fig:app-pilot} and \autoref{tab:app-alloc} \\
\bottomrule
\end{tabular}\par}

\subsection{Trajectory Runs}
\label{sec:app_runs}

We trace online GRPO on Qwen3-0.6B, 1.7B and 4B, and online and offline positives-only training on Qwen3-4B (positives only: advantage 1 on successful rollouts and 0 on failures; offline: plain SFT on a fixed set of the base model's successful rollouts), to determine whether centered gradient coefficients or online samples govern the optimization geometry; their statistics are in \autoref{tab:tracing}.
At every optimizer step we sketch the batch gradient $g$, the preconditioned gradient $g/\sqrt{\hat v}$, the momentum $m$ and the applied update $\hat m/\sqrt{\hat v}$, flat (width 4{,}096, 16\,KB each) and per group, with one hash table for all steps, and store their exact per-group norms.
Matched comparisons use 1{,}575--1{,}600 optimizer steps. \autoref{tab:app-path} compares the replayed path with the checkpoint displacement after removing the decoupled weight decay, $\theta_k - P_k\theta_0$, where $P_k$ is the product of the per-step factors $1 - \eta_t\lambda$. The decay is not small: at the last checkpoint compared (2{,}640, 4{,}000 and 1{,}200 steps), it moves the weights by 33\%, 38\% and 10\% of the Adam displacement for Qwen3-0.6B, 1.7B and 4B. It is nearly orthogonal to the Adam path, so the total displacement is only 0.4--7\% longer. Adding the decay to every step raises $R$ by 0.14, 0.15 and 0.02 (at 1{,}584, 1{,}600 and 1{,}200 steps), and would raise the null by about as much (0.15, 0.16 and 0.02, computed with the decay orthogonal to the null's displacement). We therefore leave it out of $R$ and the null in \autoref{sec:trajectory_tracing}.

\FloatBarrier

\clearpage
\section{Sketch Validation}
\label{sec:app_countsketch}

\subsection{Sketch Layout}
\label{sec:app_sketch_layout}
The per-group sketch applies an independent sketch of width 1{,}024 to each parameter group and concatenates the results. In the validation cells the groups are the blocks plus the embedding, head and final norm (31 groups at 0.6B, 39 at 4B; $3.2$--$4.0\times10^4$ numbers per gradient). In the snapshot pools the attention, MLP and normalization of each block are separate groups (87 at 0.6B and 1.7B, 111 at 4B; $0.9$--$1.1\times10^5$ numbers). A flat sketch of width 4{,}096 is stored alongside and is used for \autoref{tab:coherence}, the Llama-3.1-8B pool and the trajectory statistics of \autoref{sec:trajectory_tracing}. Cosines are formed from sketched norms; exact per-group norms are stored for magnitudes.

\subsection{Fidelity Metrics}
\label{sec:app_metrics}
To validate sketches, we cache a set of full gradients and compute its normalized Gram matrix.
For a set of gradients $g_1, \cdots, g_k$, the normalized Gram matrix is defined by $G_{ij} = \cos \left(g_i, g_j \right)$.
Then, for various proposed sketches $S_1, \cdots, S_M$ we construct the approximate Gram matrix $\hat{G}^{(m)}_{ij} = \cos \left( S_m(g_i), S_m(g_j) \right)$. For convenience, let $c_{ij} = \cos(g_i, g_j)$ and $\hat{c}_{ij} = \cos(S(g_i), S(g_j))$ for some sketch $S$.

We evaluate $\hat{G}$ candidates in two ways. First, we measure the root mean square of the off-diagonal residual between the Gram matrices (its Frobenius norm over $\sqrt{k(k-1)}$). We refer to this as the \textbf{Gram error}. Normalizing by the Frobenius norm of the off-diagonal part of the true Gram matrix gives the relative Gram error $J_{Gram}^{rel}$.
A null predictor that always predicts zero would achieve a relative Gram error of $1$.

\begin{align*}
J_{Gram}(S_m) &= \frac{\left\| G -\hat{G}^{(m)} \right\|_F}{\sqrt{k(k-1)}} = \sqrt{\frac{1}{k(k-1)}\sum_{i \neq j} \left( c_{ij} - \hat{c}_{ij} \right)^2} \\
J^{\mathrm{rel}}_{\mathrm{Gram}}(S_m)
  &= \sqrt{ \frac{ \sum_{i \neq j} \left( c_{ij} - \hat{c}_{ij} \right)^2 }
                { \sum_{i \neq j} c_{ij}^2 } }
\end{align*}

Next, we can measure how well an optimization trajectory's geometry is preserved by a given sketch.
By caching the exact update norms along with their sketches, we can replay the trajectory from the starting parameters to any arbitrary point in the optimization sequence.
We may then compute our estimated displacement from the original model parameters at a given checkpoint step, and compare it against the actual cached checkpoint's displacement.
We formalize this cost below as the relative error of our sketch-estimated displacement norm against the true displacement norm, and term this metric the \textbf{path reconstruction error}.
We similarly consider the relative error $J_{path}^{(t),rel}$.

\begin{align*}
  \| \theta_t - \theta_0 \|^2
    &= \sum_{i=1}^t \sum_{j=1}^t \| m_i \| \| m_j \| \cos(m_i, m_j), \\
  \hat{L}_t(S_m)
    &\triangleq \sqrt{\sum_{i=1}^t \sum_{j=1}^t \| m_i \| \| m_j \| \cos\big(S_m(m_i), S_m(m_j)\big)}, \\
  J^{(t)}_{\mathrm{path}}(S_m)
    &\triangleq \left| \, \| \theta_t - \theta_0 \| - \hat{L}_t(S_m) \, \right|; \hspace{15pt}
  J^{(t),\mathrm{rel}}_{\mathrm{path}}(S_m)
    \triangleq \frac{J^{(t)}_{\mathrm{path}}(S_m)}{\| \theta_t - \theta_0 \|}.
\end{align*}

\subsection{Validation Results}
\label{sec:app_per_component_proxies}

\begin{figure}[htbp]
    \centering
    \includegraphics[width=\textwidth]{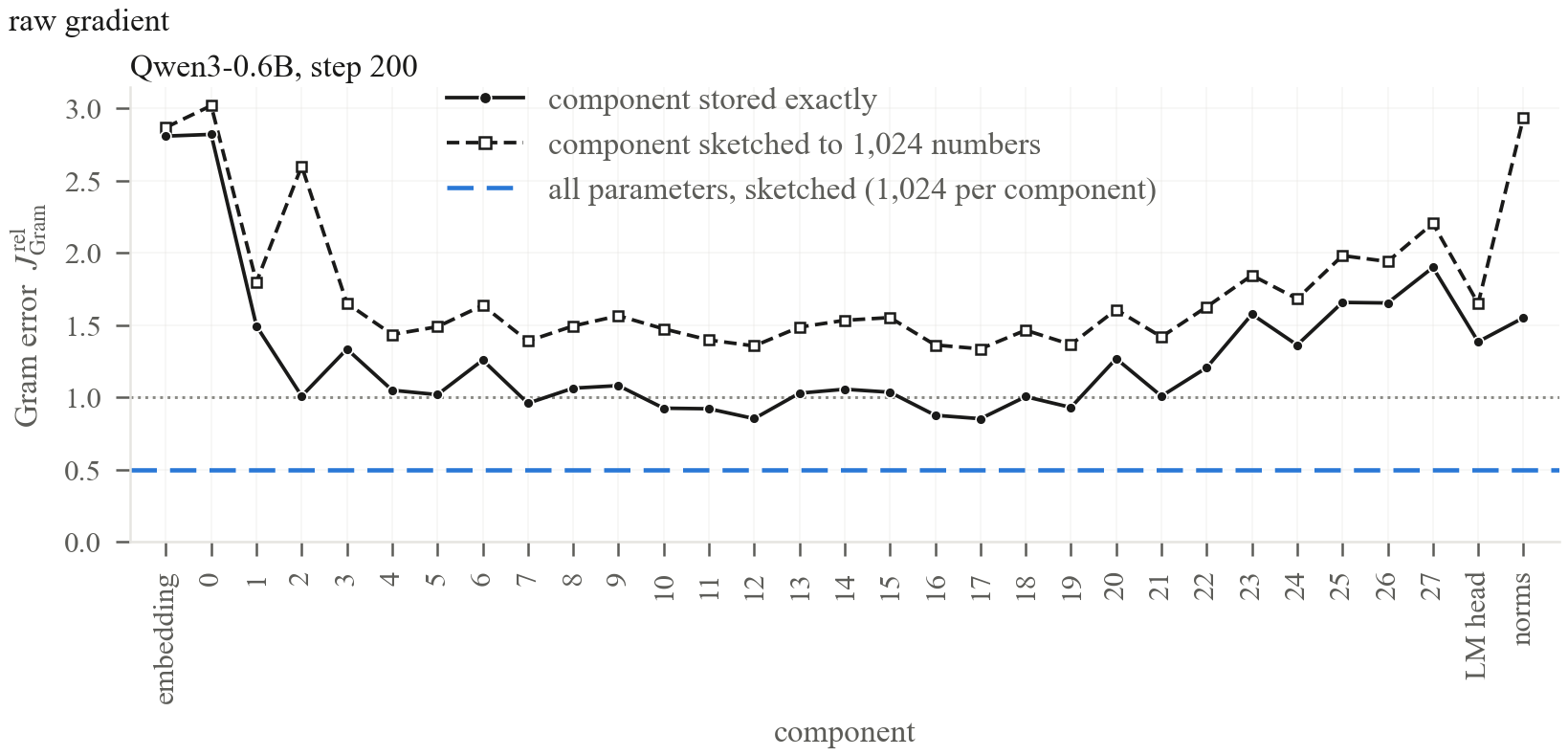}
    \caption{Proxies per-layer for the whole-model gradient geometry.}
    \label{fig:per-component-proxies}
\end{figure}

Stored exactly, the best single block has Gram error 0.18--0.85 depending on the cell (median block 0.22--1.06), against 0.09--0.71 for the all-parameter sketch (\autoref{fig:sketch-fidelity-curves}; per block for one cell: \autoref{fig:per-component-proxies}). The only block that beats the sketch in any cell is block 2 of Qwen3-1.7B at step 200 (0.52 against 0.71).
At step 200 the absolute error of the sketch keeps falling with width while the LM head and the last block stay above the error of predicting zero; relative errors look large because the exact cosines are small (root mean square 0.03--0.06).

\begin{center}
\small
\captionof{table}{Path reconstruction error at the final checkpoint, against the Adam-only checkpoint displacement: all parameters at 1{,}024 buckets per group, and the last block and head at the largest sketch width tested (3{,}072 and 1{,}024 numbers).
The path sums the applied Adam updates scaled by the learning rate, after gradient clipping.}
\label{tab:app-path}
\begin{tabular}{@{}lccc@{}}
\toprule
Run & All parameters & Last block & LM head \\
\midrule
Qwen3-0.6B, to step 165 & 0.83\% & 2.61\% & 2.99\% \\
Qwen3-1.7B, to step 250 & 0.43\% & 1.01\% & 25.3\% \\
Qwen3-4B, to step 75    & 0.97\% & 1.48\% & 27.5\% \\
\bottomrule
\end{tabular}
\end{center}

\input{\tabdir/tab_gram_error.tex}

\FloatBarrier

\subsection{Adam-Preconditioned Gradients}
\label{sec:app_adam}
At each checkpoint beyond the base model we also sketch the Adam-preconditioned gradient, $g/(\sqrt{\hat v}+\epsilon)$ with the checkpoint's own second-moment estimate, from the same backward pass; base models have no optimizer state of their own. The preconditioned results follow the raw-gradient trends. The all-parameter sketch validates better in preconditioned space, with relative Gram error 0.21 against 0.50 at 1{,}024 buckets per group, while the LM head and the last block stored exactly stay above predicting zero (\autoref{tab:app-adam-gram-error}). At 16 rollouts per prompt, the group-mean or the minimum-variance baseline is the most reliable, or within 0.01 of it, in every trained cell. Proposition~1 holds in both metrics: the corrected cosines of GRPO$^{+}$ with pass@2 and of GRPO$^{-}$ with all@2 are 0.97--1.03 in preconditioned space, against 0.97--1.01 raw (\autoref{tab:target-crosshalf}). The gains of Neyman and pilot allocation over uniform agree with the raw values to within 0.06, except the pilot for Qwen3-0.6B at 2{,}048 rollouts (1.38 against 1.15). The best number of rollouts per prompt agrees within two Monte-Carlo standard errors at 25--32 of the 26--32 budgets per cell, except Qwen3-1.7B at step 20, where the preconditioned optimum moves to 256 rollouts per prompt (96 without the embedding group).

\input{\tabdir/tab_adam_gram_error.tex}
\FloatBarrier

\clearpage
\section{Within-Prompt Noise}
\label{sec:app_within}

\begin{figure}[htbp]
    \centering
    \includegraphics[width=\textwidth,height=0.8\textheight,keepaspectratio]{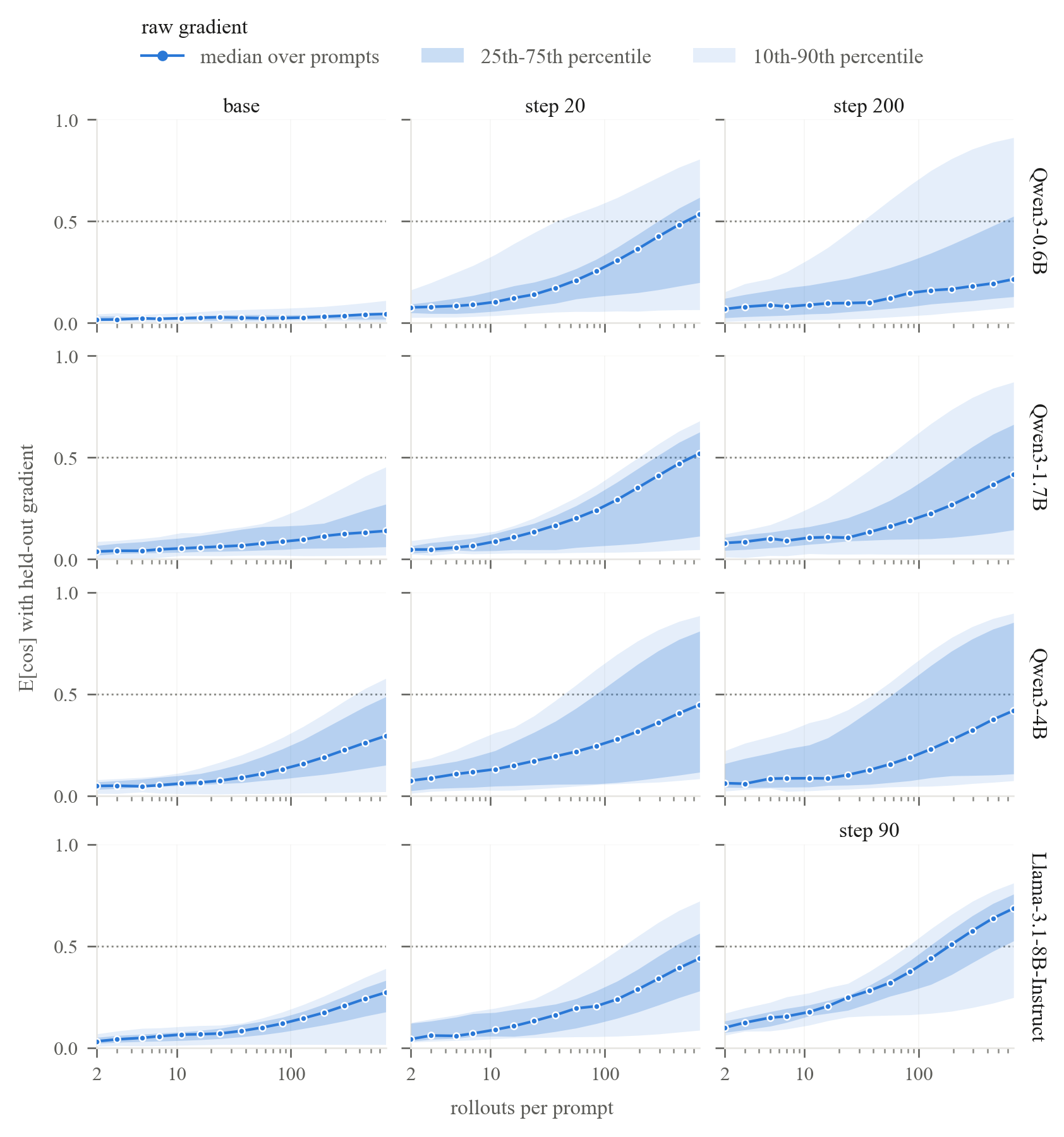}
    \caption{Per-prompt reliability against rollouts per prompt, every model and checkpoint (cosine with the estimate from the prompt's remaining rollouts, 16 depth prompts, draws with both outcomes in each set): median over prompts with 25--75th and 10--90th percentile bands.}
    \label{fig:app-rel-curves-grid}
\end{figure}

\input{\tabdir/tab_reliability_budget.tex}

\subsection{Noise Scale and Pass Rate}
\label{sec:app_noise_pass}

\begin{figure}[htbp]
    \centering
    \includegraphics[width=\textwidth]{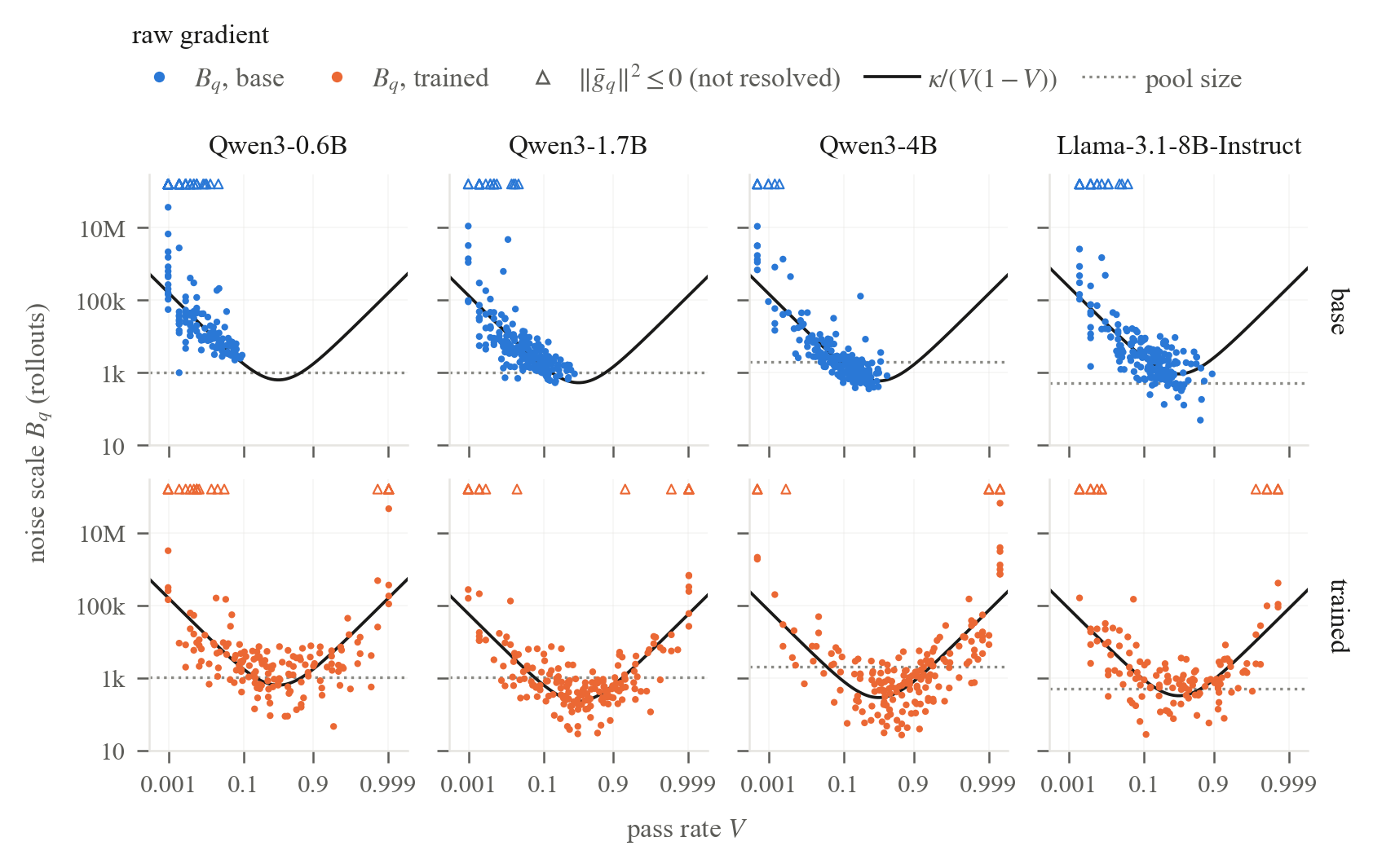}
    \caption{Per-prompt noise scale against pass rate, base model (top) and final checkpoint (bottom), with the fit $\kappa/(V(1-V))$ (line); triangles: prompts whose signal is not resolved ($\|\bar g_q\|^2$ estimate $\le 0$), counted as $B_q = \infty$ in the medians; dotted: pool size.}
    \label{fig:app-noise-vs-pass}
\end{figure}

\begin{figure}[htbp]
    \centering
    \includegraphics[width=\textwidth,height=0.8\textheight,keepaspectratio]{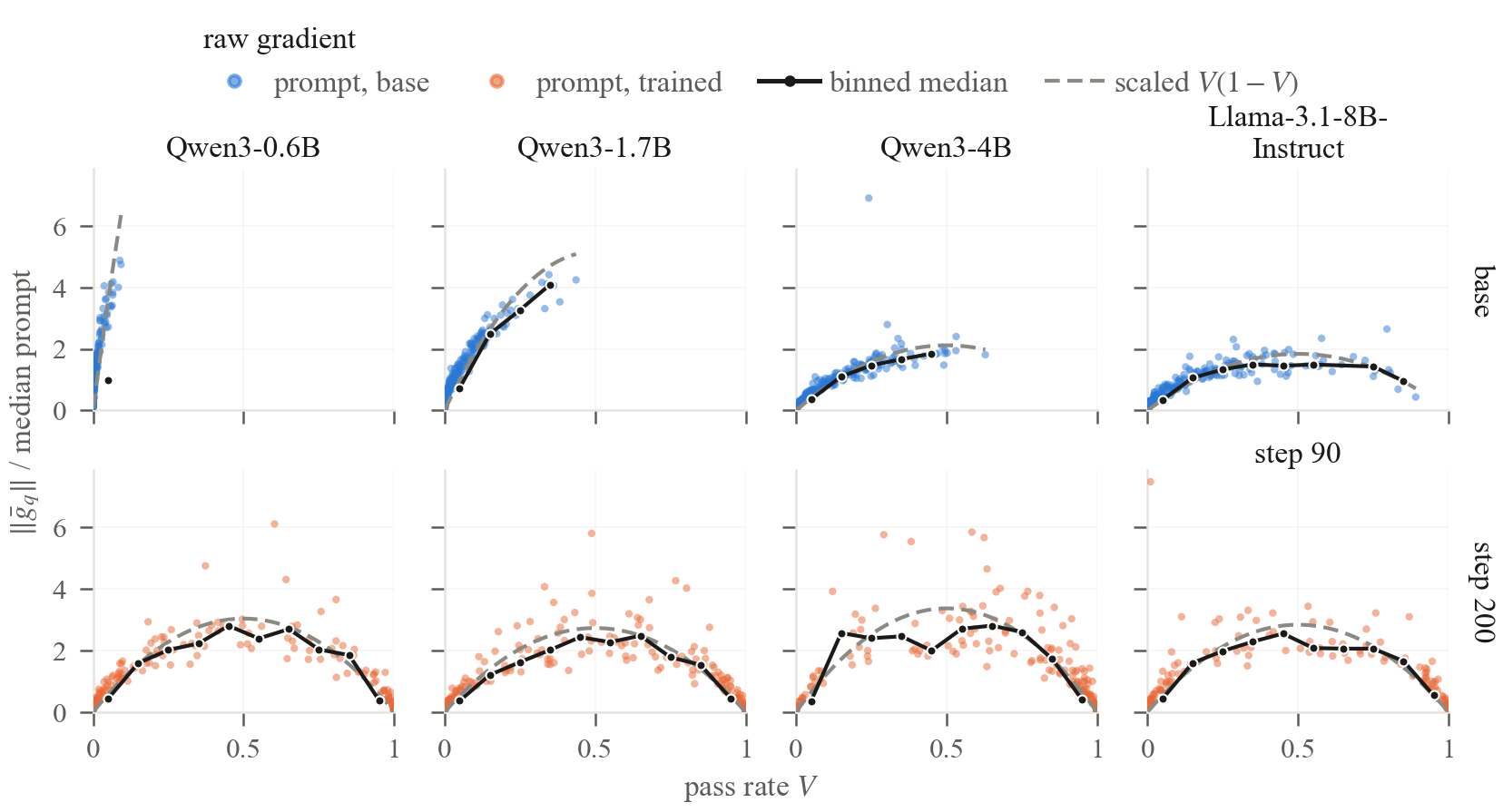}
    \caption{Per-prompt gradient norm, relative to the median prompt, against pass rate, with binned medians and a scaled $V(1-V)$.}
    \label{fig:app-norms}
\end{figure}

Per-prompt noise scales follow $B_q \approx \kappa/(V(1-V))$ with one constant per checkpoint ($\kappa$ = 57--233; \autoref{fig:app-noise-vs-pass}). In log space the fit explains 41--76\% of the variance across prompts, against a split-half reliability of $\log B_q$ itself of 0.58--0.90, so pass rate captures much of the predictable variation. Weighting by measured gradient norms (\autoref{fig:app-norms}), the mean noise scale is 2.2--3.8 times below the median prompt's at trained checkpoints and 1.0--6.9 times below it at the base model. At the base model, including the cross-prompt signal lowers the batch-level noise scale by a further factor of 19 to 59 (\autoref{tab:app-noise-summary}).

\textbf{Uncertainty of the median noise scale.} The intervals of \autoref{tab:app-noise-summary} combine a bootstrap over prompts with the estimation error of each $B_q$ (from 200 random halves of each prompt's pool); the spread between prompts dominates. Counting unresolved prompts as $B_q = \infty$ rather than leaving them out raises the medians by 7--35\%, and from 13{,}898 to 43{,}022 at Qwen3-0.6B base. A lower bound on each unresolved prompt's $B_q$ (the noise estimate divided by the signal estimate plus 1.96 standard errors) lies above the cell median for every unresolved prompt in six of eight cells, for 89\% of them at Qwen3-1.7B base and for 40\% at Qwen3-0.6B base, where the median is not identified (the prompt bootstrap alone bounds it below by 25{,}122). From the first half of each prompt's rollouts, the median changes by at most 14\% in six of eight cells (Spearman correlation of $\log B_q$ with the full pool 0.81--0.97); at Qwen3-0.6B it rises by 29\% (step 200) and 92\% (base), as more prompts become unresolved. Two independent sketches of the same depth rollouts (unweighted stream) give $\log B_q$ with Spearman correlation 0.90--1.00 and a median ratio of 0.95--1.04, except at Qwen3-0.6B base (1.44), where the signal is at the sketch's noise floor. On the 16 depth prompts the interval of the median spans one to two orders of magnitude and is unbounded at four of the 12 checkpoints, so statements about levels use the 256-prompt collection.

\begin{figure}[htbp]
    \centering
    \includegraphics[width=\textwidth,height=0.8\textheight,keepaspectratio]{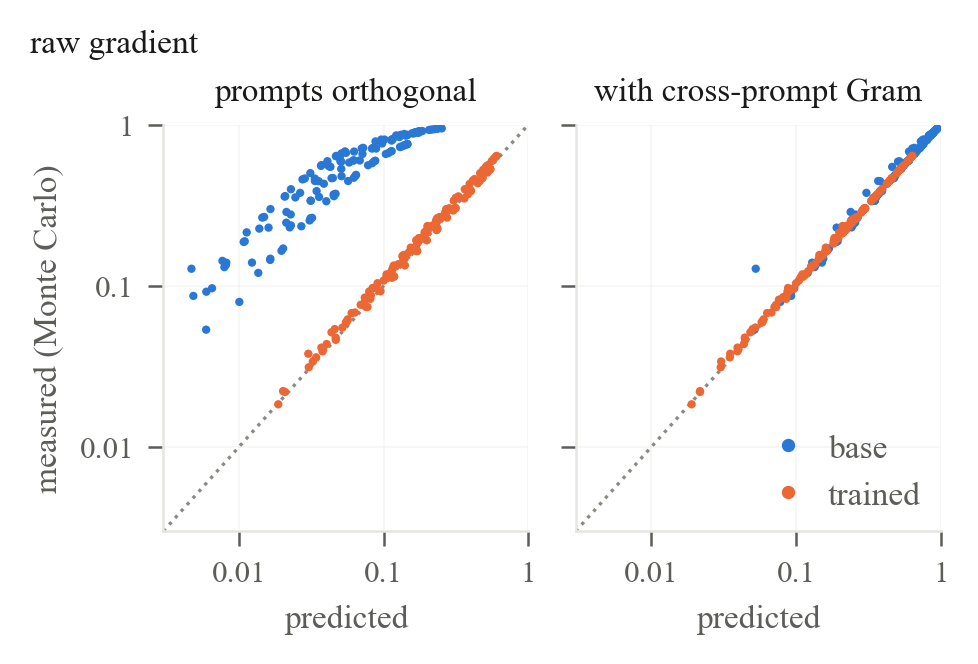}
    \caption{Batch agreement predicted by \eqref{eq:batch_noise} against the Monte-Carlo value, for every checkpoint, allocation rule and budget: treating prompts as orthogonal (left), and with the measured cross-prompt Gram (right). Median relative errors per cell: \autoref{tab:app-noise-summary}.}
    \label{fig:noise-model}
\end{figure}

\begin{table}[htbp]
\centering
\footnotesize
\setlength{\tabcolsep}{3pt}
\caption{Noise scales in rollouts, 256 breadth prompts per checkpoint (2{,}048 rollouts per prompt for Qwen3-4B, 1{,}024 for Qwen3-0.6B and 1.7B, 512 for Llama-3.1-8B-Instruct); not comparable in level with the 16 depth prompts of Tables~\ref{tab:reliability-budget}, \ref{tab:baselines}, \ref{tab:baselines-n05} and \ref{tab:baselines-models}(a): median per-prompt $B_q$ with unresolved prompts (those whose unbiased estimate of $\|\bar g_q\|^2$ is not positive, so the signal cannot be told from noise) counted as $B_q = \infty$, its 95\% interval (prompt bootstrap combined with the estimation error of each $B_q$), and the number of unresolved prompts, norm-weighted mean $\bar B$, and the batch-level noise scale including the cross-prompt signal; the pass-rate fit constant $\kappa$ (the median of $B_q V(1-V)$ over resolved prompts) and its $R^2$ for $\log B_q$; and the median relative error (\%) of the predicted batch agreement in \autoref{fig:noise-model}, from pass rate alone, from $\bar B$ with prompts treated as orthogonal, and with the cross-prompt signal. $^{a}$At Qwen3-0.6B base about 42\% of prompts are unresolved on half of each pool, so the estimation error of the median is not bounded; the prompt bootstrap alone gives [25{,}122, 107{,}565].}
\label{tab:app-noise-summary}
\resizebox{\linewidth}{!}{%
\begin{tabular}{@{}llrrcrrrrrrrrr@{}}
\toprule
 & & & \multicolumn{5}{c}{noise scale} & \multicolumn{2}{c}{pass-rate fit} & \multicolumn{3}{c}{error of prediction (\%)} \\
\cmidrule(lr){4-8}\cmidrule(lr){9-10}\cmidrule(l){11-13}
Model & Stage & prompts & median $B_q$ & 95\% int. & unres. & $\bar B$ & with Gram & $\kappa$ & $R^2$ & pass rate & orthogonal & Gram \\
\midrule
Qwen3-0.6B & base & 170 & 43{,}022 & unbounded$^{a}$ & 53 & 6{,}194 & 166 & 159 & 0.50 & 91.4 & 93.9 & 1.0 \\
 & step 200 & 180 & 3{,}357 & [2{,}371, 4{,}753] & 23 & 886 & 817 & 158 & 0.41 & 8.3 & 6.6 & 0.9 \\
\addlinespace
Qwen3-1.7B & base & 214 & 4{,}353 & [3{,}239, 5{,}850] & 19 & 1{,}594 & 39 & 133 & 0.55 & 84.5 & 88.7 & 0.3 \\
 & step 200 & 196 & 786 & [621, 995] & 18 & 279 & 304 & 57 & 0.62 & 3.0 & 3.3 & 1.7 \\
\addlinespace
Qwen3-4B & base & 225 & 1{,}635 & [1{,}326, 2{,}016] & 8 & 1{,}647 & 28 & 149 & 0.76 & 82.2 & 88.6 & 4.1 \\
 & step 200 & 191 & 1{,}334 & [951, 1{,}870] & 10 & 356 & 308 & 72 & 0.60 & 14.7 & 9.7 & 1.8 \\
\addlinespace
Llama-3.1-8B & base & 202 & 2{,}826 & [2{,}138, 3{,}735] & 18 & 1{,}047 & 56 & 233 & 0.60 & 88.5 & 86.4 & 0.4 \\
 & step 90 & 139 & 1{,}311 & [873, 1{,}968] & 14 & 587 & 560 & 81 & 0.47 & 5.3 & 8.9 & 5.0 \\
\bottomrule
\end{tabular}}
\end{table}
\FloatBarrier

\clearpage
\section{Cross-Prompt Structure}
\label{sec:app_cross}

\input{\tabdir/tab_coherence.tex}

The spread of the cross-prompt cosines at step 200 is not sketch noise: going from the flat sketch (4{,}096 numbers) to the per-group sketch (113{,}664) shrinks its standard deviation at Qwen3-4B only from 0.033 to 0.031, as removing the sketch variance $1/D$ predicts.
This orthogonality is not per-prompt estimation noise either: at trained checkpoints, the summed gradients of two disjoint halves of the prompts agree only at chance level, even when only prompts with reliable gradients are used (\autoref{tab:prompt-splithalf}).

\input{\tabdir/tab_prompt_splithalf.tex}

\begin{figure}[htbp]
    \centering
    \includegraphics[width=\textwidth,height=0.8\textheight,keepaspectratio]{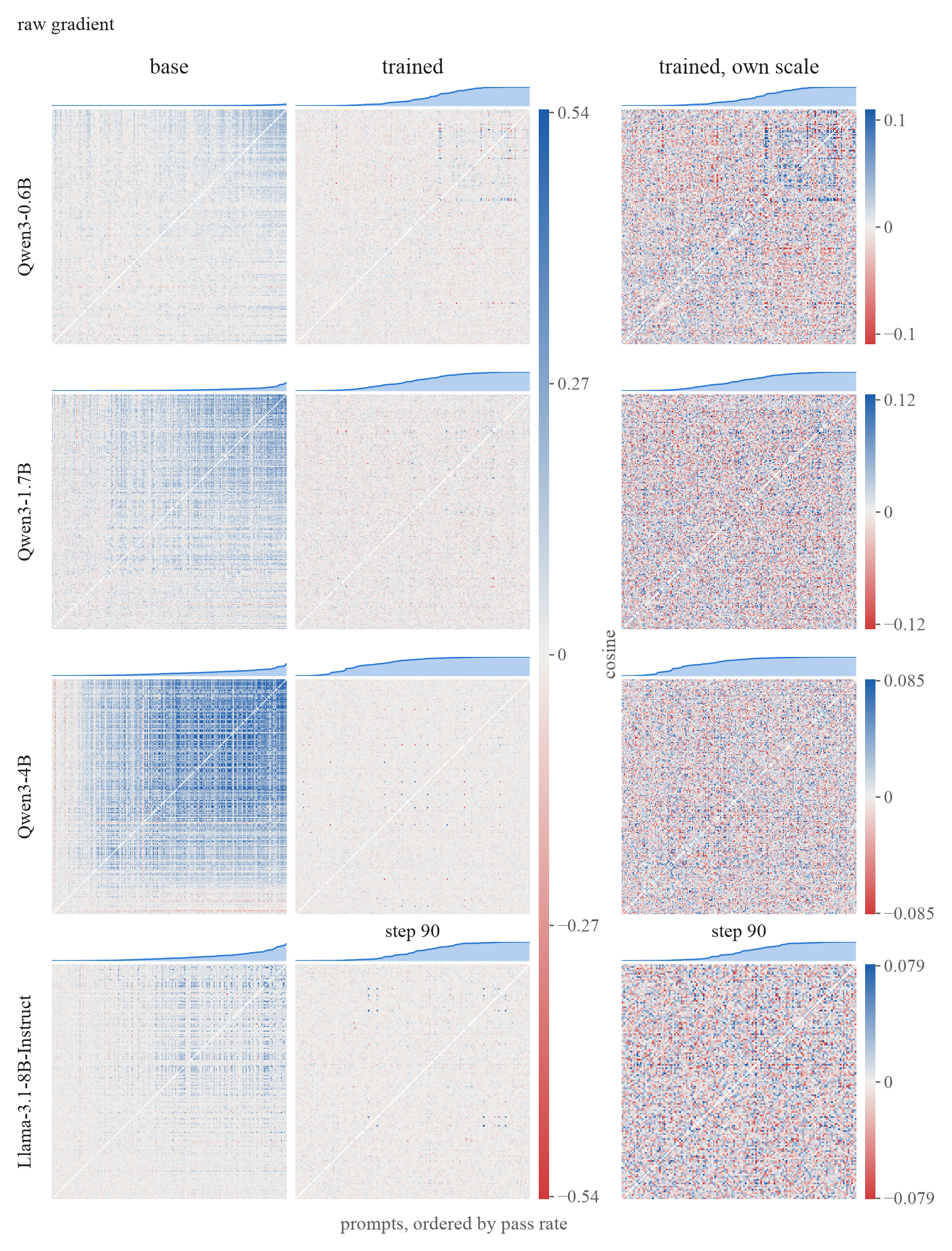}
    \caption{Cosines between per-prompt gradients for every model at the base model and the final checkpoint, one color scale for the left two columns, prompts ordered by pass rate (top strips). Right: the trained checkpoint again on its own color scale (its 99th percentile of $|\cos|$, 0.08--0.13, against 0.54 for the shared scale). At that scale the trained Grams show no structure beyond a small block of mutually aligned prompts in Qwen3-0.6B.}
    \label{fig:app-gram-grid}
\end{figure}

\FloatBarrier

\clearpage
\section{Rollout Allocation}
\label{sec:app_alloc}

Beyond calculating gradient variance, the set of sketched gradients allows for the simulation of various sampling approaches.
For example, for a given budget of rollouts and a randomly drawn set of problems, we can sweep through proposed allocations of rollouts per prompt and see which allocations best approximate the high-budget held-out target.

\begin{table}[htbp]
\centering
\small
\caption{Best rollouts per prompt: median [range] over budgets with an interior optimum. Final: step 200 (Llama-3.1-8B: step 90). Predicted: $1 + \sqrt{\bar B/(1-\rho)}$ (\autoref{sec:app_two_level}) with the cell's $\bar B$ and $\rho$; \% of best: median over budgets of the agreement at the predicted size relative to the best size.}
\label{tab:app-alloc}
\begin{tabular}{@{}lcccccc@{}}
\toprule
 & \multicolumn{3}{c}{Base} & \multicolumn{3}{c}{Final} \\
\cmidrule(lr){2-4}\cmidrule(l){5-7}
Model & best & predicted & \% of best & best & predicted & \% of best \\
\midrule
Qwen3-0.6B   & 28 [16, 128] & 86 & 96 & 16 [8, 32] & 31 & 99 \\
Qwen3-1.7B   & 24 [16, 24]  & 45 & 98 & 12 [8, 16] & 18 & 100 \\
Qwen3-4B     & 16 [12, 24]  & 39 & 98 & 14 [12, 32] & 20 & 99 \\
Llama-3.1-8B & 16 [12, 24]  & 35 & 98 & 16 [4, 32] & 25 & 98 \\
\bottomrule
\end{tabular}
\end{table}

\begin{figure}[htbp]
    \centering
    \includegraphics[width=\textwidth,height=0.8\textheight,keepaspectratio]{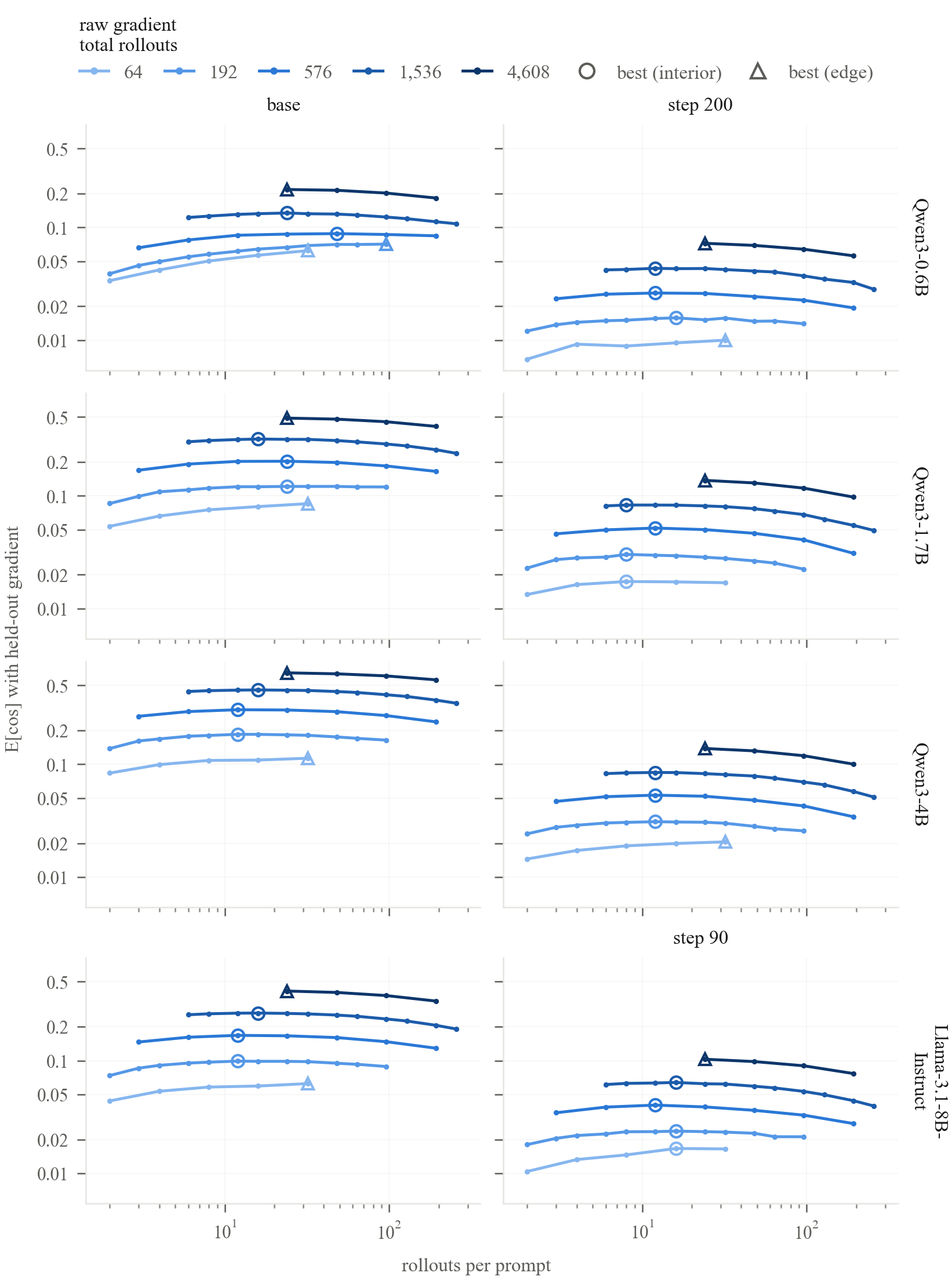}
    \caption{Agreement against rollouts per prompt at fixed budgets, every model at the base model and the final checkpoint.}
    \label{fig:app-alloc-breadth}
\end{figure}

\FloatBarrier

\clearpage
\section{Baselines and Objectives}
\label{sec:app_targets}

\subsection{Baselines}
\label{sec:app_baselines_results}
\autoref{tab:baselines} gives per-prompt reliability by baseline at Qwen3-4B step 20, \autoref{tab:baselines-n05} the number of rollouts at which each baseline reaches cosine 0.5 on every checkpoint, and \autoref{tab:baselines-models} the reliability at 16 rollouts per prompt (the traced runs' group size) on every checkpoint; the last two blocks of \autoref{tab:baselines-n05} give measured reliabilities at 512 rollouts and noise scales for each baseline, and panel (b) of \autoref{tab:baselines-models} repeats the comparison at 16 rollouts on the 256-prompt collection. The reliabilities of the group mean and the min-variance baseline agree to within 0.01 in \autoref{tab:baselines} and \autoref{tab:baselines-models}. At 16 rollouts the group mean is more reliable than every fixed baseline at every trained checkpoint (\autoref{tab:baselines-models}(a), conditional); at the base models, where most pass rates are near 0, the fixed baseline $V = 0$ does as well or slightly better, as the per-rollout noise under a fixed baseline $b$, $V(1-V) + (V-b)^2$ in units of the squared score norm, predicts.

Score norms of successful and failed rollouts: \autoref{tab:app-score-norms}.

\input{\tabdir/tab_score_norms.tex}
\input{\tabdir/tab_baselines.tex}
\input{\tabdir/tab_baselines_n05.tex}
\input{\tabdir/tab_baselines_models.tex}

\subsection{Objectives}
\label{sec:app_other_objectives}
All objectives we compare are functions of each prompt's pass rate $V$, so their gradients are reweightings $\sum_q w_q\nabla V_q$ of the same per-prompt directions (\autoref{sec:setup}): pass@$k$, $1 - (1-V)^k$, has $w = k(1-V)^{k-1}$; all@2, $V^2$, has $w = 2V$; the success and failure parts of GRPO have $w \propto 1 - V$ and $w \propto V$ (Proposition~1); and GRPO with standard-deviation normalization divides each prompt's estimate by the group's reward standard deviation, which turns the objective into an arcsine transform of $V$~\citep{davis2025objective}. MaxRL and TailRL are defined as follows.
\begin{itemize}
    \item \textbf{MaxRL:} \citet{tajwar2026maxrl} maximize the log pass rate through its expansion $\log V = -\sum_{k\ge 1}(1-V)^k/k$. Truncating at $T$ terms gives the objective $\sum_{k=1}^{T}\frac1k\,\mathrm{pass@}k$, whose gradient is $\frac{1-(1-V)^T}{V}\,\nabla V$: each prompt is weighted by about $1/V$ once $T$ is large, which favors hard prompts. We use $T = 16$. The authors' estimator divides the group-centered advantage by the group's mean reward: when a group of $T$ rollouts has at least one success, the estimate is the mean score of its successful rollouts minus the mean score of all $T$ rollouts. The first term has expectation $\frac{1-(1-V)^T}{V}\nabla_\theta V$, which is order $T$; the second, nonzero only when the group has a success, has expectation $(1-V)^{T-1}\nabla_\theta V$, so the centered estimator has expectation $\frac{1-(1-V)^{T-1}}{V}\nabla_\theta V$, order $T-1$. Our comparisons use the population weight $\frac{1-(1-V)^{16}}{V}$ with each prompt's pool pass rate; the order-15 and order-16 targets have cosine at least 0.9998 at every checkpoint, and switching to order 15 would change no reported cosine or reliability by more than 0.012.
    \item \textbf{TailRL:} \citet{ramasubramanian2026tailrl} maximize, for a randomly drawn reward threshold, the log-probability that a rollout's reward exceeds it; its gradient is a mixture of best-of-$k$ gradients that weights rare high-reward rollouts. With binary rewards every threshold in $(0,1]$ defines the same event $r = 1$, so the objective is $\log V$, the $T \to \infty$ limit of MaxRL. We report this shared limit as $\log V$; its gradient $\nabla V/V$ weights each prompt by $1/V$.
\end{itemize}

\begin{figure}[htbp]
    \centering
    \includegraphics[width=0.9\textwidth,height=0.8\textheight,keepaspectratio]{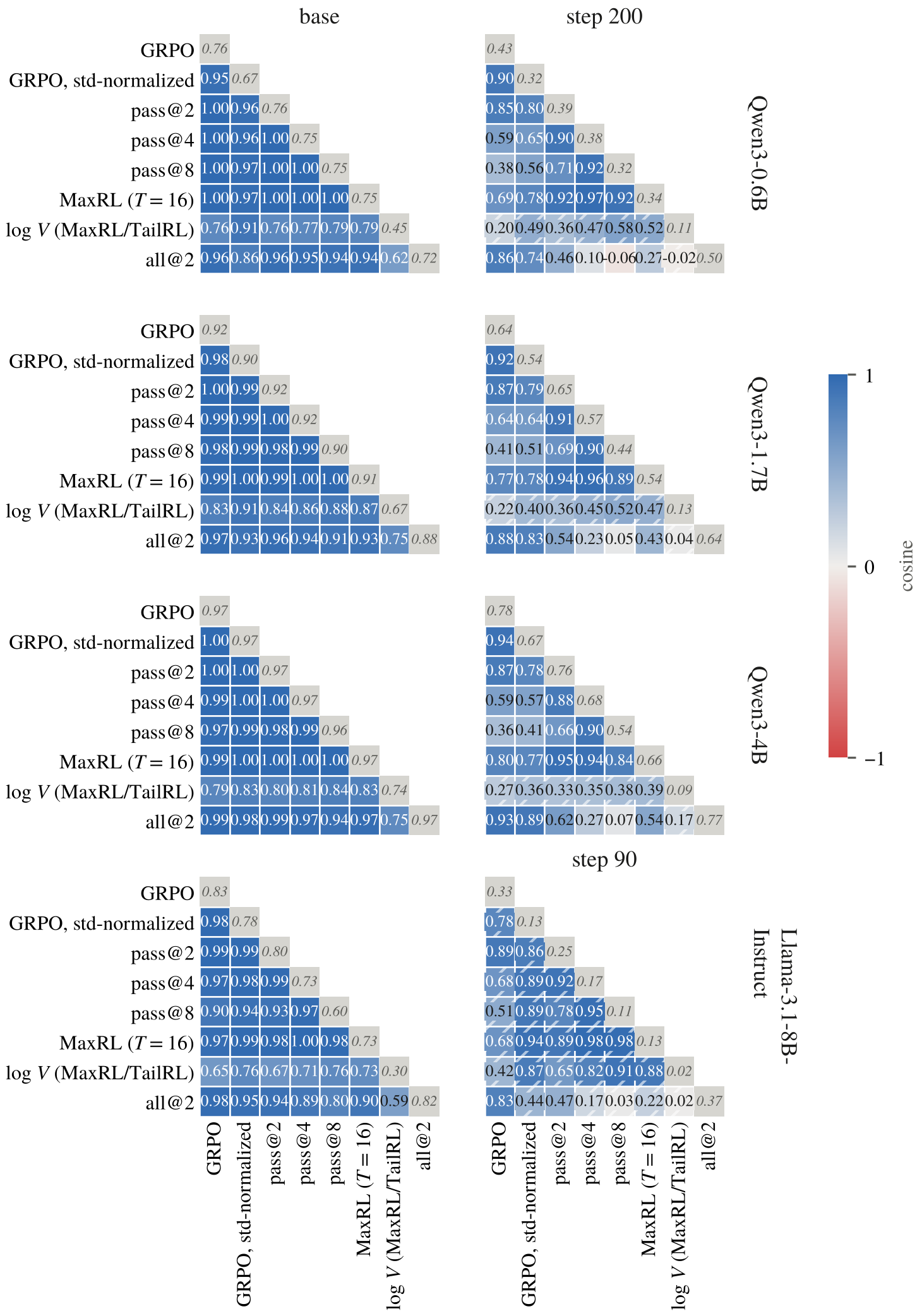}
    \caption{Cosines between the aggregate gradients of the objectives, every model at the base model and the final checkpoint. All objectives agree at the base model; at the plateau pass@8 and all@2 are orthogonal. Diagonal: split-half reliability of each objective (\autoref{tab:app-target-splithalf}). Hatched: a cell that involves an objective with reliability below 0.2, whose cosines are mostly noise; noise-corrected values: \autoref{tab:target-crosshalf}.}
    \label{fig:app-objective-grid}
\end{figure}

At the plateau, GRPO has cosine 0.68--0.80 with MaxRL ($T = 16$), 0.20--0.42 with the log pass rate (the log pass rate itself has split-half reliability below 0.2 there, so these cosines are mostly noise; \autoref{tab:target-crosshalf}) and 0.78--0.94 with its standard-deviation-normalized variant; at the base model all three are at 0.65 or above (\autoref{fig:app-objective-grid}). The log pass rate, which weights prompts by $1/V$, is the least reliable objective in every cell (0.02--0.13 at the plateau), standard-deviation normalization lowers the reliability of GRPO at every plateau checkpoint, and all@2 is within 0.01 of GRPO or more reliable at every plateau checkpoint (\autoref{tab:app-target-splithalf}).
At the plateau pass@8 and all@2 are orthogonal ($-0.06$ to $0.07$; \autoref{fig:app-objective-grid}; $-0.22$ to $0.07$ after correction at the Qwen checkpoints, \autoref{tab:target-crosshalf}), and at every plateau checkpoint pass@$k$ reliability falls with $k$ (0.76, 0.68 and 0.54 for $k = 2, 4, 8$ at Qwen3-4B), because the pass@$k$ weight concentrates on the few prompts with low pass rates, which are the noisiest (\autoref{sec:app_weighted}).

\begin{table}[htbp]
\centering
\footnotesize
\setlength{\tabcolsep}{3.5pt}
\caption{Split-half reliability of each target's aggregate gradient, every breadth cell (one random split of each prompt's rollouts, shared by all targets). Pool sizes differ between models (512--2{,}048 rollouts per prompt), so values are comparable within a column. Targets below 0.2 are mostly noise at that checkpoint; cosines that involve them are corrected in \autoref{tab:target-crosshalf}.}
\label{tab:app-target-splithalf}
\begin{tabular}{@{}lcccccccc@{}}
\toprule
 & \multicolumn{2}{c}{Qwen3-0.6B} & \multicolumn{2}{c}{Qwen3-1.7B} & \multicolumn{2}{c}{Qwen3-4B} & \multicolumn{2}{c}{Llama-3.1-8B} \\
\cmidrule(lr){2-3}\cmidrule(lr){4-5}\cmidrule(lr){6-7}\cmidrule(l){8-9}
Target & base & step 200 & base & step 200 & base & step 200 & base & step 90 \\
\midrule
GRPO (group mean) & 0.76 & 0.43 & 0.92 & 0.64 & 0.97 & 0.78 & 0.83 & 0.33 \\
GRPO, std-normalized & 0.67 & 0.32 & 0.90 & 0.54 & 0.97 & 0.67 & 0.78 & 0.13 \\
Fixed $b = 0$ & 0.76 & 0.19 & 0.92 & 0.34 & 0.96 & 0.35 & 0.77 & 0.08 \\
Fixed $b = 0.25$ & 0.56 & 0.22 & 0.81 & 0.40 & 0.97 & 0.47 & 0.78 & 0.12 \\
Fixed $b = 0.5$ & 0.53 & 0.18 & 0.59 & 0.42 & 0.94 & 0.56 & 0.74 & 0.11 \\
Fixed $b = 0.75$ & 0.52 & 0.11 & 0.45 & 0.37 & 0.88 & 0.54 & 0.72 & 0.07 \\
Fixed $b = 1$ & 0.52 & 0.07 & 0.37 & 0.31 & 0.81 & 0.43 & 0.70 & 0.03 \\
Fixed $b$, pooled (batch mean) & 0.76 & 0.20 & 0.92 & 0.42 & 0.97 & 0.55 & 0.79 & 0.12 \\
Successes, group-mean baseline & 0.76 & 0.32 & 0.92 & 0.51 & 0.96 & 0.65 & 0.76 & 0.20 \\
Failures, group-mean baseline & 0.20 & 0.40 & 0.58 & 0.56 & 0.90 & 0.69 & 0.69 & 0.27 \\
pass@2 & 0.76 & 0.39 & 0.92 & 0.65 & 0.97 & 0.76 & 0.80 & 0.25 \\
pass@4 & 0.75 & 0.38 & 0.92 & 0.57 & 0.97 & 0.68 & 0.73 & 0.17 \\
pass@8 & 0.75 & 0.32 & 0.90 & 0.44 & 0.96 & 0.54 & 0.60 & 0.11 \\
all@2 & 0.72 & 0.50 & 0.88 & 0.64 & 0.97 & 0.77 & 0.82 & 0.37 \\
MaxRL, $T = 16$ & 0.75 & 0.34 & 0.91 & 0.54 & 0.97 & 0.66 & 0.73 & 0.13 \\
$\log V$ (MaxRL/TailRL limit) & 0.45 & 0.11 & 0.67 & 0.13 & 0.74 & 0.09 & 0.30 & 0.02 \\
\bottomrule
\end{tabular}
\end{table}

\FloatBarrier

\subsection{Successful and Failed Rollouts}
\label{sec:app_succfail}

Across disjoint halves of each prompt's rollouts (\autoref{tab:target-crosshalf}), with each target's split-half reliability divided out, the pairs of Proposition~1 have cosines of 0.97--1.01 at every trained checkpoint.

\input{\tabdir/tab_target_crosshalf.tex}

\begin{figure}[htbp]
    \centering
    \includegraphics[width=\textwidth,height=0.8\textheight,keepaspectratio]{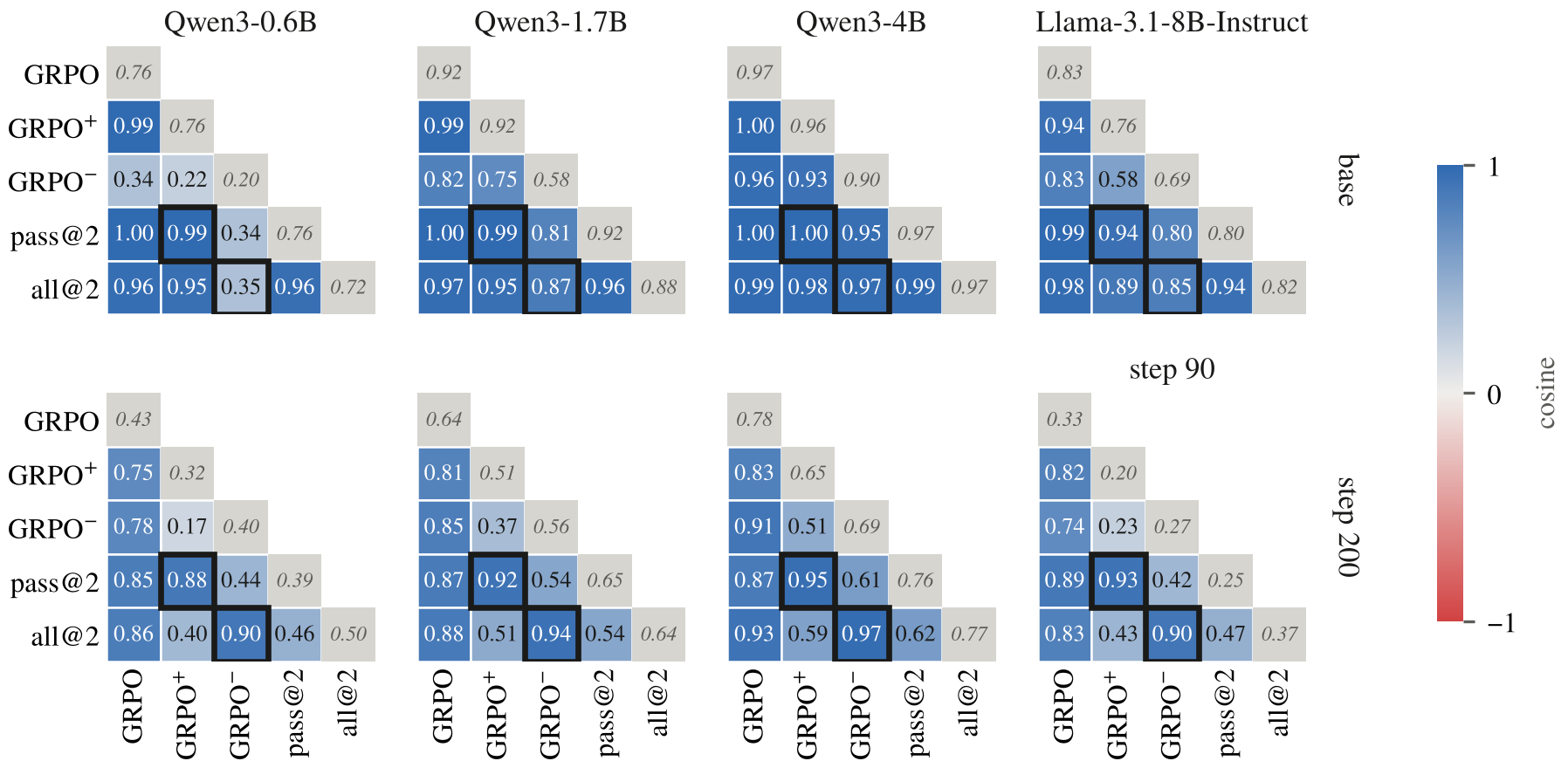}
    \caption{Cosines between GRPO, its positive and negative parts, pass@2 and all@2, every model at the base model and the final checkpoint. Diagonal: split-half reliability of each objective (\autoref{tab:app-target-splithalf}). Boxed: the pairs of Proposition~1.}
    \label{fig:app-target-family-grid}
\end{figure}

\begin{figure}[htbp]
    \centering
    \includegraphics[width=\textwidth,height=0.8\textheight,keepaspectratio]{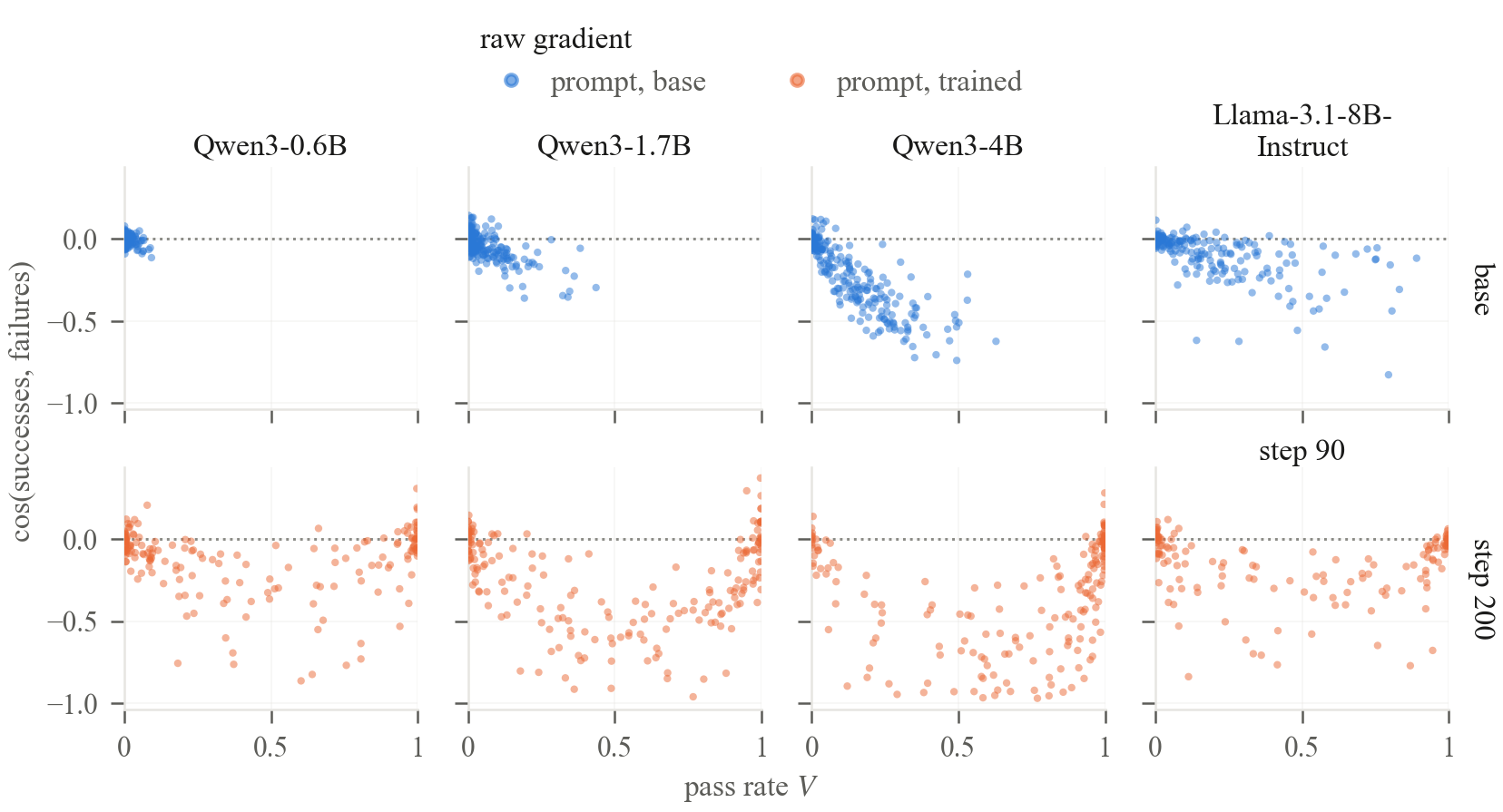}
    \caption{Within-prompt cosine between the mean gradients of successful and failed rollouts against pass rate, every model at the base model and the final checkpoint. The score identity predicts $-1$; near $V = 0$ or 1 one of the two means rests on few rollouts.}
    \label{fig:app-posneg-grid}
\end{figure}

Within a prompt, the score identity $\Ex[g_\theta(\tau)] = 0$ gives $V g_+ + (1-V) g_- = 0$, where $g_\pm$ are the mean score gradients of successful and failed rollouts, so the two means should be exactly anti-aligned. Measured across prompts, the cosine between the two means is negative for 60--88\% of prompts in every cell, with medians from $-0.005$ to $-0.22$ at the base model and $-0.07$ to $-0.27$ at the plateau (\autoref{fig:app-posneg-grid}). The medians fall short of $-1$ because one of the two means rests on few rollouts when the pass rate is near 0 or 1: at Qwen3-4B step 200 the median is $-0.66$ for the 52 prompts with $0.2 < V < 0.8$.
\FloatBarrier

\clearpage
\section{Trajectory Tracing}
\label{sec:app_tracing}\label{sec:app_noise_scale}

\begin{table}[htbp]
\centering
\small
\caption{Trajectory statistics at matched length (optimizer steps): straight-line ratio $R$, net displacement over $\sqrt{\sum_t\|m_t\|^2}$, with its finite-length null for momentum-filtered isotropic noise ($\beta_1 = 0.9$; 200 simulations, 95\% range) and a data-driven null (each recorded preconditioned gradient given a random sign and passed through the run's momentum, bias correction and learning-rate schedule; 1{,}000 draws, 95\% range); growth exponent $\alpha$ of $\|\Delta_t\|$ (0.5 for a random walk, 1 for a straight line). }
\label{tab:tracing}
\begin{tabular}{@{}lrcccc@{}}
\toprule
Run & Steps & $R$ & null $R$ [95\% range] & data-driven null & $\alpha$ \\
\midrule
Qwen3-0.6B, online GRPO & 1{,}600 & 4.44 & 4.35 [4.26, 4.43] & 4.35 [4.25, 4.45] & 0.53 \\
Qwen3-1.7B, online GRPO & 1{,}600 & 4.68 & 4.35 [4.26, 4.43] & 4.35 [4.23, 4.47] & 0.62 \\
Qwen3-4B, online GRPO & 1{,}575 & 4.52 & 4.34 [4.26, 4.44] & 4.35 [4.25, 4.45] & 0.59 \\
Qwen3-4B, online positives only & 1{,}575 & 4.27 & 4.34 [4.26, 4.44] & 4.34 [4.21, 4.55] & 0.72 \\
Qwen3-4B, offline positives only & 1{,}575 & 4.48 & 4.34 [4.26, 4.44] & 4.35 [4.19, 4.60] & 0.44 \\
\bottomrule
\end{tabular}
\end{table}

\textbf{Calibration of the null.} The simulated null matches each run's length and the sketch width, but not its step norms, learning-rate warmup, bias correction or second-moment scaling. The data-driven null of \autoref{tab:tracing} keeps the step norms, the warmup and the effective dimension of the noise, and removes any direction that persists across steps, as well as the weak correlations between nearby steps. It is centered at 4.34--4.35 for every run, and neither positives-only run exceeds it. \autoref{tab:tracing-null} repeats the comparison after the warmup. Steps from different rollout batches are nearly uncorrelated (cosines within $\pm 0.008$ at lags of 16 steps or more). Within a batch, the cosine is $+0.011$ to $+0.018$ at lag 1 and $-0.015$ to $-0.020$ at lag 8. A null that flips the sign of whole rollout batches keeps these correlations. It is lower, 4.31 [4.21, 4.42], 4.29 [4.20, 4.39] and 4.31 [4.21, 4.40] for the three online GRPO runs, and all three runs exceed it. To check that the test can detect a signal, we add a constant direction to every step of the sign-flipped stream, with a norm equal to a fraction $s$ of the step's norm: $R$ is 4.35, 4.43, 4.65 and 5.5 for $s = 0$, 0.5\%, 1\% and 2\%. Sketching adds a standard deviation of 0.05--0.06 to $R$ (from 100 re-sketchings of the recorded per-group updates).

\begin{table}[htbp]
\centering
\small
\caption{Online GRPO after the learning-rate warmup (from step 160; Qwen3-4B: steps 160--1{,}200), against the data-driven null of \autoref{tab:tracing} (200 draws, 95\% range). $s$: the norm of a constant direction, as a fraction of each step's norm, that brings the sign-flipped stream to the run's $R$ over all its steps.}
\label{tab:tracing-null}
\begin{tabular}{@{}lccc@{}}
\toprule
{Run} & $R$ from step 160 & data-driven null & $s$ (full run) \\
\midrule
{Qwen3-0.6B, online GRPO} & 4.34 & 4.34 [4.24, 4.45] & 0.5\% \\
Qwen3-1.7B, online GRPO & 4.56 & 4.34 [4.23, 4.43] & 1.0\% \\
Qwen3-4B, online GRPO & 4.41 & 4.34 [4.24, 4.43] & 0.7\% \\
\bottomrule
\end{tabular}
\end{table}

\section{One Step of Staleness and Clipping Rules}
\label{sec:app_staleness}
Every snapshot of \autoref{sec:gradient_geometry_snapshots} measures the first update on fresh rollouts, where $\pi_\theta = \pi_{\theta_{\mathrm{old}}}$ and the ratio $r_t = \pi_\theta/\pi_{\theta_{\mathrm{old}}}$ is 1 for every token. PPO's clipped objective, CISPO's clipped weight and the unclipped policy gradient then have the same gradient. They differ only on later updates from the same batch.

We measured one such update on Qwen3-4B: rollouts sampled at step 20 and scored at step 21 (14 usable prompts). Only 0.88\% of tokens have a ratio outside $[0.8, 1.2]$ and 0.004\% have a ratio above 2, but 81\% of sequence ratios fall outside $[0.8, 1.2]$, because small per-token ratios add up over responses of about 600 tokens. Without a correction, the stale estimate agrees better with the on-policy target than a fresh estimate up to about 340 rollouts (cosine 0.311 against 0.225 at 16), but its expected direction has cosine 0.91 with the on-policy gradient (95\% interval $[0.69, 1.00]$; here and below, intervals are capped at 1). Weighting each token by its ratio raises this to 0.99 ($[0.97, 1.00]$) at about the same reliability (0.213 against 0.225 at 16 rollouts, Monte Carlo standard error 0.005--0.006), and truncating these weights at 2 changes the gradient norm by 0.4\%. Weighting by the sequence ratio lowers reliability to 0.143 at 16 rollouts, and clipping the sequence ratio at $\epsilon = 0.2$ removes 38\% of the gradient norm. Per-token gradients were not stored, so a token-level clip such as PPO's or CISPO's cannot be applied to these data; comparing clipping rules over full training runs is left to future work.

\newpage
\section{Limitations}
\label{sec:app_limitations}

Our measurements cover math reasoning with binary rewards and the GRPO family of estimators, one training run per model, and Qwen3 base models with one instruction-tuned Llama checkpoint. Snapshots measure how well an estimator recovers the expected update at a fixed policy; this is exact for the first update on a fresh batch with the estimators we analyze, and does not show how a choice compounds over training (one step of staleness: \autoref{sec:app_staleness}). We did not train a critic, so learned per-token baselines are not covered; comparing them with group baselines is future work.

\end{document}

%% file: math_commands.tex
\usepackage{amsmath,amsfonts,bm}

\def\eqref#1{equation~\ref{#1}}

\def\1{\bm{1}}

\DeclareMathAlphabet{\mathsfit}{\encodingdefault}{\sfdefault}{m}{sl}
\SetMathAlphabet{\mathsfit}{bold}{\encodingdefault}{\sfdefault}{bx}{n}

%% file: figures/0922_tables/tab_sketch_main.tex
\begin{tabular}{@{}llcccc@{}}
\toprule
 & & all param., & LM head, & last block, & best block, \\
Model & Stage & sketched & exact & exact & exact \\
\midrule
Qwen3-0.6B & base & \textbf{0.39} & 0.86 & 1.23 & 0.62 \\
 & step 20 & \textbf{0.09} & 0.37 & 0.47 & 0.18 \\
 & step 200 & \textbf{0.50} & 1.38 & 1.90 & 0.85 \\
 & step 200, Adam & \textbf{0.21} & 2.18 & 1.28 & 0.82 \\
Qwen3-1.7B & step 200 & 0.71 & 1.45 & 1.50 & \textbf{0.52} \\
Qwen3-4B & step 200 & \textbf{0.39} & 1.40 & 1.93 & 0.61 \\
Llama-3.1-8B-Instruct & step 90 & \textbf{0.46} & 1.30 & 1.83 & 0.57 \\
\midrule
\multicolumn{2}{@{}l}{numbers stored per gradient, millions} & 0.032--0.040 & 156--525 & 16--218 & 16--218 \\
\bottomrule
\end{tabular}

%% file: figures/0922_tables/tab_tracing_main.tex
\begin{tabular}{@{}lrcccc@{}}
\toprule
Online GRPO & Steps & $R$ & null $R$ [95\% range] & $R$ vs.\ null & $\alpha$ \\
\midrule
Qwen3-0.6B & 1{,}600 & 4.44 & 4.35 [4.26, 4.43] & +2\% & 0.53 \\
Qwen3-1.7B & 1{,}600 & 4.68 & 4.35 [4.26, 4.43] & +8\% & 0.62 \\
Qwen3-4B & 1{,}575 & 4.52 & 4.34 [4.26, 4.44] & +4\% & 0.59 \\
\bottomrule
\end{tabular}

%% file: figures/0922_tables/tab_gram_error.tex
\begin{table*}[t]
\centering
\footnotesize
\setlength{\tabcolsep}{4pt}
\caption{Gram error of the all-parameter count-sketch at four widths (buckets per parameter group; the stored vector has 31 groups for Qwen3-0.6B and 1.7B, 39 for Qwen3-4B and 35 for Llama-3.1-8B-Instruct, so 1{,}024 per group is 31{,}744, 39{,}936 and 35{,}840 numbers per trajectory), against the LM-head and last-block proxies stored exactly (every parameter of the subset: 156M, 311M, 389M, 525M numbers for the LM head and 16M, 50M, 101M, 218M for the last block of Qwen3-0.6B, 1.7B, 4B and Llama-3.1-8B-Instruct). $C$: exact full-parameter cosine Gram of the cell's 64 trajectories (32 for Llama-3.1-8B-Instruct, whose exact Gram holds every gradient in memory, so its absolute error sums over a quarter as many pairs); $\tilde C$: the estimate; both errors over off-diagonal entries. The relative error is the absolute error divided by $\|C\|_F$, which is small at step 200, so values above 1 there mean an error larger than the exact cosines themselves.}
\label{tab:gram-error}
\begin{tabular}{llrrrrrr}
\toprule
 & & \multicolumn{4}{c}{all-parameter sketch} & \multicolumn{2}{c}{stored exactly} \\
 & & \multicolumn{4}{c}{buckets per group} & & \\
\cmidrule(lr){3-6} \cmidrule(lr){7-8}
Model & Stage & 16 & 64 & 256 & 1{,}024 & lm\_head & last block \\
\midrule
\multicolumn{8}{l}{\emph{Relative, $J^{\mathrm{rel}}_{\mathrm{Gram}}$}} \\
Qwen3-0.6B & base & 1.47 & 0.79 & 0.49 & 0.39 & 0.86 & 1.23 \\
 & step 20 & 0.33 & 0.19 & 0.12 & 0.09 & 0.37 & 0.47 \\
 & step 200 & 1.88 & 1.02 & 0.64 & 0.50 & 1.38 & 1.90 \\
\addlinespace[2pt]
Qwen3-1.7B & step 200 & 2.76 & 1.52 & 0.92 & 0.71 & 1.45 & 1.50 \\
\addlinespace[2pt]
Qwen3-4B & base & 1.30 & 0.64 & 0.33 & 0.20 & 0.84 & 0.97 \\
 & step 200 & 1.93 & 1.01 & 0.58 & 0.39 & 1.40 & 1.93 \\
\addlinespace[2pt]
Llama-3.1-8B-Instruct & step 90 & 2.52 & 1.39 & 0.74 & 0.46 & 1.30 & 1.83 \\
\midrule
\multicolumn{8}{l}{\emph{Absolute: Frobenius norm $\|\tilde C - C\|_F$ of the off-diagonal error}} \\
Qwen3-0.6B & base & 4.15 & 2.24 & 1.39 & 1.10 & 2.43 & 3.48 \\
 & step 20 & 3.82 & 2.21 & 1.41 & 1.02 & 4.22 & 5.46 \\
 & step 200 & 4.18 & 2.28 & 1.43 & 1.11 & 3.08 & 4.22 \\
\addlinespace[2pt]
Qwen3-1.7B & step 200 & 7.47 & 4.12 & 2.49 & 1.93 & 3.91 & 4.04 \\
\addlinespace[2pt]
Qwen3-4B & base & 4.95 & 2.43 & 1.27 & 0.78 & 3.21 & 3.69 \\
 & step 200 & 3.98 & 2.07 & 1.20 & 0.80 & 2.89 & 3.99 \\
\addlinespace[2pt]
Llama-3.1-8B-Instruct & step 90 & 2.49 & 1.37 & 0.73 & 0.46 & 1.28 & 1.81 \\
\bottomrule
\end{tabular}
\end{table*}

%% file: figures/0922_tables/tab_adam_gram_error.tex
\begin{table}[t]
\centering
\footnotesize
\setlength{\tabcolsep}{3.5pt}
\caption{Sketch validation in the raw and the Adam-preconditioned metric on the same trajectories (Qwen3-0.6B, step 200, 64 trajectories): relative Gram error $J^{\mathrm{rel}}_{\mathrm{Gram}}$ of the all-parameter sketch at 64, 256 and 1{,}024 buckets per parameter group, and of the LM head and the last block stored exactly, against each metric's own exact Gram; rms $|\cos|$: root mean square of the exact off-diagonal cosines. The Adam metric uses the checkpoint's own second-moment estimate.}
\label{tab:app-adam-gram-error}
\begin{tabular}{@{}lcccccc@{}}
\toprule
 & & \multicolumn{3}{c}{all parameters, sketched} & \multicolumn{2}{c}{stored exactly} \\
\cmidrule(lr){3-5}\cmidrule(l){6-7}
Metric & rms $|\cos|$ & 64 & 256 & 1{,}024 & LM head & last block \\
\midrule
raw gradient & 0.0350 & 1.01 & 0.64 & \textbf{0.50} & 1.37 & 1.91 \\
Adam-preconditioned & 0.0326 & 0.89 & 0.46 & \textbf{0.21} & 2.18 & 1.27 \\
\bottomrule
\end{tabular}
\end{table}

%% file: figures/0922_tables/tab_reliability_budget.tex
\begin{table}[t]
\centering
\small
\caption{Median-prompt reliability of the per-prompt GRPO gradient estimate: $\mathrm{E}[\cos]$ between the estimate from $b$ rollouts and the estimate from the prompt's remaining rollouts, median over prompts with both correct and incorrect rollouts (16 depth prompts, 2{,}048 rollouts each; 9--14 such prompts per checkpoint; draws with both outcomes in each set). The traced runs train with 16 rollouts per prompt; the probed checkpoints were trained with 8.}
\label{tab:reliability-budget}
\begin{tabular}{llrrrrrrrrr}
\toprule
 & & \multicolumn{9}{c}{rollouts per prompt} \\
\cmidrule(lr){3-11}
Model & Stage & 2 & 4 & 8 & 16 & 32 & 64 & 128 & 256 & 512 \\
\midrule
\multicolumn{11}{l}{\emph{Conditional on both halves carrying signal}} \\
Qwen3-0.6B & base & 0.01 & 0.02 & 0.02 & 0.02 & 0.02 & 0.02 & 0.03 & 0.03 & 0.04 \\
 & step 20 & 0.06 & 0.07 & 0.09 & 0.12 & 0.16 & 0.22 & 0.30 & 0.40 & 0.50 \\
 & step 200 & 0.03 & 0.05 & 0.06 & 0.07 & 0.09 & 0.13 & 0.17 & 0.18 & 0.21 \\
\addlinespace[2pt]
Qwen3-1.7B & base & 0.06 & 0.06 & 0.05 & 0.06 & 0.07 & 0.08 & 0.10 & 0.13 & 0.14 \\
 & step 20 & 0.06 & 0.06 & 0.07 & 0.11 & 0.15 & 0.22 & 0.30 & 0.39 & 0.49 \\
 & step 200 & 0.07 & 0.07 & 0.08 & 0.10 & 0.13 & 0.18 & 0.22 & 0.30 & 0.39 \\
\addlinespace[2pt]
Qwen3-4B & base & 0.06 & 0.06 & 0.07 & 0.07 & 0.08 & 0.12 & 0.16 & 0.21 & 0.27 \\
 & step 20 & 0.10 & 0.10 & 0.12 & 0.15 & 0.18 & 0.22 & 0.28 & 0.34 & 0.42 \\
 & step 200 & 0.07 & 0.07 & 0.10 & 0.10 & 0.11 & 0.16 & 0.22 & 0.30 & 0.39 \\
\addlinespace[2pt]
Llama-3.1-8B & base & 0.04 & 0.05 & 0.06 & 0.07 & 0.08 & 0.11 & 0.15 & 0.20 & 0.25 \\
 & step 20 & 0.05 & 0.05 & 0.07 & 0.10 & 0.14 & 0.20 & 0.24 & 0.32 & 0.41 \\
 & step 90 & 0.13 & 0.14 & 0.15 & 0.20 & 0.27 & 0.34 & 0.44 & 0.55 & 0.66 \\
\midrule
\multicolumn{11}{l}{\emph{Unconditional (a zero estimate counts as cosine 0)}} \\
Qwen3-0.6B & base & 0.00 & 0.00 & 0.00 & 0.00 & 0.00 & 0.00 & 0.00 & 0.01 & 0.01 \\
 & step 20 & 0.02 & 0.03 & 0.05 & 0.09 & 0.16 & 0.22 & 0.30 & 0.40 & 0.50 \\
 & step 200 & 0.00 & 0.01 & 0.01 & 0.03 & 0.05 & 0.07 & 0.11 & 0.15 & 0.20 \\
\addlinespace[2pt]
Qwen3-1.7B & base & 0.00 & 0.00 & 0.01 & 0.02 & 0.03 & 0.04 & 0.06 & 0.08 & 0.11 \\
 & step 20 & 0.01 & 0.03 & 0.05 & 0.10 & 0.14 & 0.21 & 0.29 & 0.38 & 0.48 \\
 & step 200 & 0.00 & 0.01 & 0.02 & 0.04 & 0.08 & 0.14 & 0.21 & 0.29 & 0.38 \\
\addlinespace[2pt]
Qwen3-4B & base & 0.01 & 0.02 & 0.03 & 0.05 & 0.07 & 0.10 & 0.15 & 0.20 & 0.25 \\
 & step 20 & 0.00 & 0.01 & 0.01 & 0.02 & 0.04 & 0.08 & 0.14 & 0.21 & 0.29 \\
 & step 200 & 0.01 & 0.04 & 0.06 & 0.09 & 0.11 & 0.16 & 0.22 & 0.30 & 0.39 \\
\addlinespace[2pt]
Llama-3.1-8B & base & 0.00 & 0.01 & 0.02 & 0.03 & 0.05 & 0.10 & 0.15 & 0.20 & 0.25 \\
 & step 20 & 0.01 & 0.02 & 0.04 & 0.06 & 0.10 & 0.14 & 0.19 & 0.26 & 0.35 \\
 & step 90 & 0.02 & 0.06 & 0.11 & 0.15 & 0.22 & 0.30 & 0.39 & 0.50 & 0.61 \\
\bottomrule
\end{tabular}
\end{table}

%% file: figures/0922_tables/tab_coherence.tex
\begin{table}[t]
\centering
\small
\caption{Cross-prompt coherence: cosine between the GRPO gradients of different prompts, each estimated from its full pool of rollouts. Prompts: prompts with both correct and incorrect rollouts, of all prompts. Flat sketch of width 4{,}096, whose noise floor $1/\sqrt{4096} = 0.016$ is the typical $|\cos|$ between unrelated gradients.}
\label{tab:coherence}
\begin{tabular}{llrrrrr}
\toprule
Model & Stage & prompts & rollouts / prompt & mean cos & sd & pairs $> 0$ \\
\midrule
Qwen3-0.6B & base & 170 / 256 & 1{,}024 & 0.0240 & 0.044 & 70\% \\
 & step 200 & 180 / 256 & 1{,}024 & 0.0006 & 0.040 & 50\% \\
\addlinespace
Qwen3-1.7B & base & 214 / 256 & 1{,}024 & 0.0607 & 0.080 & 78\% \\
 & step 200 & 196 / 256 & 1{,}024 & $-$0.0001 & 0.046 & 50\% \\
\addlinespace
Qwen3-4B & base & 225 / 256 & 2{,}048 & 0.1362 & 0.140 & 85\% \\
 & step 200 & 191 / 256 & 2{,}048 & 0.0008 & 0.033 & 51\% \\
\addlinespace
Llama-3.1-8B & base & 202 / 256 & 512 & 0.0227 & 0.055 & 66\% \\
 & step 90 & 139 / 256 & 512 & 0.0002 & 0.030 & 50\% \\
\bottomrule
\end{tabular}
\end{table}

%% file: figures/0922_tables/tab_prompt_splithalf.tex
\begin{table*}[t]
\centering
\footnotesize
\setlength{\tabcolsep}{4pt}
\caption{Cross-prompt agreement in aggregate. The prompts of a checkpoint are split at random into two halves and the per-prompt gradients of each half are summed; $r$ is the cosine between the two sums, averaged over 2{,}000 splits. Each per-prompt gradient uses the prompt's full pool of rollouts (breadth collection; flat sketch of width 4{,}096). $n$: prompts with both outcomes. Chance: 97.5\% quantile of $r$ when each prompt's gradient is given a random sign. Reliable prompts: prompts whose within-prompt split-half cosine (between the estimates from two random halves of the prompt's rollouts, averaged over 32 splits) is at least 0.25; -- where fewer than four prompts qualify. Same count: $r$ on random subsets of all prompts of the reliable set's size.}
\label{tab:prompt-splithalf}
\begin{tabular}{llrrrrrrr}
\toprule
 & & \multicolumn{3}{c}{all prompts} & \multicolumn{4}{c}{reliable prompts (split-half $\ge 0.25$)} \\
\cmidrule(lr){3-5} \cmidrule(lr){6-9}
Model & Stage & $n$ & $r$ & chance & $n$ & $r$ & chance & same count \\
\midrule
\multicolumn{9}{l}{\emph{Per-prompt directions (unit vectors)}} \\
Qwen3-0.6B & base & 170 & 0.68 & 0.10 & 1 & -- & -- & -- \\
 & step 200 & 180 & 0.05 & 0.08 & 55 & $-$0.01 & 0.11 & 0.01 \\
\addlinespace[2pt]
Qwen3-1.7B & base & 214 & 0.88 & 0.19 & 43 & 0.80 & 0.35 & 0.58 \\
 & step 200 & 196 & $-$0.01 & 0.09 & 125 & $-$0.03 & 0.10 & 0.00 \\
\addlinespace[2pt]
Qwen3-4B & base & 225 & 0.95 & 0.36 & 162 & 0.96 & 0.41 & 0.93 \\
 & step 200 & 191 & 0.07 & 0.07 & 131 & 0.06 & 0.07 & 0.05 \\
\addlinespace[2pt]
Llama-3.1-8B & base & 202 & 0.70 & 0.12 & 35 & 0.70 & 0.31 & 0.28 \\
 & step 90 & 139 & 0.02 & 0.06 & 51 & 0.02 & 0.09 & 0.01 \\
\midrule
\multicolumn{9}{l}{\emph{Per-prompt GRPO gradients (the batch gradient)}} \\
Qwen3-0.6B & base & 170 & 0.74 & 0.21 & 1 & -- & -- & -- \\
 & step 200 & 180 & 0.02 & 0.10 & 55 & 0.03 & 0.13 & 0.01 \\
\addlinespace[2pt]
Qwen3-1.7B & base & 214 & 0.91 & 0.33 & 43 & 0.83 & 0.45 & 0.64 \\
 & step 200 & 196 & $-$0.03 & 0.10 & 125 & $-$0.04 & 0.10 & $-$0.02 \\
\addlinespace[2pt]
Qwen3-4B & base & 225 & 0.95 & 0.42 & 162 & 0.96 & 0.48 & 0.94 \\
 & step 200 & 191 & 0.06 & 0.09 & 131 & 0.06 & 0.09 & 0.04 \\
\addlinespace[2pt]
Llama-3.1-8B & base & 202 & 0.76 & 0.19 & 35 & 0.68 & 0.35 & 0.34 \\
 & step 90 & 139 & 0.01 & 0.06 & 51 & 0.04 & 0.08 & 0.00 \\
\bottomrule
\end{tabular}
\end{table*}

%% file: figures/0922_tables/tab_score_norms.tex
\begin{table}[t]
\centering
\footnotesize
\setlength{\tabcolsep}{4pt}
\caption{Do successful and failed rollouts have the same score norm? $T^{\pm} = \mathrm{E}[\|g_\theta(\tau)\|^2 \mid r = 1/0]$ per prompt, from the exact per-rollout norms (breadth cells, 512 rollouts per prompt, prompts with at least 5 of each outcome): median and interquartile range over prompts, the share of prompts with $T^{+} > T^{-}$, the median ratio of norms per response token, and the interquartile ratio of $T_q = (1-V)T^{+} + VT^{-}$.}
\label{tab:app-score-norms}
\begin{tabular}{@{}llrcccc@{}}
\toprule
Model & Stage & prompts & $T^{+}/T^{-}$ [IQR] & $T^{+} > T^{-}$ & per token & IQR ratio of $T_q$ \\
\midrule
Qwen3-0.6B & base & 64 & 0.52 [0.39, 0.68] & 8\% & 1.01 & 1.74 \\
 & step 200 & 134 & 0.91 [0.78, 1.03] & 30\% & 0.97 & 2.28 \\
Qwen3-1.7B & base & 155 & 0.60 [0.50, 0.70] & 2\% & 0.71 & 1.46 \\
 & step 200 & 155 & 0.91 [0.80, 1.01] & 26\% & 0.92 & 1.58 \\
Qwen3-4B & base & 192 & 0.81 [0.68, 0.92] & 12\% & 0.42 & 1.41 \\
 & step 200 & 140 & 0.84 [0.69, 1.03] & 26\% & 1.00 & 2.06 \\
Llama-3.1-8B-Instruct & base & 171 & 0.88 [0.71, 1.02] & 28\% & 0.95 & 1.63 \\
 & step 90 & 109 & 0.95 [0.77, 1.08] & 38\% & 1.01 & 1.67 \\
\bottomrule
\end{tabular}
\end{table}

%% file: figures/0922_tables/tab_baselines.tex
\begin{table}[t]
\centering
\footnotesize
\caption{Per-prompt reliability of policy-gradient estimators that differ in their baseline, Qwen3-4B step 20: $\mathrm{E}[\cos]$ between the estimate from $b$ of a prompt's rollouts and the GRPO estimate from its remaining rollouts, median over prompts with both outcomes (13 prompts, 2{,}048 rollouts each; draws with both outcomes in each set). All estimators have the same expected gradient up to scale, except the min-variance baseline, whose weights include each rollout's own score norm, so it holds only approximately. Min-variance: the reward mean weighted by squared per-rollout score norms; fixed $b$: a constant baseline.}
\label{tab:baselines}
\begin{tabular}{lrrrrrrrrr}
\toprule
 & \multicolumn{9}{c}{rollouts per prompt} \\
\cmidrule(lr){2-10}
Estimator & 2 & 4 & 8 & 16 & 32 & 64 & 128 & 256 & 512 \\
\midrule
\multicolumn{10}{l}{\emph{Conditional: both halves contain both outcomes}} \\
group mean (GRPO) & 0.10 & 0.10 & 0.12 & 0.15 & 0.18 & 0.22 & 0.28 & 0.34 & 0.42 \\
min-variance & 0.10 & 0.10 & 0.12 & 0.15 & 0.18 & 0.22 & 0.28 & 0.34 & 0.42 \\
\addlinespace[2pt]
fixed $b{=}0$ (successes only) & 0.03 & 0.05 & 0.05 & 0.06 & 0.08 & 0.12 & 0.16 & 0.22 & 0.29 \\
fixed $b{=}0.25$ & 0.08 & 0.08 & 0.08 & 0.09 & 0.10 & 0.11 & 0.14 & 0.18 & 0.24 \\
fixed $b{=}0.5$ & 0.10 & 0.09 & 0.07 & 0.06 & 0.08 & 0.10 & 0.14 & 0.19 & 0.25 \\
fixed $b{=}0.75$ & 0.07 & 0.07 & 0.04 & 0.05 & 0.06 & 0.08 & 0.10 & 0.14 & 0.19 \\
fixed $b{=}1$ (failures only) & 0.05 & 0.06 & 0.07 & 0.07 & 0.08 & 0.09 & 0.11 & 0.15 & 0.20 \\
\midrule
\multicolumn{10}{l}{\emph{Unconditional: a zero estimate counts as cosine 0}} \\
group mean (GRPO) & 0.00 & 0.01 & 0.01 & 0.02 & 0.04 & 0.08 & 0.14 & 0.21 & 0.29 \\
min-variance & 0.01 & 0.01 & 0.01 & 0.02 & 0.04 & 0.08 & 0.14 & 0.21 & 0.29 \\
\addlinespace[2pt]
fixed $b{=}0$ (successes only) & 0.00 & 0.01 & 0.01 & 0.03 & 0.04 & 0.08 & 0.14 & 0.21 & 0.28 \\
fixed $b{=}0.25$ & 0.01 & 0.01 & 0.02 & 0.02 & 0.04 & 0.05 & 0.07 & 0.09 & 0.11 \\
fixed $b{=}0.5$ & 0.01 & 0.01 & 0.02 & 0.02 & 0.03 & 0.05 & 0.06 & 0.08 & 0.10 \\
fixed $b{=}0.75$ & 0.01 & 0.01 & 0.01 & 0.02 & 0.03 & 0.04 & 0.05 & 0.07 & 0.08 \\
fixed $b{=}1$ (failures only) & 0.01 & 0.01 & 0.01 & 0.02 & 0.03 & 0.06 & 0.09 & 0.13 & 0.17 \\
\bottomrule
\end{tabular}
\end{table}

%% file: figures/0922_tables/tab_baselines_n05.tex
\begin{table*}[t]
\centering
\scriptsize
\setlength{\tabcolsep}{3pt}
\caption{Rollouts per prompt at which the median prompt's reliability reaches $\mathrm{E}[\cos] = 0.5$, for each baseline method on every checkpoint (depth collection, 2{,}048 rollouts per prompt; cosine to the GRPO estimate from the prompt's remaining rollouts). Group baselines: GRPO (group mean) and MV (min-variance: $\|\phi\|^2$-weighted group mean); fixed $V$: the constant baseline $V$. $^\dagger$ extrapolated past 512 rollouts with a sigmoid in $\log b$ whose ceiling is fixed at 1: an estimate of the budget needed with a larger pool, not a measurement (with this pool the measured curve cannot reach 0.5 when $B_q > 1{,}024$); the last two blocks give measured values, which involve no model; $>\!10^{4}$ when that extrapolation exceeds $10^{4}$; shaded: extrapolated, not measured; $>\!512$: the median stays below 0.5 at 512 rollouts (0.498), although the sigmoid puts the crossing at 492; -- not estimable (the median never exceeds 0.05). Bold: the highest measured median reliability at 512 rollouts on that checkpoint (within 0.005).}
\label{tab:baselines-n05}
\begin{tabular}{llrrrrrrr}
\toprule
 & & \multicolumn{2}{c}{group baseline} & \multicolumn{5}{c}{fixed $V$} \\
\cmidrule(lr){3-4} \cmidrule(lr){5-9}
Model & Stage & GRPO & MV & $0$ & $.25$ & $.5$ & $.75$ & $1$ \\
\midrule
\multicolumn{9}{l}{\emph{Conditional: both halves contain both outcomes}} \\
Qwen3-0.6B & base & -- & -- & -- & -- & -- & -- & -- \\
 & step 20 & 505 & \textbf{480} & \cellcolor{gray!18}3{,}100$^\dagger$ & \cellcolor{gray!18}1{,}100$^\dagger$ & \cellcolor{gray!18}3{,}000$^\dagger$ & \cellcolor{gray!18}6{,}200$^\dagger$ & \cellcolor{gray!18}$>\!10^{4}$ \\
 & step 200 & \cellcolor{gray!18}\textbf{$>\!10^{4}$} & \cellcolor{gray!18}\textbf{$>\!10^{4}$} & \cellcolor{gray!18}$>\!10^{4}$ & \cellcolor{gray!18}$>\!10^{4}$ & \cellcolor{gray!18}$>\!10^{4}$ & -- & \cellcolor{gray!18}$>\!10^{4}$ \\
\addlinespace[1pt]
Qwen3-1.7B & base & \cellcolor{gray!18}\textbf{$>\!10^{4}$} & \cellcolor{gray!18}\textbf{$>\!10^{4}$} & \cellcolor{gray!18}\textbf{$>\!10^{4}$} & \cellcolor{gray!18}$>\!10^{4}$ & \cellcolor{gray!18}$>\!10^{4}$ & -- & -- \\
 & step 20 & \cellcolor{gray!18}\textbf{560$^\dagger$} & \cellcolor{gray!18}\textbf{550$^\dagger$} & \cellcolor{gray!18}1{,}800$^\dagger$ & \cellcolor{gray!18}930$^\dagger$ & \cellcolor{gray!18}1{,}500$^\dagger$ & \cellcolor{gray!18}850$^\dagger$ & \cellcolor{gray!18}1{,}300$^\dagger$ \\
 & step 200 & \cellcolor{gray!18}\textbf{1{,}600$^\dagger$} & \cellcolor{gray!18}\textbf{1{,}600$^\dagger$} & \cellcolor{gray!18}1{,}500$^\dagger$ & \cellcolor{gray!18}1{,}800$^\dagger$ & \cellcolor{gray!18}5{,}700$^\dagger$ & \cellcolor{gray!18}$>\!10^{4}$ & \cellcolor{gray!18}7{,}100$^\dagger$ \\
\addlinespace[1pt]
Qwen3-4B & base & \cellcolor{gray!18}\textbf{6{,}300$^\dagger$} & \cellcolor{gray!18}\textbf{9{,}800$^\dagger$} & \cellcolor{gray!18}$>\!10^{4}$ & \cellcolor{gray!18}$>\!10^{4}$ & \cellcolor{gray!18}$>\!10^{4}$ & \cellcolor{gray!18}$>\!10^{4}$ & \cellcolor{gray!18}$>\!10^{4}$ \\
 & step 20 & \cellcolor{gray!18}\textbf{1{,}300$^\dagger$} & \cellcolor{gray!18}\textbf{1{,}300$^\dagger$} & \cellcolor{gray!18}3{,}200$^\dagger$ & \cellcolor{gray!18}$>\!10^{4}$ & \cellcolor{gray!18}$>\!10^{4}$ & \cellcolor{gray!18}$>\!10^{4}$ & \cellcolor{gray!18}$>\!10^{4}$ \\
 & step 200 & \cellcolor{gray!18}\textbf{1{,}600$^\dagger$} & \cellcolor{gray!18}\textbf{1{,}500$^\dagger$} & \cellcolor{gray!18}1{,}700$^\dagger$ & \cellcolor{gray!18}\textbf{1{,}300$^\dagger$} & \cellcolor{gray!18}2{,}000$^\dagger$ & \cellcolor{gray!18}7{,}300$^\dagger$ & \cellcolor{gray!18}$>\!10^{4}$ \\
\addlinespace[1pt]
Llama-3.1-8B-Instruct & base & \cellcolor{gray!18}\textbf{7{,}000$^\dagger$} & \cellcolor{gray!18}\textbf{7{,}800$^\dagger$} & \cellcolor{gray!18}9{,}400$^\dagger$ & \cellcolor{gray!18}$>\!10^{4}$ & \cellcolor{gray!18}$>\!10^{4}$ & \cellcolor{gray!18}$>\!10^{4}$ & \cellcolor{gray!18}$>\!10^{4}$ \\
 & step 20 & \cellcolor{gray!18}\textbf{1{,}100$^\dagger$} & \cellcolor{gray!18}\textbf{1{,}100$^\dagger$} & \cellcolor{gray!18}5{,}300$^\dagger$ & \cellcolor{gray!18}2{,}800$^\dagger$ & \cellcolor{gray!18}8{,}100$^\dagger$ & \cellcolor{gray!18}$>\!10^{4}$ & \cellcolor{gray!18}3{,}200$^\dagger$ \\
 & step 90 & \textbf{187} & \textbf{185} & \cellcolor{gray!18}970$^\dagger$ & 465 & 313 & 275 & 281 \\
\midrule
\multicolumn{9}{l}{\emph{Unconditional: a zero estimate counts as cosine 0}} \\
Qwen3-0.6B & base & -- & -- & -- & -- & -- & -- & -- \\
 & step 20 & \cellcolor{gray!18}$>\!512$ & \textbf{488} & \cellcolor{gray!18}1{,}800$^\dagger$ & \cellcolor{gray!18}1{,}000$^\dagger$ & \cellcolor{gray!18}2{,}400$^\dagger$ & \cellcolor{gray!18}4{,}600$^\dagger$ & \cellcolor{gray!18}8{,}400$^\dagger$ \\
 & step 200 & \cellcolor{gray!18}\textbf{5{,}200$^\dagger$} & \cellcolor{gray!18}\textbf{5{,}300$^\dagger$} & \cellcolor{gray!18}8{,}500$^\dagger$ & \cellcolor{gray!18}$>\!10^{4}$ & \cellcolor{gray!18}$>\!10^{4}$ & -- & \cellcolor{gray!18}$>\!10^{4}$ \\
\addlinespace[1pt]
Qwen3-1.7B & base & \cellcolor{gray!18}\textbf{$>\!10^{4}$} & \cellcolor{gray!18}\textbf{$>\!10^{4}$} & \cellcolor{gray!18}\textbf{$>\!10^{4}$} & -- & -- & -- & -- \\
 & step 20 & \cellcolor{gray!18}\textbf{560$^\dagger$} & \cellcolor{gray!18}\textbf{560$^\dagger$} & \cellcolor{gray!18}3{,}200$^\dagger$ & \cellcolor{gray!18}1{,}600$^\dagger$ & \cellcolor{gray!18}1{,}600$^\dagger$ & \cellcolor{gray!18}1{,}800$^\dagger$ & \cellcolor{gray!18}2{,}800$^\dagger$ \\
 & step 200 & \cellcolor{gray!18}\textbf{940$^\dagger$} & \cellcolor{gray!18}\textbf{930$^\dagger$} & \cellcolor{gray!18}7{,}100$^\dagger$ & \cellcolor{gray!18}$>\!10^{4}$ & \cellcolor{gray!18}$>\!10^{4}$ & \cellcolor{gray!18}7{,}700$^\dagger$ & \cellcolor{gray!18}$>\!10^{4}$ \\
\addlinespace[1pt]
Qwen3-4B & base & \cellcolor{gray!18}\textbf{3{,}400$^\dagger$} & \cellcolor{gray!18}\textbf{3{,}600$^\dagger$} & \cellcolor{gray!18}5{,}000$^\dagger$ & \cellcolor{gray!18}$>\!10^{4}$ & \cellcolor{gray!18}$>\!10^{4}$ & \cellcolor{gray!18}$>\!10^{4}$ & \cellcolor{gray!18}$>\!10^{4}$ \\
 & step 20 & \cellcolor{gray!18}\textbf{1{,}500$^\dagger$} & \cellcolor{gray!18}\textbf{1{,}500$^\dagger$} & \cellcolor{gray!18}1{,}700$^\dagger$ & \cellcolor{gray!18}$>\!10^{4}$ & \cellcolor{gray!18}$>\!10^{4}$ & \cellcolor{gray!18}$>\!10^{4}$ & \cellcolor{gray!18}5{,}900$^\dagger$ \\
 & step 200 & \cellcolor{gray!18}\textbf{1{,}100$^\dagger$} & \cellcolor{gray!18}\textbf{1{,}100$^\dagger$} & \cellcolor{gray!18}1{,}600$^\dagger$ & \cellcolor{gray!18}\textbf{1{,}200$^\dagger$} & \cellcolor{gray!18}1{,}500$^\dagger$ & \cellcolor{gray!18}2{,}900$^\dagger$ & \cellcolor{gray!18}5{,}400$^\dagger$ \\
\addlinespace[1pt]
Llama-3.1-8B-Instruct & base & \cellcolor{gray!18}\textbf{2{,}600$^\dagger$} & \cellcolor{gray!18}\textbf{2{,}700$^\dagger$} & \cellcolor{gray!18}3{,}000$^\dagger$ & \cellcolor{gray!18}$>\!10^{4}$ & \cellcolor{gray!18}$>\!10^{4}$ & \cellcolor{gray!18}$>\!10^{4}$ & \cellcolor{gray!18}$>\!10^{4}$ \\
 & step 20 & \cellcolor{gray!18}\textbf{1{,}400$^\dagger$} & \cellcolor{gray!18}\textbf{1{,}400$^\dagger$} & \cellcolor{gray!18}4{,}100$^\dagger$ & \cellcolor{gray!18}3{,}200$^\dagger$ & \cellcolor{gray!18}5{,}200$^\dagger$ & \cellcolor{gray!18}$>\!10^{4}$ & \cellcolor{gray!18}3{,}800$^\dagger$ \\
 & step 90 & \textbf{253} & \textbf{246} & \cellcolor{gray!18}1{,}800$^\dagger$ & \cellcolor{gray!18}860$^\dagger$ & 327 & \cellcolor{gray!18}550$^\dagger$ & 337 \\
\midrule
\multicolumn{9}{l}{\emph{Measured: median reliability at 512 rollouts, conditional (bold: within 0.005 of the best in the row, as above)}} \\
Qwen3-0.6B & base & \textbf{0.042} & \textbf{0.042} & \textbf{0.040} & 0.006 & 0.005 & 0.005 & 0.005 \\
 & step 20 & 0.502 & \textbf{0.509} & 0.351 & 0.428 & 0.327 & 0.257 & 0.211 \\
 & step 200 & \textbf{0.206} & \textbf{0.206} & 0.171 & 0.083 & 0.052 & 0.040 & 0.080 \\
\addlinespace[1pt]
Qwen3-1.7B & base & \textbf{0.140} & \textbf{0.142} & \textbf{0.142} & 0.042 & 0.026 & 0.022 & 0.017 \\
 & step 20 & \textbf{0.489} & \textbf{0.489} & 0.337 & 0.421 & 0.375 & 0.431 & 0.370 \\
 & step 200 & \textbf{0.386} & \textbf{0.385} & 0.372 & 0.355 & 0.253 & 0.203 & 0.203 \\
\addlinespace[1pt]
Qwen3-4B & base & \textbf{0.273} & \textbf{0.272} & 0.244 & 0.212 & 0.148 & 0.105 & 0.079 \\
 & step 20 & \textbf{0.420} & \textbf{0.420} & 0.287 & 0.243 & 0.254 & 0.189 & 0.203 \\
 & step 200 & \textbf{0.387} & \textbf{0.386} & 0.350 & \textbf{0.387} & 0.353 & 0.280 & 0.214 \\
\addlinespace[1pt]
Llama-3.1-8B-Instruct & base & \textbf{0.254} & \textbf{0.255} & 0.247 & 0.149 & 0.107 & 0.078 & 0.061 \\
 & step 20 & \textbf{0.409} & \textbf{0.410} & 0.247 & 0.298 & 0.259 & 0.179 & 0.286 \\
 & step 90 & \textbf{0.657} & \textbf{0.658} & 0.415 & 0.516 & 0.579 & 0.595 & 0.597 \\
\midrule
\multicolumn{9}{l}{\emph{Measured: median noise scale $B_q$ in rollouts (an unresolved prompt counts as $B_q = \infty$; at most one per checkpoint)}} \\
Qwen3-0.6B & base & $8.6{\times}10^{5}$ & $8.5{\times}10^{5}$ & $8.5{\times}10^{5}$ & $4.5{\times}10^{7}$ & $1.8{\times}10^{8}$ & $3.9{\times}10^{8}$ & $7.0{\times}10^{8}$ \\
 & step 20 & 825 & 797 & 2{,}068 & 1{,}560 & 2{,}999 & 6{,}382 & 11{,}266 \\
 & step 200 & 3{,}832 & 3{,}830 & 4{,}685 & 12{,}582 & 23{,}029 & 44{,}989 & 20{,}996 \\
\addlinespace[1pt]
Qwen3-1.7B & base & 9{,}132 & 9{,}108 & 9{,}171 & 46{,}452 & $1.6{\times}10^{5}$ & $3.7{\times}10^{5}$ & $6.5{\times}10^{5}$ \\
 & step 20 & 929 & 919 & 4{,}222 & 2{,}503 & 2{,}706 & 4{,}633 & 8{,}086 \\
 & step 200 & 1{,}392 & 1{,}390 & 5{,}723 & 24{,}040 & 11{,}004 & 7{,}402 & 13{,}069 \\
\addlinespace[1pt]
Qwen3-4B & base & 2{,}564 & 2{,}555 & 2{,}907 & 5{,}242 & 14{,}117 & 30{,}052 & 53{,}045 \\
 & step 20 & 2{,}247 & 2{,}247 & 4{,}182 & 6{,}614 & 9{,}646 & 13{,}978 & 7{,}134 \\
 & step 200 & 1{,}315 & 1{,}303 & 3{,}419 & 1{,}944 & 1{,}561 & 2{,}587 & 4{,}394 \\
\addlinespace[1pt]
Llama-3.1-8B-Instruct & base & 2{,}541 & 2{,}536 & 2{,}795 & 5{,}402 & 11{,}652 & 23{,}858 & 42{,}152 \\
 & step 20 & 1{,}744 & 1{,}743 & 4{,}553 & 3{,}333 & 5{,}595 & 11{,}710 & 5{,}791 \\
 & step 90 & 533 & 529 & 2{,}385 & 1{,}362 & 680 & 981 & 689 \\
\bottomrule
\end{tabular}
\end{table*}

%% file: figures/0922_tables/tab_baselines_models.tex
\begin{table*}[t]
\centering
\footnotesize
\setlength{\tabcolsep}{2.5pt}
\caption{Per-prompt reliability of the estimators of Table~\ref{tab:baselines} at 16 rollouts per prompt (the traced runs' group size; the probed checkpoints were trained with 8), on every checkpoint; median over prompts with both outcomes, against the GRPO estimate from the prompt's remaining rollouts, draws with both outcomes in each set. Fixed $b$: constant baseline ($b = 0$: successes only, $b = 1$: failures only). Llama-8B-Instruct: Llama-3.1-8B-Instruct. (a) The 16 depth prompts, 2{,}048 rollouts each. (b) The 256-prompt collection, conditional; the group mean with its 95\% prompt-bootstrap interval; bold: highest in the row; last column: share of prompts on which the group mean is at least as reliable as the best fixed or pooled baseline of the row, $\pm 1.96$ binomial standard errors.}
\label{tab:baselines-models}
{\footnotesize (a) 16 depth prompts, 2{,}048 rollouts each.}\par\smallskip
\begin{tabular}{lrrrrrrrrrrrr}
\toprule
 & \multicolumn{3}{c}{Qwen3-0.6B} & \multicolumn{3}{c}{Qwen3-1.7B} & \multicolumn{3}{c}{Qwen3-4B} & \multicolumn{3}{c}{Llama-8B-Instruct} \\
\cmidrule(lr){2-4} \cmidrule(lr){5-7} \cmidrule(lr){8-10} \cmidrule(lr){11-13}
Estimator & base & step 20 & step 200 & base & step 20 & step 200 & base & step 20 & step 200 & base & step 20 & step 90 \\
\midrule
\multicolumn{13}{l}{\emph{Conditional: both halves contain both outcomes}} \\
group mean & 0.02 & 0.12 & 0.07 & 0.06 & 0.11 & 0.10 & 0.07 & 0.15 & 0.10 & 0.07 & 0.10 & 0.20 \\
min-variance & 0.03 & 0.13 & 0.08 & 0.07 & 0.11 & 0.10 & 0.08 & 0.15 & 0.09 & 0.07 & 0.10 & 0.20 \\
\addlinespace[2pt]
$b{=}0$ & 0.03 & 0.09 & 0.06 & 0.07 & 0.07 & 0.08 & 0.08 & 0.06 & 0.08 & 0.07 & 0.06 & 0.08 \\
$b{=}0.25$ & 0.01 & 0.10 & 0.04 & 0.04 & 0.08 & 0.08 & 0.06 & 0.09 & 0.09 & 0.06 & 0.06 & 0.12 \\
$b{=}0.5$ & 0.00 & 0.08 & 0.03 & 0.03 & 0.08 & 0.05 & 0.03 & 0.06 & 0.07 & 0.03 & 0.07 & 0.14 \\
$b{=}0.75$ & 0.00 & 0.05 & 0.02 & 0.01 & 0.10 & 0.05 & 0.02 & 0.05 & 0.07 & 0.02 & 0.09 & 0.19 \\
$b{=}1$ & 0.00 & 0.04 & 0.02 & 0.01 & 0.08 & 0.04 & 0.02 & 0.07 & 0.09 & 0.01 & 0.07 & 0.19 \\
\midrule
\multicolumn{13}{l}{\emph{Unconditional: a zero estimate counts as cosine 0}} \\
group mean & 0.00 & 0.09 & 0.03 & 0.02 & 0.10 & 0.04 & 0.05 & 0.02 & 0.09 & 0.03 & 0.06 & 0.15 \\
min-variance & 0.00 & 0.10 & 0.03 & 0.02 & 0.10 & 0.04 & 0.05 & 0.02 & 0.09 & 0.03 & 0.06 & 0.15 \\
\addlinespace[2pt]
$b{=}0$ & 0.00 & 0.08 & 0.03 & 0.02 & 0.05 & 0.01 & 0.05 & 0.03 & 0.08 & 0.03 & 0.05 & 0.06 \\
$b{=}0.25$ & 0.00 & 0.09 & 0.01 & 0.01 & 0.06 & 0.03 & 0.04 & 0.02 & 0.09 & 0.03 & 0.05 & 0.09 \\
$b{=}0.5$ & 0.00 & 0.07 & 0.01 & 0.01 & 0.07 & 0.03 & 0.02 & 0.02 & 0.07 & 0.02 & 0.04 & 0.13 \\
$b{=}0.75$ & 0.00 & 0.05 & 0.01 & 0.01 & 0.07 & 0.03 & 0.01 & 0.02 & 0.05 & 0.02 & 0.03 & 0.11 \\
$b{=}1$ & 0.00 & 0.04 & 0.02 & 0.00 & 0.06 & 0.03 & 0.01 & 0.02 & 0.04 & 0.01 & 0.02 & 0.09 \\
\bottomrule
\end{tabular}
\par\medskip
{\footnotesize (b) 256-prompt collection: estimates from 16 of the first 512 rollouts of each prompt, against the rest of those 512.}\par\smallskip
\setlength{\tabcolsep}{3.5pt}
\resizebox{\linewidth}{!}{%
\begin{tabular}{@{}llcrrrrrrrc@{}}
\toprule
 & & & & \multicolumn{6}{c}{fixed $b$} & group mean $\ge$ best \\
\cmidrule(lr){5-10}
Model & Stage & group mean [95\%] & min-var. & $0$ & $0.25$ & $0.5$ & $0.75$ & $1$ & pooled & fixed, share of prompts \\
\midrule
Qwen3-0.6B & base & 0.025 [0.017, 0.032] & 0.027 & 0.027 & 0.014 & 0.005 & 0.002 & 0.000 & \textbf{0.027} & 0.24 $\pm$ 0.08 \\
 & step 200 & \textbf{0.039} [0.030, 0.052] & 0.038 & 0.025 & 0.027 & 0.024 & 0.021 & 0.018 & 0.025 & 0.65 $\pm$ 0.08 \\
\addlinespace[2pt]
Qwen3-1.7B & base & 0.039 [0.033, 0.051] & 0.046 & \textbf{0.047} & 0.026 & 0.013 & 0.008 & 0.005 & 0.039 & 0.24 $\pm$ 0.06 \\
 & step 200 & 0.122 [0.105, 0.147] & \textbf{0.125} & 0.076 & 0.085 & 0.086 & 0.091 & 0.079 & 0.089 & 0.77 $\pm$ 0.06 \\
\addlinespace[2pt]
Qwen3-4B & base & 0.063 [0.058, 0.070] & \textbf{0.066} & 0.062 & 0.057 & 0.042 & 0.029 & 0.020 & 0.063 & 0.60 $\pm$ 0.07 \\
 & step 200 & 0.084 [0.074, 0.118] & \textbf{0.090} & 0.047 & 0.062 & 0.068 & 0.080 & 0.075 & 0.078 & 0.76 $\pm$ 0.07 \\
\addlinespace[2pt]
Llama-3.1-8B & base & 0.037 [0.032, 0.043] & \textbf{0.039} & 0.034 & 0.032 & 0.024 & 0.017 & 0.014 & 0.035 & 0.57 $\pm$ 0.07 \\
 & step 90 & 0.087 [0.071, 0.109] & \textbf{0.088} & 0.043 & 0.053 & 0.051 & 0.058 & 0.045 & 0.052 & 0.84 $\pm$ 0.06 \\
\bottomrule
\end{tabular}}
\end{table*}

%% file: figures/0922_tables/tab_target_crosshalf.tex
\begin{table*}[t]
\centering
\footnotesize
\setlength{\tabcolsep}{3.5pt}
\caption{Cosines between pairs of targets, corrected for estimation noise in both, on every model and stage with a breadth collection. Each entry is the mean over 32 random splits of the cosine between the two targets computed on disjoint halves of every prompt's rollouts, divided by the geometric mean of their split-half reliabilities; in parentheses, the cosine between the two targets built from the same rollouts. Proposition~1 predicts 1 for the first two pairs; values above 1 are within the estimate's noise. $^*$: one of the two targets has split-half reliability below 0.2, so the corrected value is not resolved.}
\label{tab:target-crosshalf}
\resizebox{\linewidth}{!}{%
\begin{tabular}{@{}lcccccccc@{}}
\toprule
 & \multicolumn{2}{c}{Qwen3-0.6B} & \multicolumn{2}{c}{Qwen3-1.7B} & \multicolumn{2}{c}{Qwen3-4B} & \multicolumn{2}{c}{Llama-3.1-8B} \\
\cmidrule(lr){2-3}\cmidrule(lr){4-5}\cmidrule(lr){6-7}\cmidrule(lr){8-9}
Pair & base & step 200 & base & step 200 & base & step 200 & base & step 90 \\
\midrule
GRPO$^{+}$ vs pass@2 (Prop.~1) & 1.00 (0.99) & 0.97 (0.88) & 1.00 (0.99) & 0.98 (0.92) & 1.00 (1.00) & 1.00 (0.95) & 0.96 (0.94) & 1.01$^*$ (0.93) \\
GRPO$^{-}$ vs all@2 (Prop.~1) & 0.44 (0.35) & 0.98 (0.90) & 0.96 (0.87) & 0.98 (0.94) & 0.99 (0.97) & 1.00 (0.97) & 0.89 (0.85) & 1.01 (0.90) \\
\addlinespace[2pt]
GRPO$^{+}$ vs GRPO$^{-}$ & 0.39 (0.22) & 0.36 (0.17) & 0.88 (0.75) & 0.54 (0.37) & 0.97 (0.93) & 0.63 (0.51) & 0.69 (0.58) & 0.63$^*$ (0.23) \\
GRPO vs pass@8 & 1.00 (1.00) & 0.24 (0.38) & 0.98 (0.98) & 0.41 (0.41) & 0.98 (0.97) & 0.36 (0.36) & 0.97 (0.90) & 0.43$^*$ (0.51) \\
pass@8 vs all@2 & 0.98 (0.94) & $-$0.22 ($-$0.06) & 0.94 (0.91) & 0.03 (0.05) & 0.95 (0.94) & 0.07 (0.07) & 0.94 (0.80) & 0.07$^*$ (0.03) \\
GRPO vs MaxRL ($T{=}16$) & 1.00 (1.00) & 0.63 (0.69) & 0.99 (0.99) & 0.79 (0.77) & 0.99 (0.99) & 0.82 (0.80) & 0.99 (0.97) & 0.78$^*$ (0.68) \\
GRPO vs $\log V$ & 0.94 (0.76) & 0.23$^*$ (0.20) & 0.94 (0.83) & 0.51$^*$ (0.22) & 0.94 (0.79) & 0.76$^*$ (0.27) & 1.00 (0.65) & 0.35$^*$ (0.42) \\
\bottomrule
\end{tabular}}
\end{table*}